\documentclass[10pt]{wlscirep}%

\usepackage{graphicx}%
\usepackage{amsmath,amssymb,amsfonts}%
\usepackage{amsthm}%
\usepackage{mathrsfs}%
\usepackage{bm}%
\usepackage{multirow}%
\usepackage{array}%
\usepackage{booktabs}%
\usepackage{threeparttable}%
\usepackage{tabularx}%
\usepackage{makecell}%
\usepackage{longtable}%
\usepackage{float}%
\usepackage{placeins}%
\usepackage{afterpage}%
\usepackage{xurl}%
\usepackage{seqsplit}%
\usepackage{textcomp}%
\usepackage{rotating}%
\usepackage{bbm}%
\usepackage{color,xcolor}%
\usepackage{colortbl}%
\usepackage{marvosym}%
\usepackage{caption}%
\usepackage{hyperref}%
\DeclareRobustCommand{\rev}[1]{{\color{black}#1}}
\graphicspath{{./fig/}{../figures/}{figures/}}
\definecolor{mygray}{gray}{.9}

\definecolor{myorange}{rgb}{0.9804, 0.6667, 0.1176}
\definecolor{mygreen}{rgb}{0, 0.8, 0}
\definecolor{myblue}{rgb}{0.92, 0.948, 1}
\definecolor{dark-red}{rgb}{0.6, 0.1, 0.1}
\definecolor{dark-green}{rgb}{0, 0.6, 0.25} 
\definecolor{citecolor}{rgb}{0,0.443,0.737} 
\definecolor{linkcolor}{rgb}{0.956,0.298,0.235}

\hypersetup{
    colorlinks=true,
    urlcolor=citecolor,
    linkcolor=black,
    citecolor=citecolor,
    breaklinks=true
}

\title{A Generalizable Cell Segmentation Foundation Model Enables Cell-resolved Profiling across Microscopy Modalities}

\author[1]{Linshan Wu}
\author[1]{Cheng Jin}
\author[1]{Yihui Wang}
\author[1]{Junlin Hou}
\author[1]{Qian Zeng}
\author[1]{Zhixuan Chen}
\author[1]{Shu Yang}
\author[1]{Jiaxin Zhuang}

\author[2]{Yingcong Chen}
\author[1]{Xi Wang}
\author[1,3,4,5,6,7 \Letter]{Hao Chen}

\affil[1]{Department of Computer Science and Engineering, The Hong Kong University of Science and Technology, Hong Kong, China}

\affil[2]{AI Thrust, Information Hub, The Hong Kong University of Science and Technology (Guangzhou), Guangzhou, China}

\affil[3]{Department of Chemical and Biological Engineering, The Hong Kong University of Science and Technology, Hong Kong, China}

\affil[4]{Division of Life Science, The Hong Kong University of Science and Technology, Hong Kong, China}

\affil[5]{Shenzhen-Hong Kong Collaborative Innovation Research Institute, The Hong Kong University of Science and Technology, Shenzhen, China}

\affil[6]{State Key Laboratory of Nervous System Disorders, The Hong Kong University of Science and Technology, Hong Kong, China}

\affil[7]{SIAT-HKUST Joint Laboratory for Brain Science, The Hong Kong University of Science and Technology, Hong Kong, China}

\affil[\Letter]{Corresponding Author}
\affil[ ]{\textbf{Hao Chen (jhc@ust.hk)}}

\begin{abstract}
Characterizing cellular heterogeneity requires resolving the molecular phenotypes, morphology, and spatial organization of individual cells in diverse microscopy images. Precise cell segmentation is fundamental to these analyses, yet the scarcity and limited diversity of labeled microscopy datasets significantly constrain the generalizability of existing models. Here we introduce MicroAtlas, a generalizable cell segmentation foundation model that pioneers the use of large-scale unlabeled microscopy images to support cell-resolved profiling across diverse microscopy modalities. We first curate MicroAtlas-2B, a large-scale dataset comprising 5 million microscopy images from 45 diverse sources, encompassing heterogeneous types of cells, tissues, stains, and imaging modalities. By generating over 2 billion cell masks in the MicroAtlas-2B dataset, we transfer segmentation knowledge from limited labeled data to massive unlabeled data via a simple-yet-effective semi-supervised learning framework, thereby establishing a powerful and generalizable cell segmentation foundation model. Without any further manual annotation for task-specific training, MicroAtlas effectively improves transcript coverage and marker recovery in spatial transcriptomics analysis, supports cell phenotyping and tumor–immune spatial analysis in multiplexed protein imaging, and enhances morphological profiling of drug-perturbed cancer cells. MicroAtlas can further extend to joint nuclear segmentation and classification in histological images, yielding nuclear composition profiles across different cancer types. Overall, our study opens a promising avenue for advancing cell segmentation in microscopy images and establishes a powerful tool for cell-resolved profiling across microscopy modalities.
\end{abstract}

\begin{document}
    \flushbottom
    \maketitle
    \thispagestyle{empty}

\section*{Introduction}\label{sec1}

\begin{figure}
	\captionsetup{labelformat=empty}
	\centering
	\includegraphics[width=1\linewidth]{fig1.pdf}
	\caption{}
\end{figure}
\begin{figure}
	\ContinuedFloat
	\captionsetup{justification=justified, singlelinecheck=false}
	\caption{\textbf{Overview of MicroAtlas.} \textbf{a.} Construction of the MicroAtlas-2B dataset. We curated a large-scale dataset, MicroAtlas-2B, from the OpenMicroscopy platform~\cite{openmicro} (\href{https://idr.openmicroscopy.org}{https://idr.openmicroscopy.org}), which comprises 5 million images and 2 billion cell masks for segmentation training. \textbf{b.} MicroAtlas-2B covers diverse types of cells, tissues, stains, and imaging modalities. \textbf{c.} The diversity of the MicroAtlas-2B dataset. We follow the settings of Cellpose~\cite{cellpose1} to predict the styles of all used datasets and visualize the style correlation matrix between labeled and unlabeled datasets. 
    By transferring knowledge from limited labeled datasets to vast and diverse unlabeled datasets, we develop a powerful and generalizable foundation model for cell segmentation. \textbf{d.} The training framework of MicroAtlas. We propagate supervision from limited labeled data to vast unlabeled data via a simple-yet-effective semi-supervised learning framework. Specifically, we injected data augmentation on unlabeled microscopy images during segmentation training, enforcing the model to actively learn robust representations for cell segmentation. We employed a model distillation design, which aligned the features of noisy unlabeled images with those of clean images extracted from the teacher model~\cite{cellpose4}. We used the state-of-the-art generalist cell segmentation model, \emph{i.e.}, Cellpose-SAM~\cite{cellpose4}, as the teacher model for model distillation.
    \textbf{e.} \rev{Segmentation evaluation and cell-resolved profiling applications of MicroAtlas across microscopy modalities}, including \rev{segmentation of cancer tissue images from different imaging platforms}, spatial transcriptomics analysis, spatial proteomics analysis, nuclear segmentation and classification in histological images, and morphological profiling of drug-perturbed cancer cells.
}
	\label{fig_overview}
\end{figure}

Characterizing the molecular phenotypes, morphology, and spatial organization of individual cells is essential for understanding cellular heterogeneity in tissues and cell populations. Advances in fluorescence microscopy for spatial transcriptomics and high-content screening, mass-spectrometry-based protein imaging, and bright-field histology have enabled increasingly detailed characterization of molecular and morphological features at cellular resolution. However, translating these measurements into reliable cell-level profiles critically depends on accurate cell segmentation, which defines the cellular regions used to quantify molecular signals and morphological features and to determine cell locations, providing a basis for downstream phenotyping and spatial analysis. Segmentation errors can therefore propagate into downstream analyses, potentially distorting cell-type composition, molecular expression profiles, \rev{morphological features, and spatial relationships}. \rev{Differences in image contrast, staining patterns, and cellular appearance across microscopy modalities make consistent cell delineation particularly challenging.} Developing a powerful and generalizable cell segmentation model is thus fundamental to reliable \rev{cell-resolved profiling across these modalities}.

However, existing models heavily rely on limited labeled datasets for training. Although substantial annotation efforts have been devoted to creating labeled datasets~\cite{tissuenet,livecell,omnipose,deepbacs,NeurIPS22,yeaz}, their overall scale and diversity remain insufficient to cover the wide range of scenarios encountered in microscopy. This limitation poses a major obstacle to developing a more powerful and generalizable foundation model for cell segmentation. 
For example, compared with the prestigious Segment Anything Model (SAM)~\cite{sam} in natural images, the SAM-based models~\cite{microsam,cellsam} for cell segmentation still lag, failing to consistently achieve robust performance across heterogeneous cellular images.
The success of SAM~\cite{sam} is largely attributed to a large-scale training dataset comprising 11 million natural images and 1.1 billion masks, whereas existing widely-used cell segmentation datasets collectively contain only about 20,000$\sim$30,000 images and 3 million masks~\cite{cellpose4}. This significant gap is unlikely to be easily bridged, as annotating microscopy images for cell segmentation training is prohibitively expensive, \emph{e.g.}, roughly USD 0.01 per cell mask~\cite{cellsam}. The scarcity of training datasets thereby limits models' generalizability to diverse cellular imaging data, such as different types of cells, tissues, stains, or imaging modalities.

Recent advances in vision foundation models have showcased unprecedented progress by leveraging large-scale unlabeled data~\cite{dino,dinov2,he2022masked,moco,da1,da2,voco,wu2024voco,wu2025large,chen2024uni}, which proposed to scale up the training datasets for improving the models' performance and robustness. Specifically, previous works~\cite{dino,dinov2,he2022masked,moco,zhuang2025mim} designed various pretext tasks for learning robust representations from unlabeled images, and employed the pre-trained models for versatile downstream tasks. Another promising way to leverage large-scale unlabeled data is to generate pseudo labels using well-established models trained on labeled data~\cite{da1,da2,wu2025modeling,wu2023sparsely}, thereby effectively transferring knowledge from labeled data to vast unlabeled data. In summary, the key to the success of these strong foundation models~\cite{dino,dinov2,he2022masked,moco,da1,da2,wu2026universal,chen2024uni} largely depends on their effective utilization of large-scale unlabeled data.

Motivated by this success, in this work, we pioneer the use of large-scale unlabeled microscopy images to develop a powerful and generalizable cell segmentation foundation model. We first curated a large-scale dataset, MicroAtlas-2B, from the Image Data Resource (IDR) of the OpenMicroscopy platform~\cite{openmicro} (\href{https://idr.openmicroscopy.org}{https://idr.openmicroscopy.org}), as shown in \textbf{Figure~\ref{fig_overview}a}. Our MicroAtlas-2B includes 5 million microscopy images from 45 different sources~\cite{idr1,idr2,idr3,idr6,idr7,idr8,idr9,idr10,idr11,idr12,idr16,idr17,idr19,idr20,idr22,idr25,idr26,idr28,idr30,idr33,idr34,idr35,idr36,idr37,idr43,idr56,idr69,idr71,idr72,idr76,idr78,idr80,idr88,idr90,idr93,idr112,idr119,idr120,idr123,idr128-129,idr133,idr139,idr143,idr160}, covering diverse types of cells, tissues, stains, and imaging modalities, as shown in \textbf{Figure~\ref{fig_overview}b and c}. 
To unleash the power of large-scale unlabeled microscopy data, we first leveraged a strong generalist cell segmentation model~\cite{cellpose4} to generate pseudo labels for these unlabeled images. These pseudo labels thereby serve as a bridge, effectively transferring segmentation knowledge from limited labeled data to large-scale and diverse unlabeled data. Among state-of-the-art cell segmentation models~\cite{cellpose1,cellpose2,cellpose3,microsam,cellsam}, Cellpose-SAM~\cite{cellpose4} (Cellpose4) excels as the top-performing generalist foundation model across diverse cellular images. Thus, we employed Cellpose-SAM~\cite{cellpose4} as the teacher model to generate pseudo labels on MicroAtlas-2B, yielding a dataset with over 2 billion cell masks for training. Notably, compared with the existing largest labeled dataset, Livecell~\cite{livecell}, which contains only 1.6 million masks, our MicroAtlas-2B is three orders of magnitude larger. Pushing the training datasets to an unprecedented scale, the curated MicroAtlas-2B fortifies a strong foundation for our endeavor.

Based on the MicroAtlas-2B dataset, we introduce MicroAtlas, a powerful and generalizable foundation model for cell segmentation. As shown in \textbf{Figure~\ref{fig_overview}d}, we propose a simple-yet-effective semi-supervised learning framework for training, which effectively leverages both labeled and unlabeled data. To address the noise of pseudo labels, we injected strong data augmentation on the unlabeled images during training. 
In addition, we further employed an auxiliary supervision design by teacher-student model distillation, which aligned the features of noisy unlabeled images with those of clean images extracted from a strong teacher model for consistency regularization. 
In this way, we compelled our model to actively learn robust representations from augmented images, effectively alleviating the impact of noisy labels and improving the model's performance~\cite{sohn2020fixmatch,yang2025unimatch,da1}. By jointly exploiting limited labeled data and large‑scale unlabeled data, our framework enables the student model to learn from a substantially more diverse data distribution, ultimately yielding better performance.

By scaling up the training data from million- to billion-level, we demonstrate that MicroAtlas achieves improved generalization across \rev{microscopy modalities, cell and tissue types, and imaging platforms}. Beyond conventional segmentation benchmarks, we investigate how these improvements support \rev{cell-resolved biological analyses across fluorescence microscopy, mass-spectrometry-based protein imaging, and bright-field histology}. In spatial transcriptomics, MicroAtlas improves transcript assignment and cell-type-specific marker recovery, supporting the reconstruction of cellular expression profiles. In multiplexed protein imaging, it facilitates the characterization of cellular phenotypes, population composition, and tumor--immune spatial relationships. We further extend MicroAtlas to joint nuclear segmentation and classification in H\&E histology through task-specific fine-tuning, enabling the extraction of nuclear composition profiles associated with transcriptomic immune activity across multiple cancer types. \rev{In high-content fluorescence imaging,} MicroAtlas also improves morphological profiling of drug-perturbed cancer cells, demonstrating its utility in \rev{quantifying cellular responses to perturbations}.
Together, these results highlight the potential of generalizable cell segmentation to support \rev{molecular, spatial, and morphological profiling across microscopy modalities, with tumor tissues and drug-perturbed cells serving as complementary application settings}. To facilitate future research in this direction, we have released our curated datasets at \href{https://huggingface.co/datasets/MicroAtlas/MicroAtlas-2B}{https://huggingface.co/datasets/MicroAtlas/MicroAtlas-2B}. Our curated dataset will offer valuable opportunities for the community to develop more advanced algorithms by leveraging large-scale unlabeled microscopy images, thereby fortifying stronger cell segmentation models in the future.
Our model and code are available at \href{https://github.com/Luffy03/MicroAtlas}{https://github.com/Luffy03/MicroAtlas}. A deployable version is available at \href{https://huggingface.co/spaces/MicroAtlas/microatlas}{https://huggingface.co/spaces/MicroAtlas/microatlas}.

\section*{Results}\label{sec2}

\subsection*{MicroAtlas generalizes across different cancer types and imaging platforms}\label{sec_spatch}

Reliable cell-resolved profiling across microscopy modalities requires accurate cell segmentation across heterogeneous tissue types and imaging platforms. We therefore first evaluate the performance on 12 cancer--platform conditions from SPATCH~\cite{spatch} (\href{https://spatch.pku-genomics.org}{https://spatch.pku-genomics.org}), which provides images across 4 high-throughput subcellular spatial transcriptomics platforms (CosMx 6K, Xenium 5K, Visium HD FFPE, and Stereo-seq v1.3). Specifically, these images are from serial tissue sections of colon adenocarcinoma (COAD), hepatocellular carcinoma (HCC), and ovarian cancer (OV) samples. For each of the 12 datasets, there are 5 manually annotated tiles for segmentation evaluation (a total of 60 tiles). 
Thus, we first used the 60 annotated tiles to evaluate cell segmentation across the 3 cancer types and 4 imaging platforms.

\begin{figure}[!h]
	\captionsetup{justification=justified, singlelinecheck=false}
	\centering
	\includegraphics[width=0.85\linewidth]{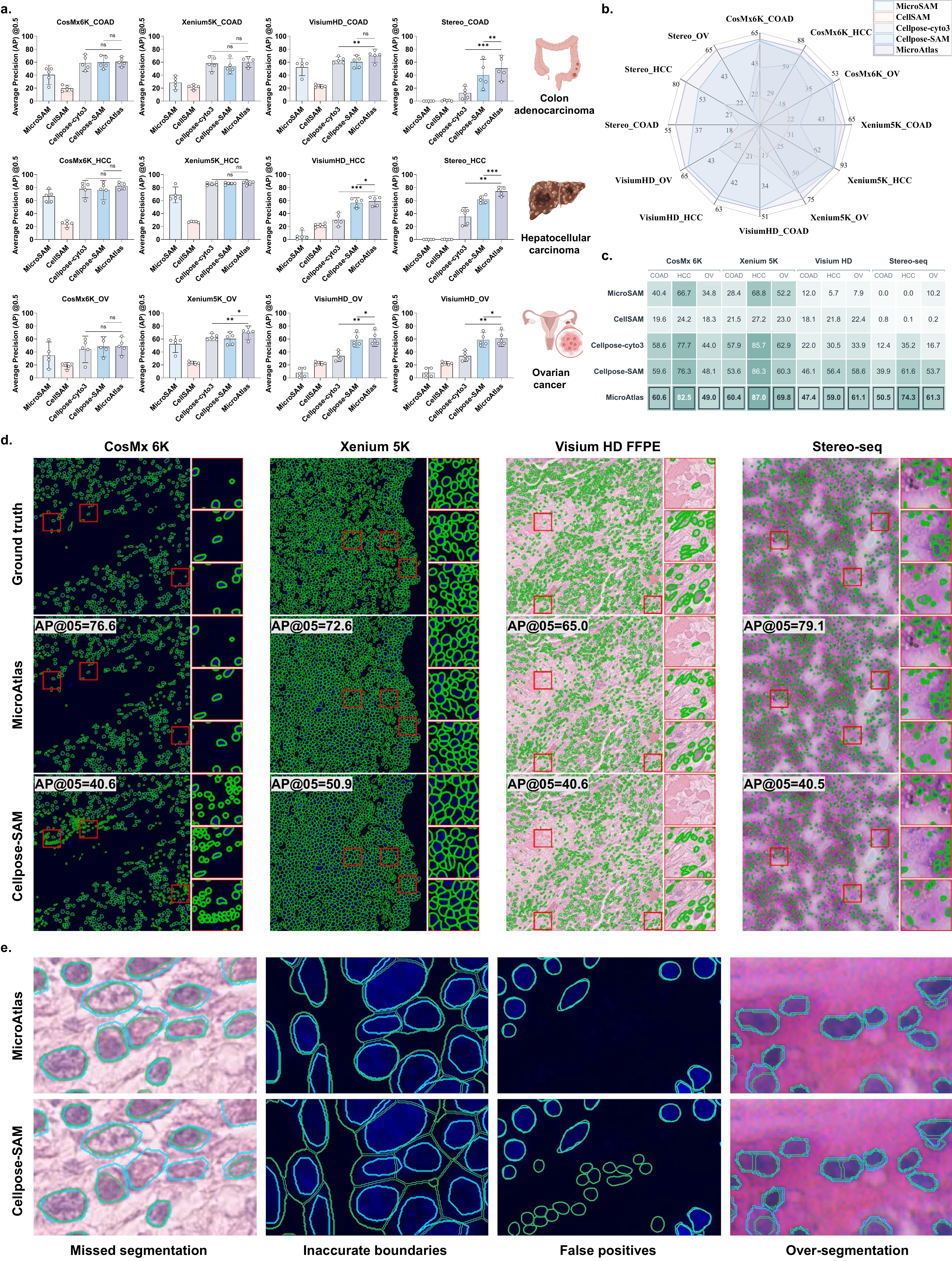}
	\caption{\textbf{MicroAtlas generalizes across cancer types and imaging platforms.} \textbf{a.} Comparisons with state-of-the-art cell segmentation foundation models~\cite{microsam,cellsam,cellpose3,cellpose4}. We show the results of AP@0.5 with 95\% Confidence Interval (CI) on 12 datasets across 3 cancer types (colon adenocarcinoma, hepatocellular carcinoma, and ovarian cancer) and 4 high-throughput platforms (CosMx 6K, Xenium 5K, Visium HD FFPE, and Stereo-seq v1.3). Each dataset contains 5 manually annotated tiles for evaluation. \textbf{b.} Radar chart comparisons with state-of-the-art cell segmentation foundation models~\cite{microsam,cellsam,cellpose3,cellpose4}. \textbf{c.} Per-dataset AP@0.5 heatmap of five foundation models across all 12 datasets.
    \textbf{d.} Qualitative segmentation results compared with Cellpose-SAM~\cite{cellpose4}. \textbf{e.} Enlarged segmentation comparisons showing missed segmentation, inaccurate boundaries, false-positive objects, and over-segmentation across the four platforms. The upper and lower rows show MicroAtlas and Cellpose-SAM in the same image regions, respectively. Cyan and green contours indicate reference and predicted nuclear boundaries.
}
\label{fig_spatch_results}
\end{figure}

The results are shown in \textbf{Figure~\ref{fig_spatch_results}a, b, and c}. MicroAtlas achieves an average AP@0.5 of 63.58\%, compared with 58.37\% for Cellpose-SAM~\cite{cellpose4}, 44.80\% for Cellpose-cyto3~\cite{cellpose3}, 27.25\% for MicroSAM~\cite{microsam}, and 16.44\% for CellSAM~\cite{cellsam}. It can be seen that MicroAtlas outperforms state-of-the-art models by a clear margin, \emph{i.e.}, surpassing MicroSAM~\cite{microsam}, CellSAM~\cite{cellsam}, Cellpose-cyto3~\cite{cellpose3}, and Cellpose-SAM~\cite{cellpose4} by 36.33\%, 47.14\%, 18.78\%, and 5.21\% AP@0.5, respectively. Specifically, the improvements are more significant on the Stereo-seq v1.3 platform, where MicroAtlas outperforms the second-best model Cellpose-SAM~\cite{cellpose4} by an average of 10.34\% AP@0.5. We observed that CellSAM~\cite{cellsam} achieves the lowest results on average, while MicroSAM~\cite{microsam} and Cellpose-cyto3~\cite{cellpose3} perform poorly on the Visium HD FFPE and Stereo-seq v1.3 platforms. On the Xenium 5K platform, Cellpose-SAM~\cite{cellpose4} performs even worse than Cellpose-cyto3~\cite{cellpose3}.
In contrast, MicroAtlas achieves the best results across all these 12 datasets consistently, indicating that MicroAtlas generalizes better across these 4 platforms. We present qualitative segmentation comparisons in \textbf{Figure~\ref{fig_spatch_results}d}. Enlarged regions from the 4 platforms further illustrate missed segmentation, inaccurate boundaries, false-positive objects, and over-segmentation in the same fields for MicroAtlas and Cellpose-SAM (\textbf{Figure~\ref{fig_spatch_results}e}). The detailed results are shown in \textbf{Supplementary Table~{\rev{\ref{table_spatch_segmentation_results}}}}. 
We highlight that MicroAtlas achieves superior results without any additional manual annotation or specific fine-tuning. This suggests that the representations learned from large-scale unlabeled microscopy images capture highly transferable morphological features across different imaging platforms. 
Overall, the SPATCH results demonstrate that MicroAtlas generalizes better across different cancer types and imaging platforms, providing a robust foundation for cell-resolved profiling across heterogeneous imaging conditions.

\subsection*{MicroAtlas resolves cell-level transcript profiles in spatial transcriptomics analysis}\label{sec_transcript_profiles}

Cell segmentation is a vital step in spatial transcriptomics analysis, which enables the precise assignment of captured transcripts to specific cells and allows researchers to link gene expression directly with cell morphology and tissue architecture~\cite{hickey2022spatial,chen2023scs,jones2025cell,petukhov2022cell,jones2025confronting}. 
Having demonstrated the generalization ability of MicroAtlas across cancer types and imaging platforms, we next investigated whether improved cell segmentation translates into better cell-resolved profiling in spatial transcriptomics analysis.
Here we used three tissue images from the 10x Genomics platform~\cite{10xGenomics}(\href{https://www.10xgenomics.com/datasets}{https://www.10xgenomics.com/datasets}), which are fluorescence-based morphology images from human pancreas, human lung, and mouse colon tissues, as shown in \textbf{Figure~\ref{fig_spatial_transcriptomics}a}.

\begin{figure}
	\captionsetup{labelformat=empty}
	\centering
	\includegraphics[width=0.9\linewidth]{fig/fig3.pdf}
    \caption{}
\end{figure}
\clearpage
\begin{figure}
	\ContinuedFloat
	\captionsetup{justification=justified, singlelinecheck=false}
	\caption{\textbf{MicroAtlas resolves cell-level transcript profiles in spatial transcriptomics analysis}. 
    \textbf{a.} We used three tissues from the 10x Genomics platform~\cite{10xGenomics} for evaluating spatial transcriptomics analysis. \textbf{b.} We report the unassigned fraction results on three tissues, and we also compared with the results of the official cell segmentation model provided by the platform~\cite{10xGenomics} (the dashed line denoted the result of ``Official model"). 
    \textbf{c.} The results of cell-type-specific marker transcript recovery. We compared MicroAtlas with the second-best model (Cellpose-SAM~\cite{cellpose4}).
    \textbf{d.} The cell types and spatial niche maps annotated by cellular composition and marker gene expression profiles. Heatmap showing the cell type composition in the annotated niches.
    \textbf{e.} The qualitative segmentation results of MicroAtlas and Cellpose-SAM~\cite{cellpose4}.
    }
	\label{fig_spatial_transcriptomics}
\end{figure}

We first evaluated the unassigned fraction following the official settings of the 10x Genomics platform~\cite{10xGenomics}, as shown in \textbf{Figure~\ref{fig_spatial_transcriptomics}b}. As can be seen, MicroAtlas clearly outperforms state-of-the-art cell segmentation foundation models~\cite{microsam,cellsam,cellpose3,cellpose4}. Concretely, MicroAtlas achieves the lowest 24.81\% unassigned fraction, which means MicroAtlas detects 75.19\% transcripts. In contrast, MicroSAM~\cite{microsam}, CellSAM~\cite{cellsam}, Cellpose-cyto3~\cite{cellpose3}, and Cellpose-SAM~\cite{cellpose4} achieve 37.58\%, 54.13\%, 61.83\%, and 29.38\%, respectively. These results robustly demonstrate that compared with state-of-the-art foundation models~\cite{microsam,cellsam,cellpose3,cellpose4}, MicroAtlas can better reduce unassigned transcripts in spatial transcriptomics analysis.

Furthermore, we compared with the official cell segmentation model provided by the 10x Genomics platform~\cite{10xGenomics}. Specifically, this model is a commercial model trained on private datasets collected from the same platform. Besides extra data collection and annotation costs, this official model applied a complex and customized pipeline to process different stains separately. However, our findings show that our foundation model, \emph{i.e.}, MicroAtlas, can discard such a complex pipeline and yet yield comparable segmentation results, highlighting the advantage of foundation models in simplifying the workflow without significantly sacrificing accuracy. Specifically, MicroAtlas achieved an overall unassigned fraction of 24.81\%, which closely approaches the 23.67\% of the official pipeline, despite the latter's complex, stain-specific implementation and customized post-processing.

We further investigated how segmentation differences propagate into downstream spatial transcriptomics analysis. Trained on dedicated private data from this platform and refined by stain-specific post-processing, the official pipeline serves as a reference for comparison. The results are shown in \textbf{Supplementary Figure~{\rev{\ref{fig_supple_transcripts}}}}. Across three quantitative measures, \emph{i.e.}, the number of cells recovered, the mean number of transcripts per cell, and the total number of assigned transcripts, MicroAtlas produces results closely aligned with the official pipeline across human pancreas, human lung, and mouse colon. In contrast, competing models exhibit distinct segmentation errors that affect downstream cellular measurements. Cellpose-cyto3~\cite{cellpose3} retains only about half of the transcripts per cell, potentially excluding low-abundance expression signals that are important for characterizing cellular heterogeneity. CellSAM~\cite{cellsam} and MicroSAM~\cite{microsam} recover only 29\%, 23\%, 10\% and 69\%, 47\%, 33\% of the reference cells across the three tissues, respectively, while their segmented objects contain up to 2.24 and 1.46 times the reference transcript content per cell. Such merging of neighboring cells may introduce artificial co-expression of markers from different cell types, potentially affecting downstream cell-type annotation. Cellpose-SAM~\cite{cellpose4} detects 9\% fewer cells than MicroAtlas, with greater losses among immune and stromal populations, corresponding to an approximately 15\% lower estimate of immune infiltration. These findings illustrate how different segmentation errors can affect cell recovery, transcript assignment, and the characterization of cellular populations.

These segmentation differences are particularly relevant to the analysis of the immune microenvironment, where accurate assignment of cell-type-specific transcripts is essential. To investigate this, we quantified the fraction of marker transcripts assigned to segmented cells for each cell type, as shown in \textbf{Figure~\ref{fig_spatial_transcriptomics}c and d}. Cell-type-specific marker genes were obtained from the official Xenium panel metadata (\href{https://10xgen.com/v1-human-multi}{https://10xgen.com/v1-human-multi} and \href{https://10xgen.com/v1-mouse-multi}{https://10xgen.com/v1-mouse-multi}). Using these markers, we performed Leiden clustering~\cite{leiden} on the gene expression profiles and assigned each cluster to the cell type with the highest mean marker-gene score. Spatial niches were identified by computing the cell-type composition of each cell's k-nearest neighbourhood~\cite{KNN} and clustering these composition vectors using KMeans~\cite{kmeans}. Taking the official segmentation as the reference, MicroAtlas achieves closer marker recovery than Cellpose-SAM~\cite{cellpose4} in 33 of the 37 annotated cell types across the three tissues. For example, in human lung tissue, Cellpose-SAM~\cite{cellpose4} loses 13.6\% of immune-cell marker signals and 16.6\% of stromal and vascular marker signals, whereas MicroAtlas loses only 4.6\% and 7.8\%, respectively. Cellpose-SAM~\cite{cellpose4} also loses 7.9\% of epithelial marker signals and 19.3\% of fibroblast marker signals. These differences indicate that segmentation errors can disproportionately affect the recovery of immune and stromal signals, potentially biasing estimates of cellular composition and spatial organization. In heterogeneous tissues, immune and stromal cells are frequently interspersed among other cell types, making their transcript assignments particularly sensitive to boundary errors. Such errors may alter the inferred composition of local cellular neighbourhoods and consequently affect spatial niche identification. By retaining a greater proportion of cell-type-specific marker signals, MicroAtlas provides a more consistent basis for characterizing cellular populations and their spatial relationships. We present qualitative segmentation comparisons with Cellpose-SAM~\cite{cellpose4} in \textbf{Figure~\ref{fig_spatial_transcriptomics}e}. It can be seen that MicroAtlas clearly achieves better segmentation performance compared with Cellpose-SAM~\cite{cellpose4}. Overall, these findings demonstrate that MicroAtlas improves the recovery of cell-level transcriptomic information, facilitating more reliable downstream cellular and spatial analyses. Additional qualitative results are presented in \textbf{Supplementary Figures~{\ref{fig_human_pancreas}, \ref{fig_human_lung}, and \ref{fig_mouse_colon}}}, and detailed quantitative results are provided in \textbf{Supplementary Tables~{\ref{table_spatial_analysis}, \ref{table_marker_recovery_compartment}, and \ref{table_marker_recovery_celltype}}}.

\begin{figure}
	\captionsetup{justification=justified, singlelinecheck=false}
	\centering
	\includegraphics[width=1\linewidth]{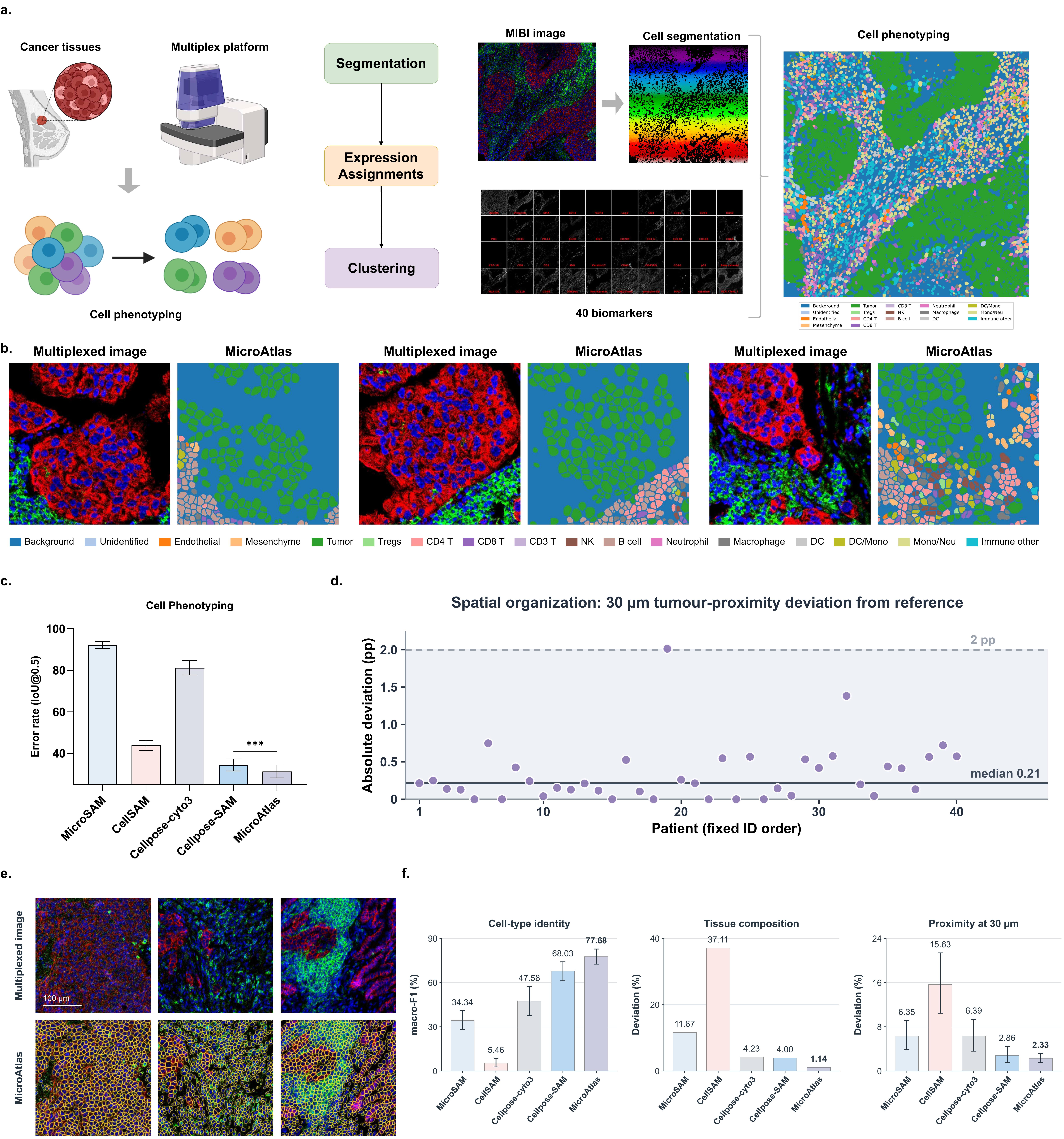}
	\caption{\textbf{MicroAtlas quantifies cell phenotypes, composition and spatial organization in protein imaging.} \textbf{a.} The analysis workflow for the TNBC-MIBI dataset~\cite{TNBC-MIBI}, comprising 41 patients and 40 protein markers. \textbf{b.} Qualitative segmentation results on the TNBC-MIBI dataset~\cite{TNBC-MIBI}. \textbf{c.} Whole-cell segmentation error rates across the reference cell categories, with 95\% CI. \textbf{d.} The absolute deviations in tumor--immune proximity. Proximity is the fraction of immune cells with a tumor-cell centroid within 30\,$\mu$m. The mean absolute deviation is 0.33\%, the solid and dashed lines indicate the median and the 2\% reference, respectively. \textbf{e.} Representative images and segmentation results from four public IMMUcan IMC examples~\cite{IMC}. \textbf{f.} Comparisons of three-group phenotype macro-F1, maximum composition deviation, and tumor--immune proximity deviation on IMC. Macro-F1 and spatial deviations are averaged across 13 fields and carry 95\% bootstrap confidence intervals over fields. Composition is calculated from pooled recovered gated cells with reference identities and is therefore shown without a field-level interval.
}
\label{fig_protein_results}
\end{figure}

\begin{figure}
	\captionsetup{justification=justified, singlelinecheck=false}
	\centering
	\includegraphics[width=0.85\linewidth]{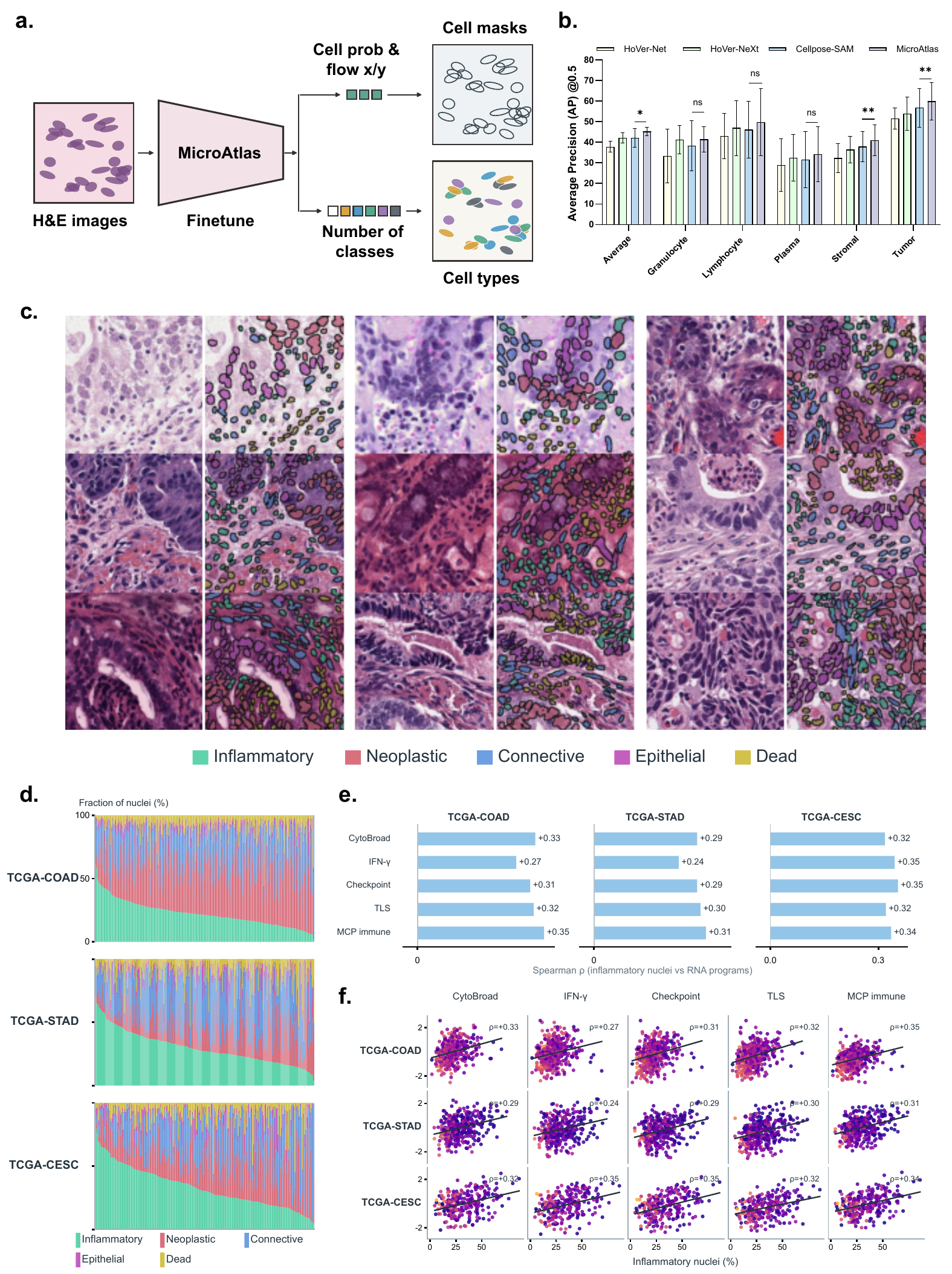}
	\caption{
    \textbf{MicroAtlas improves nuclear segmentation and classification in histological images.}
    \textbf{a.} Fine-tuning workflow for joint nuclear segmentation and classification.
    \textbf{b.} Five-fold cross-validation results on the NucSeg dataset~\cite{nucSeg} (1,706 images). We report AP@0.5 compared with Hover-Net~\cite{hovernet}, Hover-Next~\cite{Hover-next}, and Cellpose-SAM~\cite{cellpose4}.
    \textbf{c.} Representative H\&E images and corresponding nuclear segmentation and classification results from three TCGA cohorts (COAD, STAD, and CESC)~\cite{TCGA-COAD,TCGA-STAD,TCGA-CESC}, obtained using MicroAtlas fine-tuned on PanNuke~\cite{pannuke}.
    \textbf{d.} Patient-level nuclear-type compositions across TCGA-COAD ($n=422$), TCGA-STAD ($n=353$), and TCGA-CESC ($n=259$).
    \textbf{e.} Spearman correlations between the H\&E-derived inflammatory nuclear fraction and five bulk RNA immune programs (CytoBroad, IFN-$\gamma$, Checkpoint, TLS, and MCP immune) across the three cancer cohorts.
    \textbf{f.} Scatter plots illustrating the associations between the inflammatory nuclear fraction and individual RNA immune-program scores, with Spearman correlation coefficients ($\rho$) annotated. All RNA immune-program scores were derived from a unified pan-cancer log$_2$(TPM+1) expression matrix.
    }
	\label{fig_he_results}
\end{figure}

\subsection*{MicroAtlas quantifies cell phenotypes, composition and spatial organization in protein imaging}\label{sec_protein_profiling}

Accurate cell segmentation is essential for characterizing cellular phenotypes, population composition, and spatial organization within the tumor microenvironment~\cite{TNBC-MIBI,li2026cellular}. In multiplexed protein imaging, segmentation determines the cellular regions used for protein expression quantification and the spatial coordinates of individual cells, thereby directly influencing downstream cell-resolved analyses. To investigate the utility of MicroAtlas in this setting, we first evaluated its performance on the public TNBC-MIBI dataset~\cite{TNBC-MIBI} (\href{https://www.angelolab.com/mibi-data}{https://www.angelolab.com/mibi-data}), as shown in \textbf{Figure~\ref{fig_protein_results}a}. This dataset comprises 41 triple-negative breast cancer (TNBC) patients, with up to 40 protein markers and reference annotations covering 17 cellular phenotypes. We evaluated segmentation performance across these reference cell categories to assess the recovery of different cellular populations within the tumor microenvironment.

We compared MicroAtlas with four state-of-the-art cell segmentation models, including MicroSAM~\cite{microsam}, CellSAM~\cite{cellsam}, Cellpose-cyto3~\cite{cellpose3}, and Cellpose-SAM~\cite{cellpose4}. As shown in \textbf{Figure~\ref{fig_protein_results}c}, MicroAtlas achieves the lowest average segmentation error rate across the reference cell categories (31.27\%), compared with MicroSAM (92.20\%), CellSAM (43.85\%), Cellpose-cyto3 (81.30\%), and Cellpose-SAM (34.43\%). These results demonstrate that MicroAtlas achieves more accurate cell recovery across phenotypically diverse populations in TNBC tissues. Such improvements are particularly relevant to the analysis of the tumor microenvironment, where the detection and localization of immune and stromal cells are important for characterizing cellular composition and spatial relationships. Qualitative segmentation results are presented in \textbf{Figure~\ref{fig_protein_results}b and Supplementary Figure~\ref{fig_phenotype}}, with detailed quantitative results provided in \textbf{Supplementary Tables~\ref{table_cell_phenotyping} and \ref{table_per_class_error}}.

We further examined the consistency of tumor--immune spatial measurements derived from MicroAtlas segmentation. Specifically, we matched predicted cells to reference annotations and calculated the fraction of matched immune cells with at least one matched tumor-cell centroid within 30\,$\mu$m, retaining the reference cell identities for comparison. As shown in \textbf{Figure~\ref{fig_protein_results}d}, MicroAtlas achieves a mean absolute deviation of 0.33\% from the reference proximity measurements, with a median of 0.21\% and a maximum of 2.01\%. These results indicate that MicroAtlas preserves the relative spatial locations of recovered tumor and immune cells, providing a consistent basis for analyzing their spatial proximity. Per-patient results are reported in \textbf{Supplementary Table~\ref{table_tnbc_proximity_patients}}.

To further investigate the applicability of MicroAtlas to cell phenotyping across protein-imaging platforms, we evaluated four public IMMUcan examples acquired using Imaging Mass Cytometry (IMC)~\cite{IMC}. Representative segmentation results are shown in \textbf{Figure~\ref{fig_protein_results}e}. We extracted protein expression profiles from the segmentation masks generated by each model and assigned cellular phenotypes using a fixed classifier calibrated on the gated reference profiles. Missed reference cells were counted as errors. As shown in \textbf{Figure~\ref{fig_protein_results}f}, MicroAtlas achieves the highest mean field-level macro-F1 of 77.68\% for three major cellular populations, \emph{i.e.}, tumor, immune, and stromal cells, outperforming Cellpose-SAM (68.03\%), Cellpose-cyto3 (47.58\%), MicroSAM (34.34\%), and CellSAM (5.46\%). Moreover, MicroAtlas recovers an average of 74.6\% of gated reference cells at IoU$\geq$0.5 across the evaluated patients. These findings indicate that MicroAtlas-derived segmentation masks provide a more reliable basis for protein-based cell phenotype assignment in the evaluated IMC images.

Beyond individual cell phenotypes, we further assessed cellular population composition and tumor--immune spatial proximity. For population composition, we compared the relative proportions of recovered gated cells across the three major cellular groups using their reference identities. MicroAtlas achieves the smallest maximum absolute composition deviation of 1.14\%, compared with 4.00\% for Cellpose-SAM, 4.23\% for Cellpose-cyto3, 11.67\% for MicroSAM, and 37.11\% for CellSAM. We also evaluated the deviations in tumor--immune proximity using a 30\,$\mu$m distance threshold. Across 13 evaluated fields, MicroAtlas achieves the lowest mean absolute deviation of 2.33\%, compared with 2.86\%, 6.39\%, 6.35\%, and 15.63\% for Cellpose-SAM, Cellpose-cyto3, MicroSAM, and CellSAM, respectively. Detailed field-level results and 95\% confidence intervals are provided in \textbf{Supplementary Tables~\ref{table_imc_endpoint_summary}, \ref{table_imc_macro_f1_field}, and \ref{table_imc_proximity_composition}}. Together, these results demonstrate the utility of MicroAtlas for cell-resolved protein imaging analysis, spanning the recovery of phenotypically diverse cellular populations, protein-derived cell phenotyping, cellular composition profiling, and tumor--immune spatial characterization across different imaging platforms.

\subsection*{MicroAtlas improves nuclear segmentation and classification in histological images}\label{sec_he_profiling}

We next evaluated whether MicroAtlas can serve as a reliable measurement tool for cell-resolved profiling of tumor tissues in \rev{bright-field H\&E histology, extending the evaluation from molecular imaging to morphology-based nuclear composition profiling}. We fine-tuned MicroAtlas for joint nuclear segmentation and classification, as shown in \textbf{Figure~\ref{fig_he_results}a}. Specifically, we extended the pretrained segmentation heads with $n$ pixel-level classification heads ($n$ denotes the number of classes), which was trained with class-weighted cross-entropy alongside the existing flow and foreground losses. The details are in \textbf{Methods}. 

We first conducted 5-fold validation on an external dataset, \emph{i.e.}, NucSeg dataset~\cite{nucSeg}, as shown in \textbf{Figure~\ref{fig_he_results}b}. We compared MicroAtlas with Cellpose-SAM~\cite{cellpose4} using the same fine-tuning workflow. We also compared with two widely-used nuclear segmentation and classification models in H\&E images, \emph{i.e.}, Hover-Net~\cite{hovernet} and Hover-Next~\cite{Hover-next}. As shown in \textbf{Figure~\ref{fig_he_results}b}, MicroAtlas achieves 45.29\% AP@0.5 on average, clearly surpassing Hover-Net~\cite{hovernet} (37.82\%), Hover-Next~\cite{Hover-next} (42.21\%), and Cellpose-SAM~\cite{cellpose4} (42.16\%). The detailed results are shown in \textbf{Supplementary Table~\ref{table_nucseg_cv5_ap}}. Qualitative segmentation results are shown in \textbf{Supplementary Figure~\ref{fig_nucSeg_supple}}. These results demonstrated that with large-scale unlabeled microscopy images for pre-training, MicroAtlas can also improve joint nuclear segmentation and classification results in histological images.

To investigate whether cell-resolved information extracted from routine H\&E histology can reveal biologically meaningful variation in the tumor immune microenvironment, we examined the relationship between histology-derived nuclear composition and transcriptomic signatures of immune activity.
We fine-tuned MicroAtlas on the PanNuke dataset~\cite{pannuke} and applied it to 1,034 whole-slide H\&E images from three TCGA cohorts, \emph{i.e.}, TCGA-COAD~\cite{TCGA-COAD} (colon adenocarcinoma), TCGA-STAD~\cite{TCGA-STAD} (stomach adenocarcinoma), and TCGA-CESC~\cite{TCGA-CESC} (cervical squamous cell carcinoma).
As shown in \textbf{Figure~\ref{fig_he_results}c and d}, MicroAtlas enabled the identification and classification of individual nuclei across these tumor tissues, providing patient-level profiles of five nuclear categories.
To assess the biological relevance of these image-derived profiles, we investigated whether the inflammatory nuclear fraction was associated with five bulk RNA immune programs reflecting cytolytic activity, IFN-$\gamma$ signaling, immune checkpoint expression, tertiary lymphoid structure-associated signatures, and immune cell abundance.
As shown in \textbf{Figure~\ref{fig_he_results}e and f}, the inflammatory nuclear fraction consistently showed positive correlations with all five immune programs across the three cancer cohorts (Spearman $\rho = 0.235$--$0.355$).
These results suggest that nuclear composition profiles extracted from H\&E images capture variation associated with transcriptomic immune activity across different tumor types. Together, these findings highlight the potential of MicroAtlas for cell-resolved histological profiling of tumor tissues.

\subsection*{MicroAtlas supports morphological profiling of drug-perturbed cancer cells}\label{sec_morphological_profiling}

\rev{In high-content fluorescence microscopy,} we further investigated whether MicroAtlas can support the characterization of morphological responses in drug-perturbed cancer cells. Precise cell segmentation can transform microscopy images into high-dimensional single-cell phenotypic fingerprints~\cite{cellprofiler}, enabling the unbiased discovery of morphological biomarkers on drug response. We benchmarked state-of-the-art cell segmentation foundation models~\cite{microsam,cellsam,cellpose3,cellpose4} on morphological profiling using the U2OS-MoA dataset~\cite{u2osmoa1,u2osmoa2}, a Cell Painting screen of human U2OS osteosarcoma cells. U2OS-MoA profiles cells stained with five fluorescent channels (DNA, Mito, AGP, RNA, and ER) across 18 replicate 384-well plates, with 231 compounds dosed at 10\,$\mu$M and annotated with 10 mechanism-of-action (MoA) classes, yielding 7,710 fields of view in total (720 of which are DMSO negative controls). The MoA classes and their compound counts are listed in \textbf{Supplementary Table~\ref{tab:moa_list_u2os}}. The original studies on this screen~\cite{u2osmoa1,u2osmoa2} address MoA classification with supervised training, whereas we evaluate unsupervised clustering of segmentation-derived features. We used the same feature-processing and clustering workflow to evaluate the profiles obtained from each segmentation model. As shown in \textbf{Figure~\ref{fig_morphological_profiling}a}, our profiling pipeline consists of three steps, \emph{i.e.}, segmentation, feature extraction, and unsupervised clustering. Specifically, we first employed all cell segmentation foundation models~\cite{microsam,cellsam, cellpose3,cellpose4} to perform segmentation on these 7,710 fields (2,160$\times$2,160). Then, we extracted morphological features across 6 categories (Area Shape, Intensity, Texture, Granularity, Radial Distribution, and Correlation) and clustered the features into 10 groups using Agglomerative Clustering to measure the clustering quality, including Adjusted Rand Index (ARI)~\cite{ari} and Normalized Mutual Information (NMI)~\cite{nmi}. 
As shown in \textbf{Figure~\ref{fig_morphological_profiling}b and c}, MicroAtlas yields better clustering agreement with ground-truth MoA labels, indicating that MicroAtlas extracts more discriminative morphological features. Concretely, MicroAtlas achieves an ARI of 0.532 and an NMI of 0.647, surpassing MicroSAM (ARI 0.481, NMI 0.619), CellSAM (ARI 0.357, NMI 0.498), Cellpose-cyto3 (ARI 0.399, NMI 0.556), and Cellpose-SAM (ARI 0.421, NMI 0.579). The qualitative clustering map and the confusion matrix are shown in \textbf{Figure~\ref{fig_morphological_profiling}d and e}, respectively. The detailed results are shown in \textbf{Supplementary Table~{\ref{table_morphology_profiling}}}.

To elucidate the origin of this discriminative power, we further dissected which morphological features act as the key biomarkers driving MoA classification, as shown in \textbf{Figure~\ref{fig_morphological_profiling}f and g}. Specifically, we performed a feature-level statistical attribution on the MicroAtlas-derived profiles using Welch's $t$-test~\cite{Welch} with Bonferroni correction, requiring every biomarker to be simultaneously significant against the remaining MoA classes and against the dimethyl sulfoxide (DMSO) controls, and computing Cohen's $d$ effect size for each feature. As described in \textbf{Supplementary Table~{\rev{\ref{table_feature_importance_u2os}}}}, 233 significant biomarker features were identified across 10 MoA classes, with Intensity (92 features, 39.48\%) and Correlation (60 features, 25.75\%) jointly accounting for close to two-thirds of the biomarker landscape. We highlight that several of these top biomarkers are closely tied to segmentation quality. The Correlation family measures inter-channel co-localization, including Manders coefficients and Pearson correlation, which compute per-pixel signal overlap between channels strictly within the masked region. Boundary contraction excludes genuine co-stained pixels, whereas boundary expansion introduces background signals, both of which can bias co-localization measurements. The Intensity family computes summary statistics of per-pixel signals within the masked region, so any pixel-set error propagates into quantiles such as the minimum Mito intensity. Likewise, AreaShape features directly quantify the geometric properties of the mask itself, making them the most sensitive to boundary placement. More accurate segmentation therefore enables faithful measurement of these biomarkers, revealing the mechanistic link between segmentation quality and downstream biomarker discovery. Since MicroAtlas produces more accurate cell masks, it can reliably capture the biomarkers that carry the strongest phenotypic signal. 

\begin{figure}
	\captionsetup{labelformat=empty}
	\centering
	\includegraphics[width=0.95\linewidth]{fig/fig6.pdf}
	\caption{}
\end{figure}
\clearpage
\begin{figure}
	\ContinuedFloat
	\captionsetup{justification=justified, singlelinecheck=false}
	\caption{\textbf{MicroAtlas uncovers discriminative biomarkers for morphological profiling}. 
    \textbf{a.} We used the U2OS-MoA dataset~\cite{u2osmoa1,u2osmoa2} for evaluating morphological profiling. The evaluation pipeline includes three steps, \emph{i.e.}, segmentation, feature extraction, and unsupervised clustering. PCA denotes Principal Component Analysis~\cite{pca}, UMAP denotes Uniform Manifold Approximation and Projection~\cite{umap}, and MoA denotes Mechanisms of Action. \textbf{b.} The Adjusted Rand Index (ARI)~\cite{ari} results of unsupervised clustering.
    \textbf{c.} The Normalized Mutual Information (NMI)~\cite{nmi} results of unsupervised clustering.
    \textbf{d.} The qualitative UMAP results of clustering using the segmentation results of MicroAtlas. 
    \textbf{e.} The confusion matrix of clusters and ground-truth MoA classes using the segmentation results of MicroAtlas. 
    \textbf{f.} Heatmap of the top discriminative morphological features for each MoA class, measured by the absolute Cohen's d of each feature between the class and all others. Columns show the top important features per MoA class, grouped by feature category, revealing class-specific morphological signatures, \emph{e.g.}, endoplasmic reticulum intensity changes for tubulin polymerization inhibitors and nuclear radial distribution alterations for HDAC inhibitors. The feature naming scheme is presented in \textbf{Supplementary Table~\ref{table_feature_naming}}.
    \textbf{g.} Representative fields per MoA class, in which each segmented cell is colored by its z-score of the top attributed feature.
    \textbf{h.} The qualitative segmentation results of all 5 evaluated models. 
    }
	\label{fig_morphological_profiling}
\end{figure}

We present qualitative comparisons in \textbf{Figure~\ref{fig_morphological_profiling}h}. It can be seen that CellSAM~\cite{cellsam} and Cellpose-cyto3~\cite{cellpose3} deliver poor segmentation results in this dataset, which fail to clearly outline the boundary and also miss many cells. MicroSAM~\cite{microsam} yields better segmentation masks than Cellpose-SAM~\cite{cellpose4}, which also achieves the second-best ARI and NMI. We observed that Cellpose-SAM~\cite{cellpose4} generates many fragmented masks, over-segmenting the noisy and diffuse cytoplasmic staining in the AGP channel into numerous small instances. Notably, these fragments do not correspond to any real cell objects, and they substantially inflate the object count while contributing morphological features dominated by background texture rather than genuine cellular structure. As a result, the per-cell features extracted from these spurious objects act as noise in downstream aggregation and clustering, degrading the discriminability of the resulting morphological profiles, which is consistent with its lower ARI and NMI. In contrast, MicroAtlas largely alleviates this failure mode through noise-injection knowledge distillation, which trains the student to reproduce the teacher's predictions and feature representations on cytoplasmic-channel inputs corrupted by synthetic photon noise and blur. This teaches the model to suppress background fluctuations instead of mistaking them for cell boundaries, yielding coherent whole-cell masks and clean per-cell features that facilitate the downstream biological analysis.

We highlight that the improved performance of MicroAtlas also originates from the usage of large-scale datasets, \emph{i.e.}, our curated MicroAtlas-2B dataset includes similar data to the U2OS-MoA dataset~\cite{u2osmoa1,u2osmoa2}. Specifically, idr0036~\cite{idr36} and idr0133~\cite{idr133} both profile U2OS cells with the same 5-channel cell painting assay. Both datasets share the same cell line, the same staining protocol, and the same multi-channel imaging geometry as the U2OS-MoA dataset~\cite{u2osmoa1,u2osmoa2}, providing MicroAtlas with extensive exposure to the morphological signatures characteristic of cell painting screens. In comparison, existing labeled datasets used by prior cell segmentation foundation models~\cite{microsam,cellpose3,cellpose4} lack a sufficient quantity of such data. These results substantiate our motivation, \emph{i.e.}, training on massive and diverse data can effectively extend the model's abilities. 

\begin{figure}
	\captionsetup{justification=justified, singlelinecheck=false}
	\centering
	\includegraphics[width=0.95\linewidth]{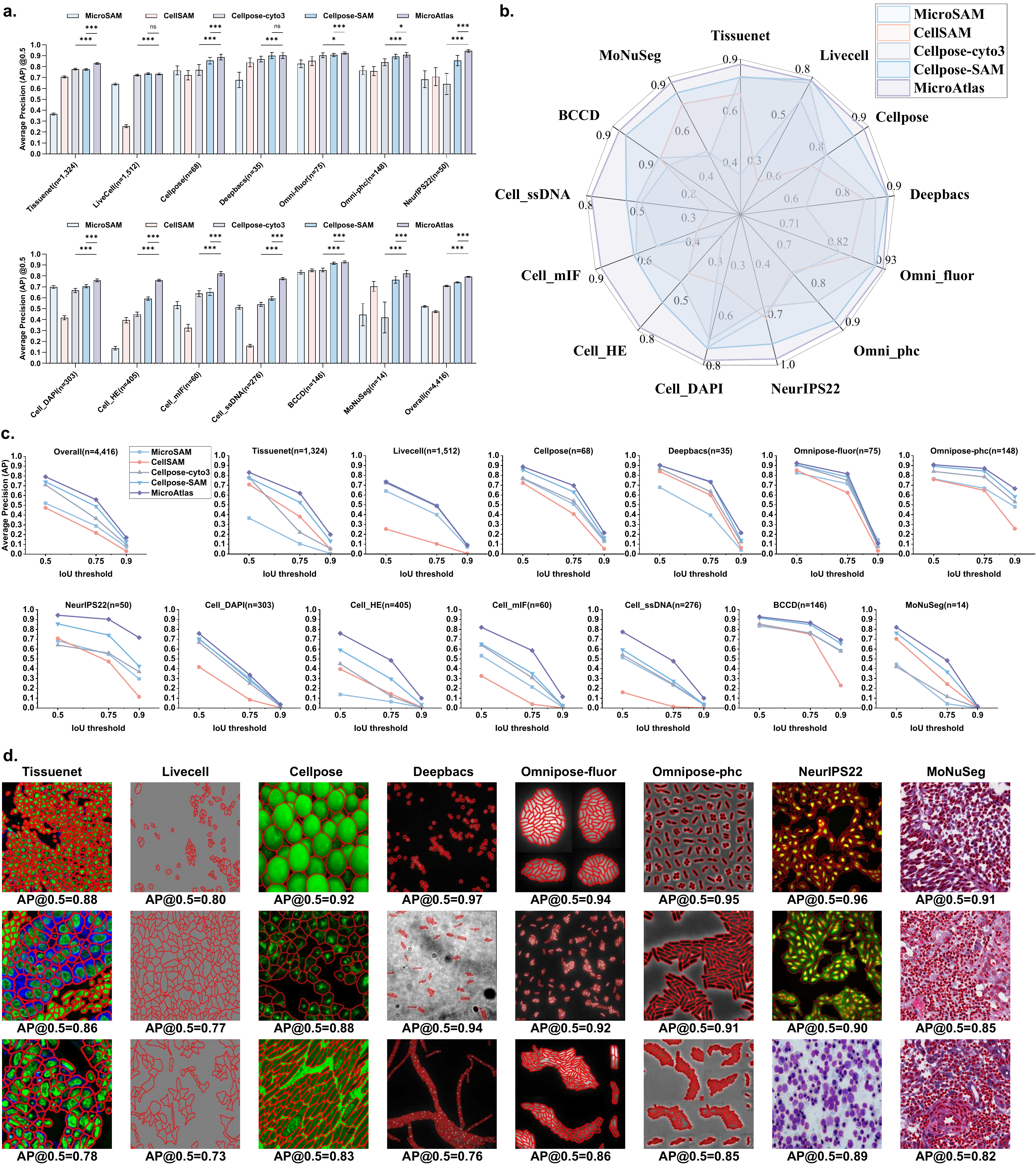}
	\caption{\textbf{Large-scale unlabeled microscopy images enable generalizable cell segmentation.} \textbf{a.} Comparisons with state-of-the-art cell segmentation foundation models~\cite{microsam,cellsam,cellpose3,cellpose4}. We show the results of AP@0.5 with 95\% Confidence Interval (CI) on the test sets of 13 segmentation datasets~\cite{tissuenet,livecell,cellpose3,deepbacs,omnipose,NeurIPS22,cellbindb,bccd,monuseg}. The AP@0.5 is the Average Precision (AP) of the segmentation at an IoU threshold of 0.5. \textbf{b.} Radar chart comparisons with state-of-the-art cell segmentation foundation models~\cite{microsam,cellsam,cellpose3,cellpose4}. \textbf{c.} We show the comparisons of AP results using different IoU thresholds \emph{i.e.}, 0.5, 0.75, and 0.9, following previous works~\cite{cellpose3,cellpose4}. \textbf{d.} Qualitative segmentation results of MicroAtlas. We show the results on 8 representative datasets~\cite{tissuenet,livecell,cellpose3,deepbacs,omnipose,NeurIPS22,monuseg}, covering different cellular imaging data. 
}
\label{fig_seg_results}
\end{figure}

\subsection*{Large-scale unlabeled microscopy images enable generalizable cell segmentation}\label{sec_segmentation_coverage}

\rev{To assess the segmentation generalization underlying these profiling applications, we} evaluated MicroAtlas on 13 cell segmentation datasets, covering different tissues, cell types, and imaging modalities (\textbf{Figure~\ref{fig_seg_results}}). We report the performance on 9 internal~\cite{tissuenet,livecell,cellpose3,deepbacs,omnipose,NeurIPS22,monuseg,bccd} and 4 external datasets~\cite{cellbindb}. In total, there are 4,416 images across different tissues and \rev{microscopy modalities} for evaluation. The details of the test datasets are shown in \textbf{Supplementary Table~\ref{table_labeled_dataset}}. 

The comparisons of segmentation performance are shown in \textbf{Figure~\ref{fig_seg_results}}. It can be seen that compared with state-of-the-art cell segmentation foundation models~\cite{microsam,cellsam,cellpose3,cellpose4}, our MicroAtlas can achieve better performance on these datasets. Among prior foundation models~\cite{microsam,cellsam,cellpose3,cellpose4}, Cellpose-SAM~\cite{cellpose4} yields the most competitive results. With large-scale microscopy images for training, MicroAtlas further pushes the limits of cell segmentation and surpasses Cellpose-SAM~\cite{cellpose4}. On 13 segmentation datasets, MicroAtlas outperforms Cellpose-SAM~\cite{cellpose4} by an average of 5.12\% AP@0.5, with a two-sided t-test $p$-values $p<1\times10^{-3}$. 
Specifically, on the 9 internal datasets (3,372 testing images, 664,689 cells)~\cite{tissuenet,livecell,cellpose3,deepbacs,omnipose,NeurIPS22,monuseg,bccd}, MicroAtlas outperforms Cellpose-SAM~\cite{cellpose4} by 2.41\% AP@0.5. While on the 4 external datasets (1,044 testing images, 107,936 cells)~\cite{cellbindb}, MicroAtlas surpasses Cellpose-SAM~\cite{cellpose4} by 13.86\% AP@0.5, indicating that MicroAtlas can generalize better on external datasets. We also show comparisons of AP results using different IoU thresholds (0.5, 0.75, and 0.9) in \textbf{Figure~\ref{fig_seg_results}c}. Qualitative segmentation results of MicroAtlas on 8 representative datasets~\cite{tissuenet,livecell,cellpose3,deepbacs,omnipose,NeurIPS22,monuseg} are shown in \textbf{Figure~\ref{fig_seg_results}d}. The detailed results are shown in \textbf{Supplementary Table~\ref{table_cell_segmentation}}.

Compared with state-of-the-art cell segmentation foundation models~\cite{microsam,cellsam,cellpose3,cellpose4}, MicroAtlas fundamentally differs in its utilization of large-scale unlabeled microscopy images. This key distinction enables it to stand out as the top-performing foundation model for cell segmentation. Prior works~\cite{microsam,cellsam,omnipose,cellotype,cellpose1,cellpose4} largely concentrated on designing novel network architectures to boost the performance of cell segmentation. Moving beyond architectural innovations, this work pioneers a new direction by harnessing large-scale unlabeled microscopy images to advance cell segmentation. 
Without requiring massive manual annotations, we effectively leverage readily available public unlabeled data through a simple-yet-effective semi-supervised learning paradigm. Quantitative segmentation results demonstrate that incorporating large-scale unlabeled microscopy images into training substantially improves cell segmentation performance, which validates the core motivation of this work.

\section*{Discussion}

\rev{Cell-resolved profiling across microscopy modalities is essential for characterizing cellular heterogeneity through complementary molecular, spatial, and morphological measurements.} Despite rapid advances in \rev{molecular and morphological imaging technologies}, obtaining reliable cell-level measurements \rev{from heterogeneous images} remains challenging. Segmentation errors can affect molecular signal assignment, cellular phenotyping, and the characterization of spatial relationships between cells. Addressing these challenges requires a cell segmentation model that generalizes across heterogeneous imaging conditions and provides a transferable foundation for downstream biological analyses. In this study, we developed MicroAtlas by leveraging large-scale unlabeled microscopy images and demonstrated its utility \rev{in} spatial transcriptomics, multiplexed protein imaging, nuclear segmentation and classification in histological images, and morphological profiling of drug-perturbed cancer cells. \rev{Across these applications, MicroAtlas provides a solid segmentation foundation for modality-specific profiling workflows.}

A central finding of our study is that expanding the scale and diversity of microscopy training data provides an effective strategy for improving cell segmentation generalization. Existing cell segmentation models are largely constrained by the limited diversity of manually annotated datasets, which cannot adequately represent the heterogeneous cellular appearances encountered across biological imaging conditions. By constructing MicroAtlas-2B from 45 diverse microscopy data sources, we substantially broaden the range of cellular morphologies, tissue structures, staining patterns, and imaging modalities represented during training. Through pseudo-label-based semi-supervised learning and model distillation, MicroAtlas transfers segmentation knowledge to this broader data distribution, improving its performance across heterogeneous imaging conditions. The larger improvements observed on external segmentation datasets further highlight the value of leveraging diverse unlabeled data for learning transferable segmentation representations. Importantly, such generalization is particularly relevant to cell-resolved profiling, where variations in tissue architecture and imaging conditions may otherwise introduce inconsistencies into downstream cellular measurements.

The biological implications of accurate cell segmentation extend beyond the delineation of individual cell boundaries. In spatial transcriptomics, segmentation determines how transcripts are assigned to individual cells, whereas in multiplexed protein imaging, it defines the cellular regions used for protein quantification and the spatial coordinates used to characterize cell--cell relationships. Different segmentation errors can therefore influence downstream analyses in distinct ways. Missed or inaccurately delineated cells may reduce molecular signal recovery, while the merging of neighboring cells can introduce signals from different cellular populations into the same segmented object. These errors are particularly consequential in heterogeneous tumor tissues, where tumor, immune, and stromal cells exhibit distinct molecular phenotypes and spatial distributions. Our findings show that MicroAtlas achieves more consistent transcript assignment and marker recovery in spatial transcriptomics, while facilitating cell phenotyping, population composition analysis, and tumor--immune spatial characterization in multiplexed protein imaging. Together, these results illustrate how generalizable cell segmentation contributes to more reliable molecular and spatial measurements, highlighting the importance of evaluating segmentation models through their downstream biological utility.

Routine H\&E histology provides a complementary perspective on tumor heterogeneity by revealing cellular morphology and tissue architecture without requiring direct molecular measurements. Extracting quantitative information from these images requires accurate nuclear segmentation and classification to characterize the composition of different cellular populations within tumor tissues. Through task-specific fine-tuning, MicroAtlas extends its capabilities to joint nuclear segmentation and classification, allowing the extraction of nuclear composition profiles from H\&E images. The observed positive correlations between H\&E-derived inflammatory nuclear fractions and transcriptomic immune programs across three cancer cohorts suggest that these profiles capture biologically relevant variation associated with immune activity in the tumor microenvironment. These findings extend the biological utility of MicroAtlas to routine histological imaging, connecting quantitative nuclear composition with molecular characteristics of tumor tissues.

\rev{High-content fluorescence microscopy provides a further setting for cell-resolved profiling, in which} accurate cell segmentation is important for characterizing morphological responses of cancer cells to pharmacological perturbations. High-content morphological profiling relies on precise cellular boundaries to extract quantitative features describing cell shape, intensity distributions, texture, and inter-channel relationships. Inaccurate boundaries or fragmented cell masks can introduce background signals, exclude biologically relevant cellular regions, and distort the resulting morphological feature distributions. By learning from diverse microscopy images, including imaging conditions relevant to high-content screening, MicroAtlas produces more coherent cell masks and facilitates the extraction of discriminative morphological features in drug-perturbed cancer cells. The greater agreement between morphology-derived clusters and known drug mechanisms of action suggests that accurate segmentation can better preserve phenotypic information for downstream morphological analysis. 

One limitation of MicroAtlas is that, compared with existing cell segmentation foundation models~\cite{microsam,cellsam,cellpose3,cellpose4}, MicroAtlas demands greater data storage and computational cost for training. Scaling from million- to billion-level datasets inevitably increases storage requirements, and training on larger-scale data naturally extends training time compared with prior models. Nevertheless, we emphasize that this substantial training cost is a one-time upfront investment that we have already undertaken. We release the pretrained MicroAtlas model as a ready-to-use foundation model for cell segmentation, enabling the broader community to benefit from large-scale pretraining without repeating the associated computational investment.

Moving forward, our findings highlight the potential of large-scale unlabeled microscopy data to advance cell-resolved profiling across increasingly diverse biological imaging technologies. Further progress will depend not only on expanding the diversity of available microscopy data but also on developing more effective strategies for learning transferable cellular representations and evaluating their utility in downstream biological analyses. In particular, conventional segmentation benchmarks may not fully capture how differences in cellular delineation influence molecular signal assignment, cellular phenotyping, nuclear composition, spatial organization, and morphological profiling. Incorporating biologically meaningful measurements into the evaluation of cell segmentation foundation models could therefore provide a more comprehensive assessment of their practical value. By releasing MicroAtlas-2B and MicroAtlas, we aim to facilitate the development of increasingly generalizable segmentation models and their application to \rev{more effective cell-resolved profiling across microscopy modalities}.

\section*{Methods}
\label{sec_method}

\subsection*{Dataset construction}

Dataset construction is a crucial part of our MicroAtlas's development. In this work, we leverage both labeled and unlabeled datasets for cell segmentation training. \rev{Together, these datasets cover fluorescence, bright-field, phase-contrast, and mass-spectrometry-based imaging, as detailed in Supplementary Tables~\ref{table_labeled_dataset} and \ref{table_idr_dataset}.} For labeled datasets, we followed the settings of Cellpose-SAM~\cite{cellpose4} and involved a total of 18 labeled datasets in training, \emph{i.e.}, Tissuenet~\cite{tissuenet}, Livecell~\cite{livecell}, Cellpose~\cite{cellpose3}, DeepBacs~\cite{deepbacs}, Omnipose-fluor~\cite{omnipose}, Omnipose-phc~\cite{omnipose}, NeurIPS22-Challenge~\cite{NeurIPS22}, BCCD~\cite{bccd}, MoNuSeg~\cite{monuseg}, MoNuSAC~\cite{monusac}, CryNuSeg~\cite{crynuseg}, NuInSeg~\cite{nuinsseg}, CPM-TNBC~\cite{CPM}, CoNIC~\cite{conic}, PanNuke~\cite{pannuke}, LynSec~\cite{LynSec}, IHCTMA~\cite{IHCTMA}, and YeaZ~\cite{yeaz}. For Tissuenet~\cite{tissuenet}, Livecell~\cite{livecell}, Cellpose~\cite{cellpose3}, DeepBacs~\cite{deepbacs}, Omnipose-fluor~\cite{omnipose}, Omnipose-phc~\cite{omnipose}, NeurIPS22-Challenge~\cite{NeurIPS22}, BCCD~\cite{bccd}, and MoNuSeg~\cite{monuseg}, we adopted the official splits of training and test sets. For MoNuSAC~\cite{monusac}, CryNuSeg~\cite{crynuseg}, NuInSeg~\cite{nuinsseg}, CPM-TNBC~\cite{CPM}, CoNIC~\cite{conic}, PanNuke~\cite{pannuke}, LynSec~\cite{LynSec}, IHCTMA~\cite{IHCTMA}, and YeaZ~\cite{yeaz}, we included all of the images in training following the settings of Cellpose-SAM~\cite{cellpose4}.
The details of the used labeled datasets are listed in \textbf{Supplementary Table~\ref{table_labeled_dataset}}. Totally, there are 24,919 images (3,650,339 masks) for training and 4,416 images (772,625 masks) for testing. We also confirmed that these datasets do not overlap with the unlabeled datasets from the OpenMicroscopy platform~\cite{openmicro}.

We curated our MicroAtlas-2B dataset from the OpenMicroscopy platform~\cite{openmicro} (\href{https://idr.openmicroscopy.org}{https://idr.openmicroscopy.org}). Our MicroAtlas-2B includes 5 million microscopy images from 45 different sources of cellular imaging data~\cite{idr1,idr2,idr3,idr6,idr7,idr8,idr9,idr10,idr11,idr12,idr16,idr17,idr19,idr20,idr22,idr25,idr26,idr28,idr30,idr33,idr34,idr35,idr36,idr37,idr43,idr56,idr69,idr71,idr72,idr76,idr78,idr80,idr88,idr90,idr93,idr112,idr119,idr120,idr123,idr128-129,idr133,idr139,idr143,idr160}, covering diverse types of cells, tissues, stains, and imaging modalities. The details of these 45 datasets are listed in \textbf{Supplementary Table~\ref{table_idr_dataset}}, including the imaging method, targets, sizes, number of images, and number of masks. 
In the curation of the MicroAtlas-2B dataset, the most important step was to generate pseudo masks for these unlabeled images. We first evaluated 4 existing cell segmentation foundation models, \emph{i.e.}, MicroSAM~\cite{microsam}, CellSAM~\cite{cellsam}, Cellpose-cyto3 (Cellpose 3)~\cite{cellpose3}, and Cellpose-SAM (Cellpose 4)~\cite{cellpose4}, by applying them to all 45 datasets. Among them, Cellpose-SAM~\cite{cellpose4} stands out as the top performer in generating high-quality masks. Using the masks produced by Cellpose-SAM~\cite{cellpose4}, we discarded images that lacked cells. Specifically, we applied a simple filtering strategy to remove images that were smaller than 256$\times$256 or had fewer than 10 masks. We also held out a small subset for visualization. In total, we finally constructed a dataset comprising 5,029,926 images and 2,024,875,953 masks. These pseudo masks then serve as a bridge to transfer the segmentation knowledge from a strong teacher model to our student model (MicroAtlas model).

\subsection*{MicroAtlas model}

\textbf{Model architecture}. Cell segmentation is generally based on an instance segmentation model architecture~\cite{cellpose1,hovernet}. For fair comparisons with the state-of-the-art model~\cite{cellpose4}, we simply adopt the same architecture as Cellpose-SAM~\cite{cellpose4}. Specifically, we used a ViT-L transformer from the Segment Anything Model~\cite{sam}, which was customized by Cellpose-SAM~\cite{cellpose4}. This model has 24 blocks and an embedding dimension of 1,024. Each block contains the standard attention and MLP layers. Following Cellpose-SAM~\cite{cellpose4}, we used an input size of 256$\times$256 and a patch size of 8$\times$8. We also adopted a transposed convolution layer to revert the embeddings back into pixel space (3$\times$256$\times$256) to predict three pixel maps corresponding to cell probabilities, horizontal and vertical flows, following previous works~\cite{cellpose1,cellpose2,cellpose3,cellpose4}.

\textbf{Model training}. To leverage both labeled and unlabeled data for training, we propose a simple-yet-effective semi-supervised learning framework, as shown in \textbf{Figure~\ref{fig_overview}d}. Specifically, both labeled and unlabeled images are input to the model training, using the manually annotated masks and the generated pseudo masks for supervision, respectively. For the supervision of segmentation training, we simply adopted the same training objective as the Cellpose-series models~\cite{cellpose1,cellpose2,cellpose3,cellpose4}. 
Specifically, the model outputs three pixel-level maps: a cell probability map $\hat{\mathbf{c}} \in \mathbb{R}^{H \times W}$ and two flow maps $\hat{\mathbf{f}} \in \mathbb{R}^{2 \times H \times W}$ (horizontal and vertical). The supervised segmentation loss $\mathcal{L}_{\text{sup}}$ consists of a binary cross-entropy term for cell classification and a mean squared error term for flow regression:
\begin{equation}
\mathcal{L}_{\text{sup}} = \mathcal{L}_{\text{cell}} + \mathcal{L}_{\text{flow}}.
\label{eq:sup_loss}
\end{equation}
Here, we denote the $\mathcal{L}_{\text{sup}}$ for labeled and unlabeled images as $\mathcal{L}_{\text{sup-labeled}}$ and $\mathcal{L}_{\text{sup-unlabeled}}$, respectively. Thus, the total semi-supervised objective is:
\begin{equation}
\mathcal{L}_{\text{semi}} = \mathcal{L}_{\text{sup-labeled}} + \mathcal{L}_{\text{sup-unlabeled}}.
\label{eq:semi_loss}
\end{equation}

However, in our preliminary experiments, we observed that directly using $\mathcal{L}_{\text{semi}}$ did not yield significant improvements (ablation studies in \textbf{Supplementary Table~\ref{table_ablation1}}). We concluded that although Cellpose-SAM~\cite{cellpose4} can generate relatively high-quality pseudo segmentation masks, noisy labels inevitably remain. These challenges are widely witnessed in semi-supervised learning~\cite{yang2023revisiting,yang2025unimatch,wu2023querying}, as it is difficult to employ manual quality control for a large-scale unlabeled dataset. 
Although previous semi-supervised learning works~\cite{wu2023querying,yang2022st++,wang2022semi} proposed some quality control strategies to alleviate the impact of noisy pseudo labels, we observed that it is significantly time-consuming for a large-scale dataset like our MicroAtlas-2B. In addition, these quality control strategies generally require specific designs for specific types of datasets, while there are 45 diverse datasets in our MicroAtlas-2B. For example, a strategy may select high-quality samples in dataset A but discard high-quality samples in dataset B.
Here we first employ a simple threshold-based quality control strategy to evaluate the performance. Specifically, we perform image-level selection by assigning each unlabeled image a confidence score and discarding low-confidence ones before training. At pseudo-mask generation time, we save the mean cell probability of each image as a per-image confidence score, and apply a threshold to keep only the high-confidence images for training. For setting the threshold, a practical choice is a percentile-based cutoff (\emph{e.g.}, the 25th or 50th percentile of the score distribution), which can automatically adapt to different datasets and avoids hand-picking an absolute value. The results are shown in \textbf{Supplementary Table~\ref{table_ablation_quality_control}}, where we found that this strategy yields even worse performance. We conclude that the mean cell probability mainly reflects the foreground density of an image rather than the correctness of the predicted masks: it essentially selects images that contain many confidently detected cells and discards sparse or low-contrast ones, regardless of whether their pseudo masks are actually accurate. Such filtering therefore does not perform genuine quality control, but instead removes valuable and diverse training data from the unlabeled pool, reducing the domain coverage that semi-supervised training relies on.

Recent advances~\cite{sohn2020fixmatch,da1,da2,yang2023revisiting,yang2025unimatch} proposed that adding strong data augmentation to the images for consistency regularization is a more efficient and effective way to learn robust representations with noisy pseudo labels, which generally outperforms complex quality control designs.
Inspired by these works~\cite{sohn2020fixmatch,da1,da2,yang2023revisiting,yang2025unimatch}, we proposed to inject strong data augmentation on the unlabeled microscopy images during training. In this way, we can compel our model to actively learn robust representations from these augmented microscopy images, which effectively improves the model's abilities. Specifically, following the settings of Cellpose3~\cite{cellpose3}, we applied a combination of strong augmentations to the unlabeled microscopy images: (1) Poisson noise (probability 0.7); (2) Random Gaussian blur (probability 0.7, scale factor $g=1.0$); and (3) gamma transformation. 
By adding noise to the images, we further employed an auxiliary supervision for teacher-student model distillation, which aligns the features of noisy unlabeled images with those of clean images extracted from a strong teacher model, \emph{i.e.}, Cellpose-SAM~\cite{cellpose4}. The distillation loss $\mathcal{L}_{\text{distill}}$ enforces feature-level consistency between the teacher model (fed with clean images) and the student model (fed with noise-augmented images). Specifically, given the intermediate feature maps $\mathbf{F}_{\text{T}}$ and $\mathbf{F}_{\text{S}}$ extracted from the teacher and student models, we divided them into non-overlapping local patches of size $8 \times 8$. For each patch, we computed a cosine self-attention matrix $\mathbf{A} \in \mathbb{R}^{P \times P}$ (where $P = 64$ is the patch size in pixels):
\begin{equation}
\mathbf{A}^{(b,n)}_{ij} = \frac{(\mathbf{F}^{(b,n)}_i)^{\top} \mathbf{F}^{(b,n)}_j}{\|\mathbf{F}^{(b,n)}_i\| \cdot \|\mathbf{F}^{(b,n)}_j\|},
\label{eq:distill_attn}
\end{equation}
\noindent where $b$ indexes the batch, $n$ indexes the local patch, and $i,j$ index spatial positions within the patch. The distillation loss was then defined as the root mean squared error between the teacher and student attention matrices across all patches and batches:
\begin{equation}
\mathcal{L}_{\text{distill}} = \sqrt{ \frac{1}{B N P^2} \sum_{b=1}^{B} \sum_{n=1}^{N} \sum_{i=1}^{P} \sum_{j=1}^{P} \big( \mathbf{A}^{(b,n)}_{\text{T},ij} - \mathbf{A}^{(b,n)}_{\text{S},ij} \big)^2 },
\label{eq:distill_loss}
\end{equation}
\noindent where $B$ is the batch size and $N$ is the number of local patches per image. This loss encourages the student to learn noise-invariant feature representations that preserve the local structural relationships captured by the teacher. Thus, the final loss $\mathcal{L}_{\text{total}}$ is:
\begin{equation}
\mathcal{L}_{\text{total}} = \mathcal{L}_{\text{semi}} + \lambda_{\text{distill}} \, \mathcal{L}_{\text{distill}}.
\label{eq:total_loss}
\end{equation}
where $\lambda_{\text{distill}}$ is the coefficient of $\mathcal{L}_{\text{distill}}$. 

We conducted ablation studies of $\lambda_{\text{distill}}$, and empirically set $\lambda_{\text{distill}}=1$. We also conducted ablation studies to evaluate the effectiveness of semi-supervised learning, including the augmentation of unlabeled images and the usage of model distillation. The results are shown in \textbf{Supplementary Tables~\ref{table_ablation1} and \ref{table_ablation2}}. Specifically, we randomly sampled 10,000, 100,000, and 1,000,000 in the total 5 million unlabeled images for training, while maintaining an equal sampling proportion from each source dataset. The results are shown in \textbf{Supplementary Table~\ref{table_ablation_scale}} and \textbf{Supplementary Figure~\ref{fig_scaling}}. We observed that, when scaling from 0 to 10,000 unlabeled images, the improvements are obvious. However, the improvements become marginal when scaling from 1 million to 5 million images (+1.19\% AP@0.5). These results indicate that the performance gains from scaling unlabeled data exhibit diminishing returns. This indicates that there remains considerable room to design more advanced semi-supervised algorithms that can better exploit large amounts of unlabeled data, potentially overcoming the observed saturation and unlocking further improvements.

During training, we used randomly initialized parameters of the model. We trained the model with the AdamW optimizer~\cite{adamw} with a learning rate of 1e-4. The weight decay parameter was set to 0.1. We used a batch size of 64, divided into 8 NVIDIA H800 GPUs (80G). The model was trained for 500 epochs, which required about 320 hours in total. For each epoch, all of the labeled images are input, and we randomly sample 1,000 images for each unlabeled dataset (45,000 unlabeled images per epoch in total). We followed the settings of Cellpose-SAM~\cite{cellpose4} to pre-process the images. Concretely, images were randomly rotated,
flipped, and randomly cropped to an image size of 256$\times$256. For single-channel images, grayscale conversion was done by replicating the non-zero channel across all three channels. We also followed the settings of Cellpose-SAM~\cite{cellpose4} in testing. During testing, we used a 256$\times$256 image size. We did not perform test-time augmentations for fair comparisons, and the tile overlap of 0.1 was used for images with large sizes (larger than 256$\times$256).

\textbf{Fine-tuning for joint nuclear segmentation and classification}.
We separately fine-tuned MicroAtlas on the PanNuke~\cite{pannuke} and NucSeg~\cite{nucSeg} datasets for joint nuclear segmentation and classification, using the respective five-class nuclear annotations of each dataset.
Specifically, we retained the three pretrained segmentation outputs (two flows and cell probability) and added six pixel-level output channels for the five nuclear classes and background.
We trained the resulting nine-channel network using the existing flow and foreground losses together with a class-weighted cross-entropy loss.
The classification weights were set to the inverse pixel frequencies estimated from the respective fine-tuning training splits.
RGB images and aligned instance masks, class labels, and flow targets were processed at a resolution of 256$\times$256 with normalization and random geometric augmentation.
We fine-tuned the models for 50 epochs using AdamW~\cite{adamw}, with a constant learning rate of $1\times10^{-4}$ and a weight decay of 0.1.

\subsection*{Evaluation}
\label{sec_evaluation}

\textbf{Comparison methods}. We compared MicroAtlas with state-of-the-art cell segmentation foundation models, including MicroSAM (ViT-L)~\cite{microsam}, CellSAM~\cite{cellsam}, Cellpose-cyto3 (Cellpose 3)~\cite{cellpose3}, and Cellpose-SAM (Cellpose 4)~\cite{cellpose4}. 
For all of these four foundation models, we directly used their official pre-trained parameters and settings for fair comparisons. During inference, MicroSAM (ViT-L)~\cite{microsam} and CellSAM~\cite{cellsam} used an image size of 512$\times$512, Cellpose-cyto3 (Cellpose 3)~\cite{cellpose3} uses a default image size of 224$\times$224. Our MicroAtlas followed the setting of Cellpose-SAM~\cite{cellpose4}, which adopts an image size of 256$\times$256.
In \textbf{Supplementary Table~\ref{table_computation_costs}}, we compared these models in model parameters, data storage, training time, and inference GFLOPs. 

\textbf{Evaluation of cell segmentation}. We evaluated the segmentation performance on 9 internal and 4 external datasets, including Tissuenet~\cite{tissuenet}, Livecell~\cite{livecell}, Cellpose~\cite{cellpose3}, DeepBacs~\cite{deepbacs}, Omnipose-fluor~\cite{omnipose}, Omnipose-phc~\cite{omnipose}, NeurIPS22-benchmark~\cite{NeurIPS22}, BCCD~\cite{bccd}, MoNuSeg~\cite{monuseg}, CellBinDB-mIF~\cite{cellbindb}, CellBinDB-ssDNA~\cite{cellbindb}, CellBinDB-DAPI~\cite{cellbindb}, and CellBinDB-HE~\cite{cellbindb}. Specifically, CellBinDB-mIF~\cite{cellbindb}, CellBinDB-ssDNA~\cite{cellbindb}, CellBinDB-DAPI~\cite{cellbindb}, and CellBinDB-HE~\cite{cellbindb} are held-out external datasets, where we used the whole datasets for testing.
The details of evaluation datasets are listed in \textbf{Supplementary Table~\ref{table_labeled_dataset}}. Following previous works~\cite{microsam,cellsam,cellpose3,cellpose4}, we reported the Average Precision (AP) results with Intersection
over Union (IoU) thresholds of 0.5. In metric computation, we first used IoU to quantify the segmentation predictions by matching each predicted mask to the ground-truth mask. Concretely, AP is calculated as:
\begin{equation}
\mathrm{AP} = \frac{\mathrm{TP}}{\mathrm{TP} + \mathrm{FP} + \mathrm{FN}},
\end{equation}
where TP denotes true positives (matches with
IoU above the threshold), FP denotes false positives (predicted masks without matches), and FN denotes false negatives (missed ground-truth masks). The detailed results of cell segmentation are shown in \textbf{Supplementary Table~\ref{table_cell_segmentation}}.

\textbf{Evaluation on the SPATCH datasets}. SPATCH~\cite{spatch} (\href{https://spatch.pku-genomics.org}{https://spatch.pku-genomics.org}) provides data across 4 high-throughput spatial transcriptomics platforms with subcellular resolution: CosMx 6K, Xenium 5K, Visium HD FFPE, and Stereo-seq v1.3. Specifically, these images are from serial tissue sections of colon adenocarcinoma (COAD), hepatocellular carcinoma (HCC), and ovarian cancer (OV) samples. Totally, there are 12 datasets across 3 cancer types and 4 \rev{imaging platforms}.
For each of 12 datasets, the authors cropped and manually annotated 5 tiles for segmentation evaluation (a total of 60 tiles), which we used to evaluate the segmentation performance (AP@0.5). The datasets are listed in \textbf{Supplementary Table~\ref{table_spatch_datasets}}. The detailed results are shown in \textbf{Supplementary Table~\ref{table_spatch_segmentation_results}}.

\textbf{Evaluation of spatial transcriptomics analysis}. We used three tissue images from the 10x Genomics platform~\cite{10xGenomics} (\href{https://www.10xgenomics.com/datasets}{https://www.10xgenomics.com/datasets}), as described in \textbf{Supplementary Table~\ref{table_xenium_dataset}}. These fluorescence-based tissue morphology images comprise human pancreatic adenocarcinoma, human lung cancer, and mouse colon. These images contain 4 fluorescence channels where DAPI (nuclear stain) maps to the R channel, membrane antibodies map to the G channel, and 18S rRNA together with alphaSMA/vimentin is blended into the B channel, with each channel independently normalized using percentile-based normalization (1\%–99\%) for RGB visualization.
Each image contains corresponding spatial transcriptomics data. In the evaluation, we first used the 5 evaluated models to segment the images. We then reported the unassigned fraction, \emph{i.e.}, the percentage of transcripts that fall outside the segmentation masks. The unassigned fraction is calculated as follows:
\begin{equation}
\text{Unassigned fraction (\%)} = \frac{N_{\text{outside}}}{N_{\text{total}}} \times 100\%,
\label{eq:unassigned_fraction}
\end{equation}
where $N_{\text{outside}}$ denotes the number of transcripts located outside the segmentation masks, and $N_{\text{total}}$ is the total number of transcripts.

We also compared with the official cell segmentation model provided by the 10x Genomics platform~\cite{10xGenomics}.
As described in the platform, this official model is a commercial model trained on fluorescence-based tissue morphology images from diverse human and mouse tissues (private datasets collected from the same platform). In addition, this model also applied an extra post-processing step. 
Specifically, this model processed multiple stains to infer cell boundaries, and its predictions are then post‑processed with a fixed priority: boundary‑stain segmentation was used when available, otherwise the nucleus was expanded to the interior RNA edge, and finally an isotropic nuclear expansion was applied as a fallback. 

To characterise the cell types and spatial niches, we first annotated cell types from the reconstructed spatial single-cell transcriptomes. For each segmentation model, we performed Leiden clustering~\cite{leiden} on the gene expression profiles (normalise total counts per cell, log1p transform, PCA, nearest-neighbour graph, Leiden) and then assigned each Leiden cluster to the cell type with the highest mean marker-gene score, using the official Xenium panel marker genes (\href{https://10xgen.com/v1-human-multi}{https://10xgen.com/v1-human-multi} and \href{https://10xgen.com/v1-mouse-multi}{https://10xgen.com/v1-mouse-multi}). The cell type labels were further collapsed into major lineages (immune, stromal and vascular, epithelial, endocrine) following the panel's lineage definitions. Spatial niches were identified by computing the cell-type composition of each cell's k-nearest-neighbourhood~\cite{KNN} and then clustering these composition vectors with KMeans~\cite{kmeans}.
We also evaluated cell-type-specific marker transcript recovery, as reported in \textbf{Supplementary Tables~\ref{table_marker_recovery_compartment} and \ref{table_marker_recovery_celltype}}. For each official cell type, we summed the transcripts of its type-exclusive marker genes (genes that the panel assigns to only one cell type in the given tissue context) that fall inside the segmentation masks. These sums were then normalised by the corresponding sums under the official 10x Genomics segmentation, yielding the percentage of the official marker signal recovered by each model. 

\textbf{Evaluation of multiplexed imaging cell phenotyping}. We used the public TNBC-MIBI dataset~\cite{TNBC-MIBI} (Triple Negative Breast Cancer based on Multiplexed Ion Beam Imaging) from \href{https://www.angelolab.com/mibi-data}{https://www.angelolab.com/mibi-data}. The TNBC-MIBI dataset was acquired using Multiplexed Ion Beam Imaging (MIBI), a mass-spectrometry-based imaging technology that simultaneously visualizes up to 40 protein markers on a single formalin-fixed, paraffin-embedded (FFPE) tissue section. It consists of 41 TNBC patients with 40 protein markers per tissue microarray core. 

Following the official settings of the TNBC-MIBI dataset~\cite{TNBC-MIBI}, for each patient, the 40 raw marker images were synthesized into a three-channel RGB composite input with biologically motivated channel assignments. Specifically, markers targeting tumor membrane/cytoplasm structures (Pan-Keratin and Beta-catenin) were summed into the Red channel; immune membrane markers (CD45 and HLA-DR) were summed into the Green channel; and nuclear markers (dsDNA, H3K27me3, and H3K9ac) were summed into the Blue channel. Within each channel, the summed image was independently normalized to $[0,1]$ via percentile clipping (2nd--99.5th) followed by min--max scaling.
Then, we benchmarked state-of-the-art cell segmentation foundation models (MicroAtlas, Cellpose4~\cite{cellpose4}, CellSAM~\cite{cellsam}, Cellpose3~\cite{cellpose3}, and MicroSAM~\cite{microsam}) on these 41 images (one image for one patient). 

To evaluate segmentation across cell types, we assigned each predicted object the most frequent reference category among cells overlapping at IoU$\geq$0.5. A reference cell was correctly recovered only if a corresponding prediction achieved IoU$\geq$0.5 and the same reference-derived category. This procedure measures class-stratified segmentation recovery using reference labels, rather than independent expression-based phenotype accuracy.
We then matched MicroAtlas cells to reference cells at IoU$\geq$0.5 and retained identical cell sets for the reference and model measurements. Cell identities were taken from the reference annotations, with Group 2 denoting immune cells and Groups 5 and 6 denoting tumor cells. We calculated $p_{30}$ as the fraction of matched immune cells with at least one matched tumor-cell centroid within 30\,$\mu$m, using reference or predicted centroids for the two measurements. The pixel size was 0.390625\,$\mu$m (800\,$\mu$m/2,048 pixels), corresponding to a radius of 76.8 pixels. Both immune and tumor cells were required, yielding 40 evaluable patients. Absolute deviations were calculated as $100|p_{30}^{\mathrm{model}}-p_{30}^{\mathrm{reference}}|$ in percent and summarized across patients.

We also evaluated our model on IMC data. We used the four public examples~\cite{IMC} distributed through \href{https://zenodo.org/records/5949116}{Zenodo 5949116} and the processed images, masks, and gated-cell annotations in \href{https://zenodo.org/records/7647079}{Zenodo 7647079}. The 14 fields contain 47,859 reference objects; 13 fields include 13,756 manually gated cells covering ten phenotypes. We measured channel-wise mean intensities within each model's masks and applied a pooled-covariance discriminant classifier fitted to arcsinh-transformed, standardized gated reference profiles. Its normalization and class parameters were reused for all models. The classifier was calibrated on the reference cells used for evaluation. Predicted objects were matched to reference cells at IoU$\geq$0.5, and unmatched gated cells were counted as errors. Macro-F1 was computed over reference classes present in each field, at both ten-phenotype and three-group (tumor, immune, stroma) resolutions. \textbf{Figure~\ref{fig_protein_results}f} reports the unweighted mean of field-level macro-F1 scores across 13 fields. The 95\% confidence intervals shown in \textbf{Figure~\ref{fig_protein_results}f} for macro-F1 and for the end-to-end proximity deviation were obtained by resampling the 13 gated fields with replacement (4,000 draws, fixed seed). Composition was computed from pooled counts and therefore carries no field-level interval. Field-level values are listed in \textbf{Supplementary Tables~\ref{table_imc_endpoint_summary}, ~\ref{table_imc_macro_f1_field}, and \ref{table_imc_proximity_composition}}. For recovery coverage, we first pooled recovered and gated cell counts within each patient and then averaged the four patient-level recovery fractions.
For IMC composition, recovered gated cells retained their manual reference identities. Counts were pooled before division by the total recovered gated count, and the largest absolute deviation among the three group fractions was reported. This analysis measures how segmentation changes the composition of the recovered gated cells, using fixed reference identities. End-to-end spatial measurements used every predicted object in each evaluated field, with the same expression classifier applied to both predicted and reference masks. We used 1.0\,$\mu$m per pixel and a 30-pixel radius, then averaged absolute deviations over the 13 fields.

\textbf{Evaluation of nuclear segmentation and classification}.
We first conducted 5-fold evaluation on the NucSeg dataset~\cite{nucSeg}, which includes 1,706 images ($256\times256$ size) annotated with five nuclear classes, \emph{i.e.}, granulocyte, lymphocyte, plasma, stromal, and tumor.
We compared MicroAtlas with Cellpose-SAM~\cite{cellpose4}, Hover-Net~\cite{hovernet}, and Hover-Next~\cite{Hover-next}.
We report the AP@0.5 results for each class in \textbf{Supplementary Table~\ref{table_nucseg_cv5_ap}}.

We further evaluated the biological relevance of MicroAtlas-derived nuclear compositions using three TCGA cohorts~\cite{TCGA-COAD,TCGA-STAD,TCGA-CESC}.
Specifically, we fine-tuned MicroAtlas on the PanNuke dataset~\cite{pannuke} and applied it to 1,034 whole-slide H\&E images, including 422 TCGA-COAD, 353 TCGA-STAD, and 259 TCGA-CESC patients.
For each patient, we aggregated the nucleus counts across all tiles of the selected diagnostic slide and calculated the fractions of five nuclear categories, \emph{i.e.}, neoplastic, inflammatory, connective, dead, and non-neoplastic epithelial.
Each fraction was calculated by dividing the corresponding nuclear count by the total count across all five categories, ensuring that the fractions summed to 100\% for each patient.

To investigate the relationship between H\&E-derived nuclear composition and transcriptomic immune activity, we obtained bulk RNA expression profiles from a unified pan-cancer log$_2$(TPM+1) matrix, ensuring consistent data sources and normalization across cohorts.
We evaluated five RNA immune programs: CytoBroad (12 cytolytic genes, including GZMA, GZMB, PRF1, and IFNG), IFN-$\gamma$ (13 genes, including CXCL9, CXCL10, CXCL11, STAT1, and IRF1), Checkpoint (12 genes, including PDCD1, CTLA4, LAG3, and TIGIT), TLS (10 genes, including CXCL13, CCL19, and MS4A1), and MCP immune (the mean of seven MCP-counter immune populations).
For gene-based programs, the expression of each gene was z-scored across patients and then averaged to generate a program score for each patient.
Finally, we computed Spearman correlations between the H\&E-derived inflammatory nuclear fraction and each RNA immune-program score within each cancer cohort. The results are shown in \textbf{Supplementary Table~\ref{table_he_rna_concordance}}.

\textbf{Evaluation of morphological profiling}. We benchmarked five cell segmentation foundation models on the U2OS-MoA screen~\cite{u2osmoa1,u2osmoa2} to evaluate morphological profiling on a large, standardized Cell Painting screen. The screen profiles human U2OS osteosarcoma cells stained with 5 fluorescent channels, namely DNA (Hoechst 33342), Mito (MitoTracker Deep Red), AGP (Phalloidin+WGA), RNA (SYTO 14), and ER (Concanavalin A), across 18 replicate 384-well plates, with 5 fields of view of 2,160$\times$2,160 resolution. A library of 231 compounds is screened at a single concentration of 10\,$\mu$M for 48\,h, with 6 replicate wells per compound and 720 dimethyl sulfoxide (DMSO) negative control fields used as the per-plate normalization baseline. In total, the screen yields 7,710 multi-channel fields of view (5 channels per field), all of which are passed through the segmentation pipeline described below. Each compound is annotated with one of 10 annotated mechanisms of action (MoA) classes, whose full enumeration is given in \textbf{Supplementary Table~\ref{tab:moa_list_u2os}}, and which collectively span several major pharmacological categories. Because every compound is profiled at a single concentration, each compound corresponds to a unique treatment, yielding $n = 231$ treatments across 10 MoA classes.

The morphological profiling pipeline then proceeds identically for every model and consists of three stages, namely segmentation, feature extraction, and unsupervised clustering. (1) Segmentation. Each of the five models, namely Cellpose-SAM~\cite{cellpose4}, Cellpose-cyto3~\cite{cellpose3}, MicroAtlas, MicroSAM~\cite{microsam}, and CellSAM~\cite{cellsam}, receives the same 3-channel input stack $(3, H, W) = [\text{AGP}, \text{DNA}, 0]$, in which AGP (actin, Golgi, and plasma membrane) serves as the canonical Cell Painting whole-cell boundary marker, and DNA serves as the nucleus channel. All five models therefore emit whole-cell instance masks over identical pixel data. (2) Feature extraction. For every detected cell, we extract single-cell morphological features across six categories: Area Shape (regionprops descriptors and Zernike moments up to degree 9), Intensity (per-channel mean, standard deviation, range, integrated intensity, minimum, edge intensity, and the 5th/25th/50th/75th/95th percentiles for all five channels), Texture (13 Haralick GLCM features at scale $s = 8$ with 256 grey levels, on the DNA and RNA channels), Granularity (a 10-step multi-scale grey-opening spectrum on the nucleus channel), Radial Distribution (4-bin radial intensity profiles for all five channels), and Correlation (Pearson, Manders' $M_1$ and $M_2$, and overlap coefficients for all channel pairs). Field-level profiles are computed by taking the median and the median absolute deviation of single-cell features within each field, keeping only fields with at least 5 segmented cells, and these profiles are robustly normalized against the DMSO controls on the same plate, $\tilde{x} = (x - m_{\text{DMSO}}) / \text{MAD}_{\text{DMSO}}$. Low-variance features ($\sigma^2 < 0.01$) and highly correlated features ($|r| > 0.95$) are removed. (3) Unsupervised clustering. For each model, field-level normalized profiles are first reduced by Principal Component Analysis (PCA)~\cite{pca} to 50 dimensions, then embedded into a 5-dimensional Uniform Manifold Approximation and Projection (UMAP)~\cite{umap} space with cosine distance, $\text{n\_neighbors} = 5$, $\text{min\_dist} = 0.1$, and PCA-based initialization ($\text{init} = \text{pca}$, $\text{random\_state} = 42$). Field-level UMAP coordinates are directly subjected to Agglomerative Clustering (ward linkage)~\cite{agglomerative} with $k = 10$, and fixed $k = 10$ matches the number of MoA classes. Because multiple fields originate from the same compound, each compound is then assigned to a single cluster by majority vote: the cluster containing the largest number of that compound's fields determines the compound's label. This compound-level reduction yields the active treatment set, ensuring that each compound contributes equally regardless of the number of fields acquired.

Clustering quality is evaluated by two complementary metrics that both require no matching between clusters and classes and are invariant to cluster relabeling, namely the Adjusted Rand Index (ARI)~\cite{ari} and the Normalized Mutual Information (NMI)~\cite{nmi}, computed between the predicted cluster assignments (obtained via majority vote) and the ground-truth MoA labels. Let $C = \{c_1, \ldots, c_k\}$ be the predicted cluster assignments and $T = \{t_1, \ldots, t_m\}$ be the ground-truth MoA labels across the evaluated compounds, and let $n_{ij}$ denote the number of compounds that are assigned to cluster $c_i$ and MoA class $t_j$ simultaneously. Denoting the row and column sums of this contingency table by $a_i = \sum_j n_{ij}$ and $b_j = \sum_i n_{ij}$, ARI measures the agreement between the two partitions over all pairs of compounds, corrected for chance, and is defined as:
\begin{equation}
\mathrm{ARI}(C, T) = \frac{\sum_{i,j} \binom{n_{ij}}{2} - \dfrac{\sum_i \binom{a_i}{2}\,\sum_j \binom{b_j}{2}}{\binom{n}{2}}}{\dfrac{1}{2}\Big[\sum_i \binom{a_i}{2} + \sum_j \binom{b_j}{2}\Big] - \dfrac{\sum_i \binom{a_i}{2}\,\sum_j \binom{b_j}{2}}{\binom{n}{2}}},
\label{eq:ari_definition_u2os}
\end{equation}
where $\binom{\cdot}{2}$ is the binomial coefficient and $n$ is the total number of compounds. ARI is bounded above by $1$, attained when the two partitions coincide, and has an expected value of $0$ under a random partition with fixed cluster and class sizes, while negative values indicate agreement worse than chance. The chance correction makes ARI insensitive to the number of clusters, so it directly quantifies whether compounds sharing the same MoA are co-assigned to the same cluster more often than expected at random.

Building on the same contingency table, NMI quantifies the information shared between the two label distributions and is defined as the symmetric normalization of the mutual information:
\begin{equation}
\mathrm{NMI}(C, T) = \frac{2 \cdot I(C; T)}{H(C) + H(T)},
\label{eq:nmi_definition_u2os}
\end{equation}
where $I(C; T) = \sum_{i,j} p(c_i, t_j) \log \frac{p(c_i, t_j)}{p(c_i)\,p(t_j)}$ is the mutual information, $H(C) = -\sum_i p(c_i) \log p(c_i)$ and $H(T) = -\sum_j p(t_j) \log p(t_j)$ are the entropies of the two label distributions, and $p(c_i, t_j)$ denotes the joint probability of a compound receiving cluster label $c_i$ and MoA label $t_j$. NMI is bounded in $[0, 1]$, with $1$ indicating perfect alignment between cluster assignments and MoA labels and $0$ indicating statistical independence. Compared with ARI, which emphasizes pairwise co-assignment agreement, NMI additionally captures finer distributional structure between the clusters and the MoA classes, so the two metrics jointly characterize the segmentation-derived partition from complementary viewpoints without any further choice on our part.

The 95\% confidence interval (CI) for each model's ARI and NMI is estimated via bootstrap resampling with 1,000 iterations. To account for the multi-class structure of the data, we use stratified resampling by MoA class: within each iteration, compounds are resampled with replacement separately for each of the 10 MoA classes, so that the class sizes of the original evaluation set are reproduced exactly and no class can drop out of a resample, and both ARI and NMI are recomputed on the resampled set. The bootstrap standard error $\hat{s}$ is computed as the standard deviation of the 1{,}000 bootstrap estimates of each metric, and the 95\% CI is constructed using the normal approximation:
\begin{equation}
\Big[\, \widehat{\mathrm{NMI}} - z_{1 - \alpha/2}\,\hat{s},\;\; \widehat{\mathrm{NMI}} + z_{1 - \alpha/2}\,\hat{s} \,\Big] \cap [0, 1],
\label{eq:nmi_bootstrap_ci_u2os}
\end{equation}
where $\widehat{\mathrm{NMI}}$ is the value on the original data, $\alpha = 0.05$ and $z_{0.975} \approx 1.96$, and the interval is clipped to the admissible range of the corresponding metric, namely $[0, 1]$ for NMI and $[-1, 1]$ for ARI. The identical construction applies to ARI with $\widehat{\mathrm{NMI}}$ replaced by $\widehat{\mathrm{ARI}}$. The interval is therefore centred on the point estimate, and its width is governed solely by the bootstrap standard error. The resampling is seeded ($\text{random\_state} = 42$) and the identical procedure, seed, and number of iterations are applied to every model. The ARI and NMI results with 95\% CI are shown in \textbf{Supplementary Table~\ref{table_morphology_profiling}}.

To identify morphological features associated with the known MoA classes, we further perform a feature-level statistical attribution on the best-performing model. The attribution operates on the treatment-level features and is therefore decoupled from the clustering granularity and from the clustering algorithm. For every MoA class $m$, we run two independent Welch's $t$-tests per feature, one against all other MoA classes and one against the DMSO controls, each Bonferroni-corrected over the features at $\alpha = 0.05$. A feature is considered associated with class $m$ only if it is significant in both tests, so that class-discriminative but treatment-insensitive features and generic drug-response features are excluded simultaneously. Selected features are ranked by the absolute Cohen's $d$ effect size against the remaining classes and reported with the direction of perturbation. The per-class top features and the category-level summary are reported in \textbf{Supplementary Table~\ref{table_feature_importance_u2os}} and \textbf{Supplementary Table~\ref{table_top_biomarkers_u2os}}.

\section*{Data availability}\label{sec_data_avail}
All the datasets used in this study are publicly available for research. The labeled datasets used for cell segmentation training and validation are publicly available at \url{https://deepcell.readthedocs.io/en/master/data-gallery/tissuenet.html}, \url{https://sartorius-research.github.io/LIVECell}, \url{https://www.cellpose.org/dataset}, \url{https://zenodo.org/records/5551009}, \url{https://osf.io/xmury}, \url{https://neurips22-cellseg.grand-challenge.org}, \url{https://github.com/Shenggan/BCCD_Dataset}, \url{https://monuseg.grand-challenge.org/Data}, \url{https://monusac-2020.grand-challenge.org}, \url{https://github.com/masih4/CryoNuSeg}, \url{https://github.com/masih4/nuinsseg}, \url{https://www.kaggle.com/datasets/mahmudulhasantasin/tnbc-nuclei-segmentation-original-dataset}, \url{https://conic-challenge.grand-challenge.org}, \url{https://www.kaggle.com/datasets/theredlad/pannuke-dataset-experimental-data}, \url{https://zenodo.org/records/8362593}, \url{https://zenodo.org/records/8065174}, \url{https://zenodo.org/records/7647846}, \url{https://www.epfl.ch/labs/lpbs/data-and-software}, and \url{https://zenodo.org/records/14312044}. The MicroAtlas-2B dataset was curated from \url{https://idr.openmicroscopy.org}. Our curated MicroAtlas-2B dataset is publicly available at \url{https://huggingface.co/datasets/MicroAtlas/MicroAtlas-2B}. The SPATCH datasets are publicly available at \url{https://spatch.pku-genomics.org}. The datasets for spatial transcriptomics analysis are publicly available at \url{https://www.10xgenomics.com/datasets}. The dataset for morphological profiling evaluation is publicly available at \url{https://doi.org/10.17044/scilifelab.21378906}. The dataset for multiplexed imaging cell phenotyping is publicly available at \url{https://www.angelolab.com/mibi-data}. The datasets for imaging mass cytometry analysis are publicly available at \url{https://zenodo.org/records/5949116} and \url{https://zenodo.org/records/7647079}. The TCGA whole-slide H\&E images and RNA-seq data are publicly available at \url{https://portal.gdc.cancer.gov/}.

\section*{Code availability}

Our code is available at
\url{https://github.com/Luffy03/MicroAtlas}.
A deployable version is available at
\url{https://huggingface.co/spaces/MicroAtlas/microatlas}.
Our model is available at
\url{https://huggingface.co/MicroAtlas/microatlas-model}.

\section*{Author contributions}

H.C. supervised the project. L.W. and H.C. conceived and designed the project. L.W. designed the framework, curated the datasets, and conducted the experiments. L.W. and H.C. wrote the manuscript. C.J., Y.W., J.H., Q.Z., Z.C., S.Y., and J.Z. contributed to reviewing the datasets and results. Y.C. and X.W. polished the manuscript and provided suggestions on the method and experiments. All authors discussed the results and contributed to the final manuscript.

\section*{Declaration}

The authors have no conflicts of interest to declare.

\section*{Ethics declaration}\label{sec7}

This project has been reviewed and approved by the Human and Artefacts Research Ethics Committee (HAREC). The protocol number is HREP-2026-0188.

\section*{Acknowledgements}

This work was supported by the Hong Kong Innovation and Technology Commission (Project Nos. GHP/006/22GD, PRP/086/24FX, and ITC-SKLNSD26SC01);
the Shenzhen Science and Technology Innovation Committee Fund (Project No. \seqsplit{KCXFZ20230731094059008});
the HKUST-HKUST(GZ) Cross-Campus Collaborative Research Scheme (Project No. C036);
and the Guangdong Provincial Department of Science and Technology's ``1+1+1'' Joint Funding Program for Guangdong-Hong Kong Universities.

\bibliography{sn-bibliography}%

\newpage
\FloatBarrier
\section*{Supplementary materials}\label{secA1}

\setcounter{figure}{0}
\setcounter{table}{0}
\renewcommand{\tablename}{Supplementary Table}
\renewcommand{\figurename}{Supplementary Figure}

\begin{table}[!h]
	\setlength{\abovecaptionskip}{0.pt}
	\setlength{\belowcaptionskip}{-0.em}
	\centering
	\footnotesize
    \renewcommand{\arraystretch}{1.5}
 \caption{The details of labeled datasets.}
\begin{threeparttable}
\resizebox{1\textwidth}{!}{
\begin{tabular}{lllllll}
\toprule[1.2pt]
  \textbf{Dataset} &\textbf{Imaging method} &\textbf{Annotations} &\textbf{Used for} &\textbf{Images (Train/Test)} &\textbf{Masks (Train/Test)} &\textbf{Storage (GB)}\\
\hline

Tissuenet~\cite{tissuenet} &fluorescence, mass Spectrometry &Cell, Nuclei &Train/Test &2,580/1,324 &988,150/145,222 &11.37\\

Livecell~\cite{livecell} &phase-contrast &Cell &Train/Test &3,727/1,512 &1,192,300/451,704 &4.76\\

Cellpose~\cite{cellpose3} &mixed &Cell, Nuclei &Train/Test &796/68 &110,130/7,201 &1.40\\

DeepBacs~\cite{deepbacs} &bright-field, fluorescence &Cell &Train/Test &155/35 &8,303/2,731 &0.27\\

Omnipose-fluor~\cite{omnipose} &fluorescence &Cell &Train/Test &143/75 &18,616/14,587 &0.23\\

Omnipose-phc~\cite{omnipose} &phase-contrast &Cell &Train/Test &249/148 &27,624/19,570 &0.45\\

NeurIPS22~\cite{NeurIPS22} &mixed &Cell, Nuclei &Train/Test &1,000/50 &168,445/6,041 &4.33\\

BCCD~\cite{bccd} &bright-field &Cell &Train/Test &1,098/146 &75,930/10,936 &11.40\\

MoNuSeg~\cite{monuseg} &bright-field (HE) &Nuclei &Train/Test &37/14 &24,135/6,697 &0.24\\

MoNuSAC~\cite{monusac} &bright-field (HE) &Nuclei &Train &209/0 &31,276/0 &0.48\\

CryNuSeg~\cite{crynuseg} &bright-field (HE) &Nuclei &Train &30/0 &8,036/0 &0.05\\

NuInSeg~\cite{nuinsseg} &bright-field (HE) &Nuclei &Train &665/0 &30,698/0 &1.09\\

CPM-TNBC~\cite{CPM,TNBC} &bright-field (HE) &Nuclei &Train &112/0 &24,776/0 &0.48\\

CoNIC~\cite{conic} &bright-field (HE) &Nuclei &Train &4,981/0 &569,861/0 &3.05\\

PanNuke~\cite{pannuke} &bright-field (HE) &Nuclei &Train &7,901/0 &189,744/0 &4.83\\

LynSec~\cite{LynSec} &bright-field (HE, IHC) &Nuclei &Train &699/0 &151,779/0 &1.71\\

IHCTMA~\cite{IHCTMA} &bright-field (IHC) &Nuclei &Train &231/0 &7,490/0 &0.08\\

YeaZ~\cite{yeaz} &bright-field, phase-contrast &Cell &Train &306/0 &23,046/0 &0.43\\

CellBinDB-mIF~\cite{cellbindb} &multiplex immunofluorescence &Cell &Test &0/60 &0/6,013 &0.005\\

CellBinDB-ssDNA~\cite{cellbindb} &single-stranded DNA &Cell &Test &0/276 &0/23,867 &0.03\\

CellBinDB-DAPI~\cite{cellbindb} &fluorescence (DAPI) &Cell &Test &0/303 &0/24,402 &0.026\\

CellBinDB-HE~\cite{cellbindb} &bright-field (HE) &Nuclei &Test &0/405 &0/53,654 &0.24\\

\hline
\textbf{Total} & & & &24,919/4,416 &3,650,339/772,625 &46.9
\\

\toprule[1.2pt]
\end{tabular}
}
\end{threeparttable}         
\label{table_labeled_dataset}
\end{table}

\begin{table}[!h]
	\setlength{\abovecaptionskip}{0.pt}
	\setlength{\belowcaptionskip}{-0.em}
	\centering
	\footnotesize
    \renewcommand{\arraystretch}{1.5}
 \caption{The links of labeled datasets.}
\begin{threeparttable}
\resizebox{1\textwidth}{!}{
\begin{tabular}{ll}
\toprule[1.2pt]
  \textbf{Dataset} &\textbf{Link}\\
\hline

Tissuenet~\cite{tissuenet} &\href{https://deepcell.readthedocs.io/en/master/data-gallery/tissuenet.html}{https://deepcell.readthedocs.io/en/master/data-gallery/tissuenet.html}\\

Livecell~\cite{livecell} &\href{https://sartorius-research.github.io/LIVECell/}{https://sartorius-research.github.io/LIVECell/}\\

Cellpose~\cite{cellpose3} &\href{https://www.cellpose.org/dataset}{https://www.cellpose.org/dataset}\\

DeepBacs~\cite{deepbacs} &\href{https://zenodo.org/records/5551009}{https://zenodo.org/records/5551009}\\

Omnipose-fluor~\cite{omnipose} &\href{https://osf.io/xmury/}{https://osf.io/xmury/}\\

Omnipose-phc~\cite{omnipose} &\href{https://osf.io/xmury/}{https://osf.io/xmury/}\\

NeurIPS22~\cite{NeurIPS22} &\href{https://neurips22-cellseg.grand-challenge.org/}{https://neurips22-cellseg.grand-challenge.org/}\\

BCCD~\cite{bccd} &\href{https://github.com/Shenggan/BCCD_Dataset}{https://github.com/Shenggan/BCCD\_Dataset}\\

MoNuSeg~\cite{monuseg} &\href{https://monuseg.grand-challenge.org/Data/}{https://monuseg.grand-challenge.org/Data/}\\

MoNuSAC~\cite{monusac} &\href{https://monusac-2020.grand-challenge.org/}{https://monusac-2020.grand-challenge.org/}\\

CryNuSeg~\cite{crynuseg} &\href{https://github.com/masih4/CryoNuSeg}{https://github.com/masih4/CryoNuSeg}\\

NuInSeg~\cite{nuinsseg} &\href{https://github.com/masih4/nuinsseg}{https://github.com/masih4/nuinsseg}\\

CPM-TNBC~\cite{CPM,TNBC} &\href{https://www.kaggle.com/datasets/mahmudulhasantasin/tnbc-nuclei-segmentation-original-dataset}{https://www.kaggle.com/datasets/mahmudulhasantasin/tnbc-nuclei-segmentation-original-dataset}\\

CoNIC~\cite{conic} &\href{https://conic-challenge.grand-challenge.org/}{https://conic-challenge.grand-challenge.org/}\\

PanNuke~\cite{pannuke} &\href{https://www.kaggle.com/datasets/theredlad/pannuke-dataset-experimental-data}{https://www.kaggle.com/datasets/theredlad/pannuke-dataset-experimental-data}\\

LynSec~\cite{LynSec} &\href{https://zenodo.org/records/8065174}{https://zenodo.org/records/8065174}\\

IHCTMA~\cite{IHCTMA} &\href{https://zenodo.org/records/7647846}{https://zenodo.org/records/7647846}\\

YeaZ~\cite{yeaz} &\href{https://www.epfl.ch/labs/lpbs/data-and-software/}{https://www.epfl.ch/labs/lpbs/data-and-software/}\\

CellBinDB-mIF~\cite{cellbindb} &\href{https://zenodo.org/records/14312044}{https://zenodo.org/records/14312044}\\

CellBinDB-ssDNA~\cite{cellbindb} &\href{https://zenodo.org/records/14312044}{https://zenodo.org/records/14312044}\\

CellBinDB-DAPI~\cite{cellbindb} &\href{https://zenodo.org/records/14312044}{https://zenodo.org/records/14312044}\\

CellBinDB-HE~\cite{cellbindb} &\href{https://zenodo.org/records/14312044}{https://zenodo.org/records/14312044}\\

\toprule[1.2pt]
\end{tabular}
}
\end{threeparttable}         
\label{table_labeled_dataset_link}
\end{table}

\clearpage

\begin{table}
	\setlength{\abovecaptionskip}{0.pt}
	\setlength{\belowcaptionskip}{-0.em}
	\centering
	\footnotesize
    \renewcommand{\arraystretch}{1.5}
 \caption{The details of the 45 datasets curated from the Open-Microscopy platform~\cite{openmicro} (\href{https://idr.openmicroscopy.org}{https://idr.openmicroscopy.org}).}
\begin{threeparttable}
\resizebox{1\textwidth}{!}{
\begin{tabular}{llllllll}
\toprule[1.2pt]
  \textbf{Study} &\textbf{Imaging method} &\textbf{Descriptions} &\textbf{License} &\textbf{Sizes} &\textbf{Images} &\textbf{Masks} & \textbf{Storage (GB)}\\
\hline
idr0001~\cite{idr1} &spinning disk confocal &schizosaccharomyces pombe &CC BY 4.0 &1,040$\times$1,376 &15,520 &2,245,466 &599.40\\

idr0002~\cite{idr2} &fluorescence &HeLa cells &CC BY 4.0 &1,024$\times$1,344 &312,503 &30,739,599 &1,921.92\\

idr0003~\cite{idr3} &fluorescence &saccharomyces cerevisiae &CC BY-NC-SA 3.0 &512$\times$672 &252,862 &44,018,801 &419.67\\

idr0006~\cite{idr6} &fluorescence &HeLa cells &CC BY-NC-SA 3.0 &1,040$\times$1,392 &265,143 &25,903,682 &2,033.79\\

idr0007~\cite{idr7} &confocal &saccharomyces cerevisiae &CC BY-NC-SA 3.0 &1,003$\times$1,346 &1,095 &366,021 &11.30\\

idr0008~\cite{idr8} &fluorescence &drosophila melanogaster cells &CC BY-NC-SA 3.0 &514$\times$660 &211,590 &54,318,705 &448.59\\

idr0009~\cite{idr9} &fluorescence &HeLa cells &CC BY 4.0 &1,024$\times$1,344 &310,589 &33,230,519 &1,992.50\\

idr0010~\cite{idr10} &fluorescence &U2OS cells &CC BY 4.0 &520$\times$695 &480 &109,593 &64.99\\

idr0011~\cite{idr11} &fluorescence &saccharomyces cerevisiae &CC BY 4.0 &512$\times$672 &586 &47,217 &14.76\\

idr0012~\cite{idr12} &fluorescence &HeLa cells &CC BY-NC-ND 4.0 &1,375$\times$1,410 &216,082 &100,985,001 &3,095.29\\

idr0016~\cite{idr16} &fluorescence &U2OS cells &CC0 1.0 &520$\times$696 &261,574 &28,906,316 &668.13\\

idr0017~\cite{idr17} &fluorescence &human HCT116 cells &CC BY-NC-ND 4.0 &2,048$\times$2,048 &132,897 &307,107,876 &3,226.56\\

idr0019~\cite{idr19} &spinning disk confocal &human breast cancer cells &CC BY 4.0 &501$\times$668 &20,089 &1,109,102 &45.83\\

idr0020~\cite{idr20} &spinning disk confocal &HeLa  cells &CC BY 4.0 &491$\times$623 &62,476 &5,661,624 &119.98\\

idr0022~\cite{idr22} &bright-field &TNBC cells &CC BY 4.0 &3,072$\times$4,032 &34,647 &2,956,165 &1,637.64\\

idr0025~\cite{idr25} &confocal &human osteosarcoma cells &CC BY-SA 3.0 &2,048$\times$2,048 &3,290 &513,776 &32.49\\

idr0026~\cite{idr26} &multi-photon &melanoma cells, CD8+ T cells &CC BY 4.0 &507$\times$507 &14,265 &2,569,656 &158.66\\

idr0028~\cite{idr28} &fluorescence, confocal &TNBC cells &CC BY 4.0 &500$\times$667 &150,985 &7,221,202 &296.95\\

idr0030~\cite{idr30} &spinning disk confocal &human breast myoepithelial cells &CC BY 4.0 &498$\times$647 &85,203 &5,909,948 &277.54\\

idr0033~\cite{idr33} &fluorescence &U2OS cells &CC BY 4.0 &1,080$\times$1,080 &205,141 &16,740,491 &1,347.64\\

idr0034~\cite{idr34} &fluorescence &induced Pluripotent stem cells &CC BY 4.0 &1,024$\times$1,360 &102,151 &6,577,325 &412.71\\

idr0035~\cite{idr35} &fluorescence &MCF-7 breast cancer cells &CC BY 4.0 &1,024$\times$1,280 &38,475 &6,224,592 &293.34\\

idr0036~\cite{idr36} &fluorescence &U2OS cells &CC0 1.0 &520$\times$696 &190,048 &21,109,062 &523.66\\

idr0037~\cite{idr37} &fluorescence &induced Pluripotent stem cells &CC BY 4.0 &1,024$\times$1,360 &55,797 &3,818,522 &207.20\\

idr0043~\cite{idr43} &bright-field &human tissue cells &CC BY-SA 3.0 &3,000$\times$3,000 &95,154 &445,289,885 &4,388.97\\

idr0056~\cite{idr56} &fluorescence &HeLA cells &CC BY 4.0 &496$\times$659 &177,713 &26,207,046 &512.97\\

idr0069~\cite{idr69} &fluorescence &human mammary epithelial cells &CC BY-NC 4.0 &1,024$\times$1,360 &208,544 &37,444,953 &1,554.93\\

idr0071~\cite{idr71} &fluorescence &human cervical/lung/colorectal cancer cells &CC BY 4.0 &1,024$\times$1,024 &62,250 &97,224,342 &655.27\\

idr0072~\cite{idr72} &confocal &murine/human mammary epithelial cells &CC BY 4.0 &984$\times$1,321 &57,240 &3,308,942 &829.51\\

idr0076~\cite{idr76} &imaging mass cytometry &human breast cancer cells &CC BY 4.0 &494$\times$502 &954 &231,017 &0.93\\

idr0078~\cite{idr78} &fluorescence &saccharomyces cerevisiae &CC BY 4.0 &1,028$\times$1,201 &255,602 &83,417,270 &1,318.27\\

idr0080~\cite{idr80} &fluorescence &human A549, ES2, HCC44 cells &CC0 1.0 &2,160$\times$2,160 &252,762 &78,205,407 &6,082.15\\

idr0088~\cite{idr88} &spinning disk confocal &human A549, ES2, HCC44 cells &CC BY-NC 4.0 &1,050$\times$1,250 &213,192 &95,655,937 &1,773.71\\

idr0090~\cite{idr90} &fluorescence &human red blood cells &CC BY 4.0 &2,044$\times$2,048 &1,138 &128,659 &699.00\\

idr0093~\cite{idr93} &spinning disk confocal &HeLa cells &CC BY 4.0 &2,160$\times$2,560 &70,596 &36,829,137 &2,009.29\\

idr0112~\cite{idr112} &spinning disk confocal &human motor neurons &CC BY 4.0 &1,080$\times$1,080 &43,580 &4,375,248 &198.63\\

idr0119~\cite{idr119} &phase-contrast &breast cancer cells &CC BY 4.0 &1,040$\times$1,408 &63,342 &13,753,302 &323.50\\

idr0120~\cite{idr120} &high-content confocal &human T and NK cells &CC BY 4.0 &1,080$\times$1,080 &153,662 &5,538,086 &476.91\\

idr0123~\cite{idr123} &fluorescence &human HETR RPE-1 cells &CC BY 4.0 &1,024$\times$1,024 &525 &8,133 &64.93\\

idr0128~\cite{idr128-129} &fluorescence &A549, HeLa Ohio cells &CC BY 4.0 &2,048$\times$2,048 &28,254 &237,985,164 &581.90\\

idr0129~\cite{idr128-129} &fluorescence &A549, HeLa Ohio cells &CC BY 4.0 &2,048$\times$2,048 &4,437 &29,395,988 &82.47\\

idr0133~\cite{idr133} &fluorescence &U2OS cells &CC BY 4.0 &2,160$\times$2,160 &33,437 &5,201,430 &1,060.74\\

idr0139~\cite{idr139} &fluorescence, confocal &TNBC cells, HeLa cells &CC BY 4.0 &996$\times$996 &193,326 &38,826,633 &1,039.46\\

idr0143~\cite{idr143} &spinning disk confocal &human HS-5 stromal cells &CC BY 4.0 &2,160$\times$2,160 &142,437 &19,142,295 &2,193.14\\

idr0160~\cite{idr160} &fluorescence &human peripheral blood mononuclear cells &CC0 1.0 &2,160$\times$2,160 &28,293 &58,316,818 &876.01\\
\hline
\textbf{Total} & & & & &5,029,926 &2,024,875,953 &46,573.24\\

\toprule[1.2pt]
\end{tabular}
}
\end{threeparttable}         
\label{table_idr_dataset}
\end{table}

\clearpage
\begin{table}
    \setlength{\abovecaptionskip}{0.pt}
    \setlength{\belowcaptionskip}{-0.em}
    \centering
    \footnotesize
    \renewcommand{\arraystretch}{1.5}
 \caption{The details of the SPATCH datasets~\cite{spatch}. Each dataset contains 5 annotated tiles.}
\begin{threeparttable}
\begin{tabular}{lccc}
\toprule[1.2pt]
  \textbf{Dataset} &\textbf{Stain} &\textbf{Tile size} &\textbf{Storage (GB)} \\
\hline
CosMx6K\_COAD &DAPI &2,352$\times$2,352 &3.93\\
CosMx6K\_HCC &DAPI &2,352$\times$2,352 &3.60\\
CosMx6K\_OV &DAPI &2,352$\times$2,352 &3.70\\
Xenium5K\_COAD &DAPI &2,352$\times$2,352 &1.73\\
Xenium5K\_HCC &DAPI &2,352$\times$2,352 &1.74\\
Xenium5K\_OV &DAPI &2,352$\times$2,352 &2.07\\
VisiumHD\_COAD &H\&E &1,908$\times$1,908 &2.18\\
VisiumHD\_HCC &H\&E &1,908$\times$1,908 &2.41\\
VisiumHD\_OV &H\&E &1,908$\times$1,908 &2.37\\
Stereo\_COAD &H\&E &1,024$\times$1,024 &1.35\\
Stereo\_HCC &H\&E &1,024$\times$1,024 &1.55\\
Stereo\_OV &H\&E &1,024$\times$1,024 &1.35\\
\toprule[1.2pt]
\end{tabular}
\end{threeparttable}         
\label{table_spatch_datasets}
\end{table}

\clearpage

\begin{table}
	\setlength{\abovecaptionskip}{0.pt}
	\setlength{\belowcaptionskip}{-0.em}
	\centering
	\footnotesize
    \renewcommand{\arraystretch}{1.5}
 \caption{External datasets from 10x Genomics~\cite{10xGenomics} (\href{https://www.10xgenomics.com/datasets}{https://www.10xgenomics.com/datasets}) for spatial transcriptomics analysis.}
\begin{threeparttable}
\resizebox{1\textwidth}{!}{
\begin{tabular}{llll}
\toprule[1.2pt]
  \textbf{Dataset} &\textbf{License} &\textbf{Link} &\textbf{Storage(GB)}\\
\hline
Human-pancreas &CC BY 4.0 &\href{https://www.10xgenomics.com/datasets/ffpe-human-pancreas-with-xenium-multimodal-cell-segmentation-1-standard}{ffpe-human-pancreas-with-xenium-multimodal-cell-segmentation-1-standard} &6.5\\

Human-lung &CC BY 4.0 &\href{https://www.10xgenomics.com/datasets/preview-data-ffpe-human-lung-cancer-with-xenium-multimodal-cell-segmentation-1-standard}{preview-data-ffpe-human-lung-cancer-with-xenium-multimodal-cell-segmentation-1-standard} &19\\

Mouse-colon &CC BY 4.0 &\href{https://www.10xgenomics.com/datasets/fresh-frozen-mouse-colon-with-xenium-multimodal-cell-segmentation-1-standard}{fresh-frozen-mouse-colon-with-xenium-multimodal-cell-segmentation-1-standard} &24\\

\toprule[1.2pt]
\end{tabular}
}
\end{threeparttable}         
\label{table_xenium_dataset}
\end{table}

\begin{table}
	\setlength{\abovecaptionskip}{0.pt}
	\setlength{\belowcaptionskip}{-0.em}
	\centering
	\footnotesize
    \renewcommand{\arraystretch}{1.5}
 \caption{The computation costs compared with state-of-the-art cell segmentation foundation models~\cite{microsam,cellsam,cellpose3,cellpose4}. Here ``Data storage" includes both training and testing datasets. GFLOPs are calculated in inferring 512$\times$512-sized images.}
\begin{threeparttable}
\resizebox{1\textwidth}{!}{
\begin{tabular}{l|ccccc}
\toprule[1.2pt]
  \textbf{Model} &\textbf{Model parameters} &\textbf{Data storage} &\textbf{GPU use} &\textbf{Training time (hours)} &\textbf{Inference GFLOPs}\\
\hline
MicroSAM~\cite{microsam} &312.3M &$\sim$138.41 GB &1$\times$A100 &$\sim$0.5 &1493.9\\
CellSAM~\cite{cellsam} &289.6M &$\sim$80.21 GB &8$\times$H100  &$\sim$144 &910.3\\
Cellpose-cyto3~\cite{cellpose3} &6.6M &$\sim$46.61 GB &unknown &$\sim$20 &281.8\\
Cellpose-SAM~\cite{cellpose4} &304.6M &$\sim$46.61 GB &8$\times$H200 &$\sim$20 &363.8\\
\hline
MicroAtlas &304.6M &$\sim$46.57 TB &8$\times$H800 &$\sim$320 &363.8\\
\toprule[1.2pt]
\end{tabular}
}
\end{threeparttable}         
\label{table_computation_costs}
\end{table}

\clearpage

\begin{table}
\centering
\footnotesize
\caption{The 10 mechanisms of action (MoA) annotated across the 231 U2OS-MoA compounds in the U2OS-MoA dataset~\cite{u2osmoa1,u2osmoa2}. All compounds are dosed at a single concentration (10\,$\mu$M, 48\,h) with 6 replicate wells and 5 imaging sites per well, spread over 18 384-well plates. Categories group the MoA classes by their primary pharmacological target family. The 720 DMSO control fields are excluded from the compound counts.}
\label{tab:moa_list_u2os}
\small
\begin{tabular}{r l l c c}
\hline
\# & MoA class & Category & \# Compounds & \# Fields \\
\hline
1  & ATPase inhibitor                 & Ion pump / transporter    & 18 & 570 \\
2  & Aurora kinase inhibitor          & Kinase                    & 20 & 600 \\
3  & HDAC inhibitor                   & Epigenetic                & 33 & 990 \\
4  & HSP inhibitor                    & Chaperone / proteostasis  & 24 & 720 \\
5  & JAK inhibitor                    & Kinase                    & 21 & 660 \\
6  & PARP inhibitor                   & DNA repair                & 21 & 630 \\
7  & protein synthesis inhibitor      & Translation               & 23 & 690 \\
8  & retinoid receptor agonist        & Nuclear receptor          & 19 & 570 \\
9  & topoisomerase inhibitor          & DNA / cell cycle          & 32 & 960 \\
10 & tubulin polymerization inhibitor & Cytoskeletal              & 20 & 600 \\
\hline
   & Total                            &                           & 231 & 6{,}990 \\
\hline
\end{tabular}
\end{table}

\clearpage

\begin{table}
	\setlength{\abovecaptionskip}{0.pt}
	\setlength{\belowcaptionskip}{-0.em}
	\centering
	\footnotesize
    \renewcommand{\arraystretch}{1.5}
 \caption{Cell segmentation results on 9 internal and 4 external datasets. We compared MicroAtlas with state-of-the-art foundation models, including MicroSAM~\cite{microsam}, CellSAM~\cite{cellsam}, Cellpose-cyto3 (Cellpose 3)~\cite{cellpose3}, and Cellpose-SAM (Cellpose 4)~\cite{cellpose4}. We report the AP@0.5 results with 95\% Confidence Interval (CI). The external datasets are denoted with *. The best results are \textbf{bolded} while the second-best results are \underline{underlined}.}
\begin{threeparttable}
\resizebox{1\textwidth}{!}{
\begin{tabular}{ll|ccccc}
\toprule[1.2pt]
  \textbf{Dataset} &\textbf{Number} &\textbf{MicroSAM} &\textbf{CellSAM} &\textbf{Cellpose-cyto3} &\textbf{Cellpose-SAM} &\textbf{MicroAtlas}\\
\hline

Tissuenet~\cite{tissuenet}    & 1,324 & 36.51(35.66,37.35) & 70.64(69.71,71.58) & \underline{77.79(76.92,78.66)} & 77.46(76.61,78.31) & \textbf{82.92(82.15,83.70)} \\
Livecell~\cite{livecell}      & 1,512 & 64.05(63.04,65.06) & 25.34(23.95,26.73) & 72.24(71.42,73.05) & \textbf{73.61(72.82,74.41)} & \underline{73.37(72.55,74.19)} \\
Cellpose~\cite{cellpose3}     & 68    & 76.50(72.42,80.58) & 72.19(67.86,76.52) & 77.01(72.05,81.97) & \underline{85.50(82.47,88.54)} & \textbf{88.73(86.18,91.29)} \\
DeepBacs~\cite{deepbacs}      & 35    & 67.81(60.67,74.94) & 83.84(79.78,87.91) & 86.84(84.20,89.48) & \underline{90.05(87.35,92.76)} & \textbf{90.24(87.41,93.06)} \\
Omnipose-fluor~\cite{omnipose}& 75    & 82.60(79.04,86.17) & 85.17(80.96,89.37) & 90.40(88.20,92.60) & \underline{90.76(89.29,92.22)} & \textbf{92.45(91.33,93.58)} \\
Omnipose-phc~\cite{omnipose}  & 148   & 76.51(72.61,80.40) & 75.85(71.63,80.08) & 83.94(80.86,87.02) & \underline{89.23(87.04,91.43)} & \textbf{90.80(88.80,92.80)} \\
NeurIPS22~\cite{NeurIPS22}    & 50    & 68.39(60.63,76.14) & 70.76(62.48,79.04) & 64.07(54.47,73.68) & \underline{85.63(80.99,90.26)} & \textbf{94.41(93.19,95.62)} \\
BCCD~\cite{bccd}              & 146   & 83.45(81.67,85.23) & 85.12(83.80,86.44) & 85.39(83.69,87.08) & \underline{91.57(90.43,92.72)} & \textbf{92.79(91.76,93.81)} \\
MoNuSeg~\cite{monuseg}        & 14    & 44.48(34.30,54.66) & 70.39(65.83,74.94) & 41.91(27.79,56.03) & \underline{76.37(73.29,79.45)} & \textbf{82.10(79.19,85.01)} \\
CellBinDB-mIF*~\cite{cellbindb}& 60    & 53.23(49.96,56.51) & 32.61(29.50,35.73) & 63.89(61.15,66.63) & \underline{65.21(62.15,68.27)} & \textbf{82.09(80.19,83.98)} \\
CellBinDB-ssDNA*~\cite{cellbindb} & 276 & 51.39(49.64,53.14) & 16.00(14.74,17.26) & 54.02(52.13,55.90) & \underline{59.24(57.52,60.96)} & \textbf{77.43(76.34,78.52)} \\
CellBinDB-DAPI*~\cite{cellbindb}& 303   & 69.92(68.55,71.29) & 41.72(39.83,43.61) & 66.71(64.78,68.63) & \underline{70.52(69.09,71.96)} & \textbf{75.85(74.56,77.13)} \\
CellBinDB-HE*~\cite{cellbindb} & 405   & 13.77(12.01,15.54) & 39.54(37.08,42.01) & 44.96(42.98,46.93) & \underline{59.15(57.59,60.72)} & \textbf{75.99(75.05,76.93)} \\

\hline
\textbf{Internal}                     & 3,372 & 55.32(54.50,56.14) & 51.68(50.56,52.80) & 75.91(75.32,76.49) & \underline{77.57(77.03,78.11)} & \textbf{79.98(79.44,80.52)} \\

\textbf{External}                     & 1,044 & 42.28(40.56,44.00) & 33.55(32.22,34.88) & 54.75(53.54,55.97) & \underline{62.82(61.89,63.76)} & \textbf{76.68(76.07,77.29)} \\

\hline
\textbf{Overall}                       & 4,416 & 52.23(51.47,53.00) & 47.39(46.45,48.33) & 70.90(70.31,71.50) & \underline{74.08(73.58,74.59)} & \textbf{79.20(78.76,79.64)} \\

\toprule[1.2pt]
\end{tabular}
}
\end{threeparttable}         
\label{table_cell_segmentation}
\end{table}

\clearpage
\begin{table}
    \setlength{\abovecaptionskip}{0.pt}
    \setlength{\belowcaptionskip}{-0.em}
    \centering
    \footnotesize
    \renewcommand{\arraystretch}{1.5}
 \caption{Cell segmentation results on 12 external datasets from the SPATCH platform (\href{https://spatch.pku-genomics.org}{https://spatch.pku-genomics.org}). We report the AP@0.5 results with 95\% Confidence Interval (CI). The best results are \textbf{bolded} while the second-best results are \underline{underlined}.}
\begin{threeparttable}
\resizebox{1\textwidth}{!}{
\begin{tabular}{ll|ccccc}
\toprule[1.2pt]
  \textbf{Dataset} &\textbf{Stain} &\textbf{MicroSAM} &\textbf{CellSAM} &\textbf{Cellpose-cyto3} &\textbf{Cellpose-SAM} &\textbf{MicroAtlas}\\
\hline
CosMx6K\_COAD &DAPI &40.35(25.43,55.27) &19.57(14.36,24.78) &58.65(45.69,71.61) &\underline{59.58(48.34,70.82)} &\textbf{60.57(52.61,68.53)} \\
CosMx6K\_HCC &DAPI &66.73(55.91,77.55) &24.16(18.60,29.72) &\underline{77.74(64.41,91.06)} &76.27(61.46,91.08) &\textbf{82.48(76.41,88.54)} \\
CosMx6K\_OV &DAPI &34.76(13.97,55.56) &18.32(13.18,23.47) &44.01(23.43,64.58) &\underline{48.09(32.69,63.50)} &\textbf{49.03(34.67,63.39)} \\
Xenium5K\_COAD &DAPI &28.39(17.47,39.31) &21.52(17.25,25.78) &\underline{57.87(45.54,70.20)} &53.58(41.42,65.73) &\textbf{60.36(51.98,68.74)} \\
Xenium5K\_HCC &DAPI &68.81(56.57,81.04) &27.21(26.23,28.19) &85.73(82.96,88.50) &\underline{86.30(84.35,88.24)} &\textbf{87.02(83.59,90.44)} \\
Xenium5K\_OV &DAPI &52.20(39.10,65.30) &22.97(20.29,25.65) &\underline{62.91(57.40,68.43)} &60.30(49.83,70.77) &\textbf{69.80(59.39,80.21)} \\
VisiumHD\_COAD &H\&E &11.98(0.00,23.96) &18.13(13.90,22.36) &21.99(5.97,38.02) &\underline{46.11(37.05,55.17)} &\textbf{47.35(35.37,59.33)} \\
VisiumHD\_HCC &H\&E &5.65(-2.20,13.50) &21.78(18.29,25.27) &30.46(19.64,41.28) &\underline{56.44(48.59,64.29)} &\textbf{59.03(50.43,67.64)} \\
VisiumHD\_OV &H\&E &7.92(-0.46,16.29) &22.44(19.56,25.32) &33.89(25.30,42.48) &\underline{58.61(47.05,70.18)} &\textbf{61.07(48.51,73.63)} \\
Stereo\_COAD &H\&E &0.00(0.00,0.00) &0.84(-0.26,1.94) &12.38(1.78,22.99) &\underline{39.89(15.61,64.18)} &\textbf{50.54(30.43,70.64)} \\
Stereo\_HCC &H\&E &0.02(-0.04,0.08) &0.07(-0.13,0.27) &35.18(20.88,49.48) &\underline{61.56(54.83,68.30)} &\textbf{74.32(66.81,81.83)} \\
Stereo\_OV &H\&E &10.15(1.50,18.80) &0.23(-0.09,0.55) &16.74(7.79,25.69) &\underline{53.72(42.41,65.04)} &\textbf{61.34(53.74,68.94)} \\

\hline

\textbf{CosMx6K} &DAPI &47.28(4.86,89.70) &20.68(13.05,28.32) &60.13(18.11,102.15) &\underline{61.31(26.12,96.51)} &\textbf{64.03(21.83,106.23)} \\

\textbf{Xenium5K} &DAPI &49.80(-0.66,100.26) &23.90(16.56,31.24) &\underline{68.84(31.96,105.72)} &66.72(23.80,109.65) &\textbf{72.39(38.82,105.97)} \\

\textbf{VisiumHD} &H\&E &8.52(0.55,16.49) &20.78(15.02,26.55) &28.78(13.57,43.99) &\underline{53.72(37.12,70.32)} &\textbf{55.82(37.43,74.21)} \\

\textbf{Stereo} &H\&E &3.39(-11.16,17.94) &0.38(-0.62,1.38) &21.43(-8.62,51.49) &\underline{51.73(24.47,78.98)} &\textbf{62.07(32.48,91.65)} \\
\hline
\textbf{Overall} & &27.25(11.23,43.26) &16.44(10.09,22.79) &44.80(29.68,59.91) &\underline{58.37(50.33,66.41)} &\textbf{63.58(55.55,71.61)} \\
\toprule[1.2pt]
\end{tabular}
}
\end{threeparttable}         
\label{table_spatch_segmentation_results}
\end{table}

\clearpage

\begin{table}
	\setlength{\abovecaptionskip}{0.pt}
	\setlength{\belowcaptionskip}{-0.em}
	\centering
	\footnotesize
    \renewcommand{\arraystretch}{1.5}
 \caption{Spatial transcriptomics analysis results. ``Number" denotes the number of transcripts, and ``Size" denotes the size of input images.
 We report the results of the unassigned fraction. The best results are \textbf{bolded} while the second-best results are \underline{underlined}.}
\begin{threeparttable}
\resizebox{1\textwidth}{!}{
\begin{tabular}{lll|ccccc|c}
\toprule[1.2pt]
  \textbf{Dataset} &\textbf{Number} &\textbf{Size} &\textbf{MicroSAM} &\textbf{CellSAM} &\textbf{Cellpose-cyto3} &\textbf{Cellpose-SAM} &\textbf{MicroAtlas} &\textbf{Official}\\
\hline
Human-pancreas &8,073,840 &13,770$\times$34,155 &32.83\% &64.47\% &65.97\% &\underline{28.58\%} &\textbf{26.96\%} &24.70\%\\
Human-lung &12,165,021 &17,098$\times$51,187 &42.21\% &56.91\% &52.41\% &\underline{22.93\%} &\textbf{16.29\%} &15.09\%\\
Mouse-colon &82,549,008 &34,104$\times$28,482 &37.36\% &52.71\% &62.81\% &\underline{30.42\%} &\textbf{25.86\%} &24.83\%\\
\hline
\textbf{Overall} &102,787,869 &- &37.58\% &54.13\% &61.83\% &\underline{29.38\%} &\textbf{24.81\%} &23.67\%\\
\bottomrule[1.2pt]
\end{tabular}
}
\end{threeparttable}         
\label{table_spatial_analysis}
\end{table}

\begin{table}
    \setlength{\abovecaptionskip}{0.pt}
    \setlength{\belowcaptionskip}{-0.em}
    \centering
    \footnotesize
    \renewcommand{\arraystretch}{1.5}
    \caption{Cell-type-specific marker transcript recovery per tissue compartment across the three tissues. For each annotated cell type, we sum the transcripts of its type-exclusive marker genes assigned to cells. Values are percentages of the official results. The best results are \textbf{bolded} while the second-best results are \underline{underlined}.}
\begin{threeparttable}
\begin{tabular}{ll|ccccc}
\toprule[1.2pt]
  \textbf{Tissue} &\textbf{Compartment} &\textbf{MicroSAM} &\textbf{CellSAM} &\textbf{Cellpose-cyto3} &\textbf{Cellpose-SAM} &\textbf{MicroAtlas}\\
\hline
Human pancreas &Immune &89.4 &52.9 &53.4 &\underline{89.6} &\textbf{93.4} \\
 &Stromal and vascular &87.6 &50.0 &47.6 &\underline{88.6} &\textbf{91.3} \\
 &Epithelial &85.3 &38.6 &37.8 &\underline{98.1} &\textbf{99.4} \\
 &Endocrine &76.3 &41.9 &39.7 &\textbf{95.5} &\underline{91.1} \\
 &\textbf{All types} &86.1 &43.6 &42.4 &\underline{94.4} &\textbf{96.2} \\
\hline
Human lung &Immune &63.6 &37.9 &51.0 &\underline{86.4} &\textbf{95.4} \\
 &Stromal and vascular &60.5 &41.2 &52.0 &\underline{83.4} &\textbf{92.2} \\
 &Epithelial &69.5 &56.3 &54.2 &\underline{92.1} &\textbf{98.8} \\
 &\textbf{All types} &63.7 &43.8 &52.2 &\underline{86.6} &\textbf{94.9} \\
\hline
Mouse colon &Immune &81.3 &59.8 &48.3 &\underline{91.3} &\textbf{97.4} \\
 &Epithelial &83.3 &69.0 &48.2 &\underline{92.9} &\textbf{98.9} \\
 &\textbf{All types} &83.2 &68.9 &48.2 &\underline{92.9} &\textbf{98.9} \\
\bottomrule[1.2pt]
\end{tabular}
\end{threeparttable}
\vspace{2pt}
\begin{minipage}{\textwidth}
\footnotesize
\setlength{\parindent}{0pt}
\textbf{Immune}: B cells, Dendritic cells, Granulocytes, Macrophages, Monocytes, Plasmacytoid dendritic cells, T cells, Hematopoietic stem cell, Hematopoietic stem cell large, Intestinal macrophage.\par
\textbf{Stromal and vascular}: Endothelial cells, Fibroblasts, Smooth muscle cells.\par
\textbf{Epithelial}: Ductal cells, Exocrine glandular cells, Ciliated cells, Club cells, Enterocyte of epithelium of large intestine, Epithelial cell of large intestine, Intestinal crypt stem cell, Large intestine goblet cell, Alveolar Type I/II cells.\par
\textbf{Endocrine}: Alpha/Beta/Delta/Epsilon/Gamma cells.\par
\end{minipage}
\label{table_marker_recovery_compartment}
\end{table}

\begin{table}
    \setlength{\abovecaptionskip}{0.pt}
    \setlength{\belowcaptionskip}{-0.em}
    \centering
    \footnotesize
    \renewcommand{\arraystretch}{1.5}
    \caption{Cell-type-specific marker transcript recovery on the three tissues (per cell type). Values are percentages of the official results. The best results are \textbf{bolded} while the second-best results are \underline{underlined}.}
\begin{threeparttable}
\begin{tabular}{ll|ccccc}
\toprule[1.2pt]
  \textbf{Tissue} &\textbf{Cell type} &\textbf{MicroSAM} &\textbf{CellSAM} &\textbf{Cellpose-cyto3} &\textbf{Cellpose-SAM} &\textbf{MicroAtlas}\\
\hline
Human pancreas &B cells &91.4 &51.2 &64.9 &\underline{95.1} &\textbf{95.8} \\
 &Dendritic cells &85.9 &52.3 &72.4 &\underline{91.8} &\textbf{95.7} \\
 &Granulocytes &89.0 &48.1 &52.9 &\underline{93.4} &\textbf{96.2} \\
 &Macrophages &\underline{87.7} &49.7 &51.9 &86.5 &\textbf{90.7} \\
 &Monocytes &88.9 &52.8 &47.0 &\underline{93.8} &\textbf{96.8} \\
 &Plasmacytoid dendritic cells &88.1 &54.8 &75.8 &\underline{89.1} &\textbf{93.1} \\
 &T cells &92.1 &59.7 &54.4 &\underline{92.9} &\textbf{96.7} \\
 &Endothelial cells &85.9 &43.1 &49.9 &\underline{91.0} &\textbf{93.9} \\
 &Fibroblasts &\underline{89.2} &55.7 &46.8 &87.2 &\textbf{89.8} \\
 &Smooth muscle cells &86.8 &48.0 &45.8 &\underline{88.2} &\textbf{90.7} \\
 &Ductal cells &87.4 &45.9 &44.5 &\underline{98.0} &\textbf{98.5} \\
 &Exocrine glandular cells &84.0 &34.2 &33.8 &\underline{98.1} &\textbf{100.0} \\
 &Alpha cells &80.5 &44.8 &40.9 &\textbf{94.6} &\underline{90.4} \\
 &Beta cells &73.1 &39.9 &37.0 &\textbf{96.5} &\underline{91.6} \\
 &Delta cells &75.5 &40.1 &40.4 &\textbf{94.9} &\underline{90.3} \\
 &Epsilon cells &75.3 &42.1 &59.3 &\underline{91.4} &\textbf{93.7} \\
 &Gamma cells &\underline{91.9} &56.4 &54.2 &\textbf{99.0} &91.7 \\
\hline
Human lung &B cells &60.0 &35.9 &67.5 &\underline{89.6} &\textbf{96.7} \\
 &Dendritic cells &70.4 &55.8 &64.7 &\underline{91.5} &\textbf{101.2} \\
 &Granulocytes &68.0 &43.2 &56.1 &\underline{89.0} &\textbf{97.3} \\
 &Macrophages &63.1 &40.7 &46.1 &\underline{85.0} &\textbf{93.6} \\
 &Plasmacytoid dendritic cells &58.3 &40.1 &77.4 &\underline{96.4} &\textbf{103.4} \\
 &T cells &63.8 &31.3 &55.8 &\underline{87.9} &\textbf{97.9} \\
 &Endothelial cells &61.7 &41.0 &59.6 &\underline{85.7} &\textbf{93.2} \\
 &Fibroblasts &57.9 &37.9 &47.9 &\underline{80.7} &\textbf{90.8} \\
 &Smooth muscle cells &62.3 &46.1 &47.3 &\underline{84.1} &\textbf{92.7} \\
 &Alveolar Type I cells &73.9 &57.8 &54.1 &\underline{92.8} &\textbf{99.2} \\
 &Alveolar Type II cells &70.1 &55.8 &60.2 &\underline{92.2} &\textbf{97.8} \\
 &Ciliated cells &67.8 &55.8 &54.1 &\underline{91.9} &\textbf{98.7} \\
 &Club cells &57.5 &42.3 &77.7 &\underline{91.4} &\textbf{97.9} \\
\hline
Mouse colon &Hematopoietic stem cell &64.0 &29.8 &51.7 &\underline{92.1} &\textbf{97.6} \\
 &Hematopoietic stem cell large &74.3 &47.9 &49.8 &\underline{90.8} &\textbf{97.7} \\
 &Intestinal macrophage &90.5 &75.5 &46.3 &\underline{91.6} &\textbf{97.1} \\
 &Enterocyte of epithelium of large intestine &79.4 &62.8 &48.4 &\underline{93.4} &\textbf{99.2} \\
 &Epithelial cell of large intestine &81.0 &69.0 &48.9 &\underline{92.7} &\textbf{98.7} \\
 &Intestinal crypt stem cell &84.8 &70.2 &47.4 &\underline{92.8} &\textbf{99.1} \\
 &Large intestine goblet cell &\underline{93.2} &79.5 &48.2 &92.3 &\textbf{97.8} \\
\hline
\multicolumn{2}{l|}{\textbf{Average over the 37 cell types}} &77.2 &49.7 &53.5 &\underline{91.5} &\textbf{95.8} \\
\bottomrule[1.2pt]
\end{tabular}
\end{threeparttable}
\label{table_marker_recovery_celltype}
\end{table}

\clearpage

\begin{table}
	\setlength{\abovecaptionskip}{0.pt}
	\setlength{\belowcaptionskip}{-0.em}
	\centering
	\footnotesize
    \renewcommand{\arraystretch}{1.5}
 \caption{Cell phenotyping results on the TNBC-MIBI dataset~\cite{TNBC-MIBI}. 
 We report the results of the segmentation error rates with 95\% CI (average of 17 classes), where lower error rates represent better performance. The best results are \textbf{bolded} while the second-best results are \underline{underlined}.}
\begin{threeparttable}
\resizebox{1\textwidth}{!}{
\begin{tabular}{l|ccccc}
\toprule[1.2pt]
  &\textbf{MicroSAM} &\textbf{CellSAM} &\textbf{Cellpose-cyto3} &\textbf{Cellpose-SAM} &\textbf{MicroAtlas}\\
\hline
Error rates (\%) &92.20(90.58,93.83) &43.85(41.42,46.28) &81.30(77.86,84.74) &\underline{34.43(31.59,37.28)} &\textbf{31.27(28.21,34.33)}\\
\bottomrule[1.2pt]
\end{tabular}
}
\end{threeparttable}         
\label{table_cell_phenotyping}
\end{table}

\begin{table}
	\setlength{\abovecaptionskip}{0.pt}
	\setlength{\belowcaptionskip}{-0.em}
	\centering
	\footnotesize
    \renewcommand{\arraystretch}{1.5}
 \caption{Per-class cell phenotyping error rates on the TNBC-MIBI dataset~\cite{TNBC-MIBI}.
 We report per-class error rates with 95\% CI (per-patient MACRO average). The best results are \textbf{bolded} while the second-best results are \underline{underlined}.}
\begin{threeparttable}
\resizebox{1\textwidth}{!}{
\begin{tabular}{l|ccccc}
\toprule[1.2pt]
  &\textbf{MicroSAM} &\textbf{CellSAM} &\textbf{Cellpose-cyto3} &\textbf{Cellpose-SAM} &\textbf{MicroAtlas}\\
\hline
Unidentified & 97.85(96.22,99.48) & 54.95(48.92,60.99) & 90.17(86.17,94.17) & \underline{47.91(41.26,54.55)} & \textbf{46.89(40.16,53.63)}\\
Endothelial & 91.04(86.84,95.24) & 39.50(36.30,42.70) & 76.56(69.50,83.61) & \underline{29.78(23.84,35.72)} & \textbf{26.47(21.96,30.98)}\\
Mesenchymal & 93.03(90.84,95.21) & 48.10(43.66,52.54) & 84.46(80.83,88.10) & \underline{39.42(35.39,43.45)} & \textbf{36.41(31.51,41.31)}\\
Tumor & 97.53(96.05,99.01) & 63.10(53.26,72.95) & 96.52(94.47,98.56) & \underline{55.27(45.74,64.79)} & \textbf{54.33(44.83,63.83)}\\
Keratin+Tumor & 80.60(78.01,83.19) & 47.30(44.03,50.57) & 70.44(66.79,74.10) & \underline{35.27(32.07,38.46)} & \textbf{32.67(29.30,36.04)}\\
Tregs & 88.87(82.55,95.19) & 37.88(27.77,47.98) & 69.35(58.61,80.09) & \textbf{20.85(11.83,29.87)} & \underline{21.53(10.38,32.68)}\\
CD4\_T & 95.94(94.40,97.48) & 40.16(36.27,44.05) & 86.30(82.01,90.60) & \underline{30.55(25.49,35.61)} & \textbf{26.04(21.47,30.60)}\\
CD8\_T & 92.95(90.07,95.84) & 36.82(31.53,42.10) & 80.44(75.56,85.31) & \underline{27.30(22.17,32.43)} & \textbf{21.52(17.80,25.24)}\\
CD3\_T & 93.10(90.54,95.67) & 38.12(32.56,43.68) & 79.04(72.16,85.92) & \underline{26.34(20.71,31.97)} & \textbf{22.94(17.53,28.36)}\\
NK & 90.93(82.94,98.92) & 34.07(28.67,39.47) & 73.05(62.03,84.06) & \underline{25.88(18.47,33.29)} & \textbf{22.21(14.20,30.21)}\\
B & 95.19(92.02,98.36) & 36.67(31.24,42.10) & 80.40(71.54,89.26) & \underline{30.44(23.37,37.52)} & \textbf{25.16(17.00,33.32)}\\
Neutrophils & 90.08(84.72,95.45) & 39.50(35.79,43.21) & 81.16(75.33,86.99) & \underline{29.71(25.03,34.39)} & \textbf{26.17(21.65,30.68)}\\
Macrophages & 90.36(88.34,92.38) & 40.57(38.51,42.62) & 78.88(75.21,82.55) & \underline{31.37(28.28,34.45)} & \textbf{26.78(23.86,29.70)}\\
DC & 93.28(87.19,99.36) & 43.03(29.40,56.65) & 74.62(59.13,90.12) & \textbf{28.78(13.56,44.00)} & \underline{30.78(15.73,45.83)}\\
DC\_Mono & 94.42(92.40,96.44) & 38.54(35.45,41.63) & 81.03(76.06,86.01) & \underline{28.28(23.89,32.68)} & \textbf{24.48(20.36,28.59)}\\
Mono\_Neu & 95.80(94.05,97.55) & 51.36(46.08,56.63) & 87.11(81.41,92.81) & \underline{48.73(41.58,55.88)} & \textbf{44.57(37.13,52.00)}\\
Other\_Immune & 90.61(87.32,93.89) & 44.06(40.21,47.91) & 81.69(76.40,86.98) & \underline{34.26(30.04,38.49)} & \textbf{32.38(28.01,36.76)}\\
\bottomrule[1.2pt]
\end{tabular}
}
\end{threeparttable}
\label{table_per_class_error}
\end{table}

\rev{\begin{table}
    \setlength{\abovecaptionskip}{0.pt}
    \setlength{\belowcaptionskip}{-0.em}
    \centering
    \footnotesize
    \renewcommand{\arraystretch}{1.05}
 \caption{Per-patient spatial organization results on the TNBC-MIBI dataset~\cite{TNBC-MIBI}. We report, for each of the 40 evaluable patients, the number of matched cells, the reference and MicroAtlas tumor-proximity fractions $p_{30}$, and the absolute deviation between them, where $p_{30}$ is the fraction of matched immune cells with at least one matched tumor-cell centroid within 30\,$\mu$m. Cells are matched to the reference at IoU$\geq$0.5 with reference identities kept fixed, and only the centroid coordinates are replaced by those reported by MicroAtlas, so every deviation stems from the location of the matched cells. \emph{Index} is the fixed patient order used in Figure~\ref{fig_protein_results}d and \emph{Patient} is the identifier in the released per-patient file, which skips 30 because that patient is not evaluable. Across the 40 patients the mean $|\Delta|$ is 0.33\%, the median is 0.21\%, the maximum is 2.01\%, and 39 of the 40 patients are below 2\%.}
\begin{threeparttable}
\begin{tabular}{r r r c c c}
\toprule[1.2pt]
\textbf{Index} &\textbf{Patient} &\textbf{Matched cells} &\textbf{Ref.\ $p_{30}$ (\%)} &\textbf{MicroAtlas $p_{30}$ (\%)} &$\boldsymbol{|\Delta|}$ \textbf{(\%)}\\
\hline
1 & 1 & 4661 & 82.43 & 82.65 & 0.21\\
2 & 2 & 2586 & 99.25 & 99.00 & 0.25\\
3 & 3 & 5565 & 71.02 & 70.88 & 0.14\\
4 & 4 & 6063 & 27.31 & 27.19 & 0.13\\
5 & 5 & 4490 & 43.01 & 43.01 & 0.00\\
6 & 6 & 5119 & 64.92 & 64.17 & 0.75\\
7 & 7 & 2817 & 94.27 & 94.27 & 0.00\\
8 & 8 & 2638 & 96.60 & 96.17 & 0.43\\
9 & 9 & 5088 & 59.49 & 59.24 & 0.24\\
10 & 10 & 3987 & 84.27 & 84.23 & 0.04\\
11 & 11 & 3813 & 99.54 & 99.70 & 0.15\\
12 & 12 & 5508 & 94.27 & 94.15 & 0.13\\
13 & 13 & 6924 & 83.39 & 83.18 & 0.21\\
14 & 14 & 4927 & 93.14 & 93.25 & 0.11\\
15 & 15 & 2903 & 97.78 & 97.78 & 0.00\\
16 & 16 & 6280 & 43.89 & 43.37 & 0.53\\
17 & 17 & 6127 & 92.33 & 92.43 & 0.10\\
18 & 18 & 4248 & 100.00 & 100.00 & 0.00\\
19 & 19 & 2988 & 85.91 & 83.89 & 2.01\\
20 & 20 & 3511 & 90.31 & 90.58 & 0.26\\
21 & 21 & 4661 & 97.45 & 97.66 & 0.21\\
22 & 22 & 2645 & 100.00 & 100.00 & 0.00\\
23 & 23 & 3428 & 87.02 & 86.47 & 0.55\\
24 & 24 & 3663 & 100.00 & 100.00 & 0.00\\
25 & 25 & 2207 & 97.73 & 98.30 & 0.57\\
26 & 26 & 3429 & 98.75 & 98.75 & 0.00\\
27 & 27 & 3393 & 91.98 & 91.84 & 0.15\\
28 & 28 & 5622 & 20.20 & 20.16 & 0.05\\
29 & 29 & 4199 & 93.66 & 93.13 & 0.53\\
30 & 31 & 2619 & 97.49 & 97.07 & 0.42\\
31 & 32 & 4231 & 72.22 & 71.64 & 0.58\\
32 & 33 & 1412 & 82.49 & 83.87 & 1.38\\
33 & 34 & 2295 & 59.78 & 59.58 & 0.20\\
34 & 35 & 7475 & 9.28 & 9.23 & 0.04\\
35 & 36 & 2357 & 47.68 & 47.24 & 0.44\\
36 & 37 & 5753 & 44.38 & 43.96 & 0.41\\
37 & 38 & 3072 & 98.80 & 98.67 & 0.13\\
38 & 39 & 3156 & 66.53 & 65.96 & 0.57\\
39 & 40 & 3660 & 42.64 & 41.92 & 0.72\\
40 & 41 & 3661 & 53.16 & 52.58 & 0.57\\
\hline
\multicolumn{6}{l}{Summary over the 40 patients: mean $|\Delta|$ = 0.33\%, median = 0.21\%, maximum = 2.01\%; 39/40 patients below 2\%.}\\
\bottomrule[1.2pt]
\end{tabular}
\end{threeparttable}
\label{table_tnbc_proximity_patients}
\end{table}}

\rev{\begin{table}
        \setlength{\abovecaptionskip}{0.pt}
        \setlength{\belowcaptionskip}{-0.em}
        \centering
        \footnotesize
    \renewcommand{\arraystretch}{1.5}
 \caption{Cell phenotyping, composition and spatial organization results on the IMMUcan IMC examples~\cite{IMC}. We report the three-group macro-F1, the lineage-composition deviation and the 30\,$\mu$m tumor-proximity deviation of each model, all in \%. Macro-F1 and the proximity deviation are averaged over the 13 gated fields, and their 95\% confidence intervals in parentheses come from resampling the fields (4,000 bootstrap draws), so they are conditional on the four patients that contribute these fields; the composition deviation is the largest absolute difference of the three lineage fractions from the reference, computed from cells pooled over all fields, and therefore has no field-level interval. The best value in each row is \textbf{bolded}. Field-level values are listed in Supplementary Tables~\ref{table_imc_macro_f1_field} and \ref{table_imc_proximity_composition}.}
\begin{threeparttable}
\resizebox{1\textwidth}{!}{
\begin{tabular}{l|ccccc}
\toprule[1.2pt]
  &\textbf{MicroSAM} &\textbf{CellSAM} &\textbf{Cellpose-cyto3} &\textbf{Cellpose-SAM} &\textbf{MicroAtlas}\\
\hline
Three-group macro-F1 (\%) & 34.34(28.16,40.93) & 5.46(2.80,8.60) & 47.58(37.63,57.38) & 68.03(61.21,74.13) & \textbf{77.68(72.63,82.85)}\\
Composition deviation (\%) & 11.67 & 37.11 & 4.23 & 4.00 & \textbf{1.14}\\
30\,$\mu$m proximity deviation (\%) & 6.35(3.93,9.15) & 15.63(10.49,21.40) & 6.39(3.62,9.40) & 2.86(1.52,4.49) & \textbf{2.33(1.58,3.22)}\\
\bottomrule[1.2pt]
\end{tabular}
}
\end{threeparttable}
\label{table_imc_endpoint_summary}
\end{table}}

\rev{\begin{table}
        \setlength{\abovecaptionskip}{0.pt}
        \setlength{\belowcaptionskip}{-0.em}
        \centering
        \footnotesize
    \renewcommand{\arraystretch}{1.25}
 \caption{Per-field cell phenotyping results on the IMMUcan IMC examples~\cite{IMC}. We report the three-group macro-F1 of each gated field, with Tumor, Immune and Stroma as the three groups, computed against the manually gated identities of that field. \emph{Mean} is the unweighted average over the 13 gated fields and corresponds to the first bar of Figure~\ref{fig_protein_results}f, whose 95\% bootstrap interval reflects the spread across fields.}
\begin{threeparttable}
\begin{tabular}{l|ccccc}
\toprule[1.2pt]
 \textbf{Field} &\textbf{MicroSAM} &\textbf{CellSAM} &\textbf{Cellpose-cyto3} &\textbf{Cellpose-SAM} &\textbf{MicroAtlas}\\
\hline
Patient1\_001 & 17.39 & 6.90 & 53.91 & 57.63 & 67.72\\
Patient1\_002 & 43.37 & 16.72 & 58.37 & 72.28 & 77.46\\
Patient1\_003 & 17.33 & 3.58 & 10.71 & 60.20 & 61.44\\
Patient2\_001 & 30.93 & 1.16 & 53.65 & 65.83 & 73.95\\
Patient2\_002 & 45.94 & 15.68 & 62.57 & 78.17 & 84.98\\
Patient2\_003 & 58.20 & 4.38 & 77.06 & 85.59 & 93.12\\
Patient2\_004 & 40.00 & 0.00 & 66.67 & 66.67 & 66.67\\
Patient3\_001 & 28.26 & 2.82 & 42.85 & 75.52 & 82.11\\
Patient3\_002 & 35.72 & 3.63 & 58.02 & 67.73 & 70.86\\
Patient4\_005 & 37.96 & 2.76 & 44.57 & 67.29 & 91.46\\
Patient4\_006 & 19.44 & 0.98 & 19.33 & 76.70 & 77.09\\
Patient4\_007 & 32.56 & 1.72 & 34.24 & 36.60 & 87.28\\
Patient4\_008 & 39.29 & 10.69 & 36.63 & 74.25 & 75.70\\
\hline
\emph{Mean} & 34.34 & 5.46 & 47.58 & 68.03 & \textbf{77.68}\\
\bottomrule[1.2pt]
\end{tabular}
\end{threeparttable}
\label{table_imc_macro_f1_field}
\end{table}}

\rev{\begin{table}
        \setlength{\abovecaptionskip}{0.pt}
        \setlength{\belowcaptionskip}{-0.em}
        \centering
        \footnotesize
    \renewcommand{\arraystretch}{1.25}
\caption{Per-field spatial organization and composition results on the IMMUcan IMC examples~\cite{IMC}. \textbf{Top:} We report the fraction of immune cells with at least one tumor-cell centroid within 30\,$\mu$m, calculated using all predicted and reference objects in each field. Cellular phenotypes were assigned to both predicted and reference objects using the same protein-expression classifier. The \emph{mean $|\Delta|$} represents the average absolute deviation between model-derived and reference proximity measurements across the 13 evaluated fields and corresponds to the third bar of Figure~\ref{fig_protein_results}f. \textbf{Bottom:} Lineage fractions of recovered gated cells, pooled across all fields using their reference identities. The \emph{max $|\Delta|$} represents the maximum absolute deviation in lineage composition and corresponds to the second bar of Figure~\ref{fig_protein_results}f.}
\begin{threeparttable}
\begin{tabular}{l|cccccc}
\toprule[1.2pt]
  &\textbf{Reference} &\textbf{MicroSAM} &\textbf{CellSAM} &\textbf{Cellpose-cyto3} &\textbf{Cellpose-SAM} &\textbf{MicroAtlas}\\
\hline
Patient1\_001 & 62.81 & 62.18 & 52.46 & 62.75 & 61.04 & 61.03\\
Patient1\_002 & 76.58 & 67.88 & 65.71 & 68.61 & 76.80 & 72.27\\
Patient1\_003 & 29.12 & 12.37 & 12.19 & 13.92 & 18.99 & 22.96\\
Patient2\_001 & 38.09 & 35.07 & 23.70 & 38.04 & 35.95 & 36.37\\
Patient2\_002 & 31.97 & 28.90 & 25.33 & 29.31 & 35.55 & 29.68\\
Patient2\_003 & 42.79 & 38.37 & 37.59 & 37.89 & 43.18 & 41.25\\
Patient2\_004 & 37.70 & 30.71 & 15.34 & 28.70 & 34.71 & 35.40\\
Patient3\_001 & 73.23 & 87.34 & 36.61 & 82.43 & 74.81 & 73.32\\
Patient3\_002 & 89.32 & 80.61 & 81.79 & 84.66 & 88.41 & 86.93\\
Patient4\_005 & 42.89 & 38.42 & 16.67 & 35.56 & 49.03 & 40.15\\
Patient4\_006 & 12.29 & 11.43 & 1.52 & 14.80 & 12.37 & 13.17\\
Patient4\_007 & 7.44 & 4.18 & 2.94 & 6.49 & 9.59 & 6.32\\
Patient4\_008 & 73.41 & 65.85 & 42.59 & 54.90 & 68.34 & 70.46\\
\hline
\emph{Mean} & 47.51 & 43.33 & 31.88 & 42.93 & 46.83 & 45.33\\
\emph{mean $|\Delta|$} & -- & 6.35 & 15.63 & 6.39 & 2.86 & 2.33\\
\hline
Tumor (\%) & 45.63 & 57.30 & 82.74 & 49.86 & 49.58 & 46.77\\
Immune (\%) & 51.16 & 40.66 & 16.58 & 47.35 & 47.16 & 50.01\\
Stroma (\%) & 3.21 & 2.04 & 0.68 & 2.79 & 3.26 & 3.22\\
\emph{max $|\Delta|$} & -- & 11.67 & 37.11 & 4.23 & 4.00 & 1.14\\
\bottomrule[1.2pt]
\end{tabular}
\end{threeparttable}
\label{table_imc_proximity_composition}
\end{table}}

\clearpage
\rev{\begin{table}
        \setlength{\abovecaptionskip}{0.pt}
        \setlength{\belowcaptionskip}{-0.em}
        \centering
        \footnotesize
    \renewcommand{\arraystretch}{1.5}
 \caption{Nuclear segmentation and classification results on the NucSeg dataset~\cite{nucSeg}, an H\&E cutaneous squamous cell carcinoma (cSCC) benchmark whose nuclei are annotated into five classes: granulocyte, lymphocyte, plasma, stromal, and tumor. All four models are fine-tuned under the same patient-level five-fold cross-validation split and scored on the held-out folds of every patient. We report AP@0.5 (a predicted nucleus counts as a true positive only when its class matches the ground truth and its IoU with the matched target is at least 0.5), averaged per class over the five folds and shown as \emph{mean $\pm$ standard deviation} in \%. \emph{Macro AP} is the unweighted mean over the five classes. The best results are \textbf{bolded} while the second-best results are \underline{underlined}.}
\begin{threeparttable}
\begin{tabular}{l|cccc}
\toprule[1.2pt]
  &\textbf{HoVer-Net~\cite{hovernet}} &\textbf{HoVer-NeXt~\cite{Hover-next}} &\textbf{Cellpose-SAM~\cite{cellpose4}} &\textbf{MicroAtlas}\\
\hline
Average & 37.82 $\pm$ 2.66 & \underline{42.21 $\pm$ 2.56} & 42.16 $\pm$ 4.61 & \textbf{45.29 $\pm$ 1.97}\\
\hline
Granulocyte & 33.35 $\pm$ 12.98 & \underline{41.30 $\pm$ 7.02} & 38.41 $\pm$ 12.19 & \textbf{41.42 $\pm$ 6.14}\\
Lymphocyte  & 43.06 $\pm$ 10.88 & \underline{47.00 $\pm$ 13.39} & 46.14 $\pm$ 13.84 & \textbf{49.75 $\pm$ 16.22}\\
Plasma  & 28.89 $\pm$ 12.84 & \underline{32.47 $\pm$ 11.17} & 31.49 $\pm$ 13.59 & \textbf{34.30 $\pm$ 13.33}\\
Stromal  & 32.29 $\pm$ 6.96 & 36.43 $\pm$ 6.60 & \underline{37.91 $\pm$ 7.39} & \textbf{41.00 $\pm$ 7.45}\\
Tumor  & 51.52 $\pm$ 5.22 & 53.85 $\pm$ 8.18 & \underline{56.85 $\pm$ 9.40} & \textbf{59.97 $\pm$ 9.08}\\
\bottomrule[1.2pt]
\end{tabular}
\end{threeparttable}
\label{table_nucseg_cv5_ap}
\end{table}}

\begin{table}
	\setlength{\abovecaptionskip}{0.pt}
	\setlength{\belowcaptionskip}{-0.em}
	\centering
	\footnotesize
    \renewcommand{\arraystretch}{1.5}
 \caption{Spearman correlations between the inflammatory nuclear fraction and five bulk RNA immune programs across the three TCGA cohorts. All $p$-values are two-sided. Asterisks denote significance at \textbf{*}$p<0.05$ and \textbf{**}$p<0.01$.}
\begin{threeparttable}
\begin{tabular}{llcc}
\toprule[1.2pt]
\textbf{Cohort} & \textbf{Program} & \textbf{$\rho$} & \textbf{$p$}\\
\hline
TCGA-COAD & CytoBroad   & +0.327 \textbf{**} & $5.8\times10^{-12}$\\
TCGA-COAD & IFN-$\gamma$  & +0.274 \textbf{**} & $1.1\times10^{-8}$\\
TCGA-COAD & Checkpoint  & +0.313 \textbf{**} & $5.1\times10^{-11}$\\
TCGA-COAD & TLS         & +0.322 \textbf{**} & $1.2\times10^{-11}$\\
TCGA-COAD & MCP immune  & +0.351 \textbf{**} & $1.0\times10^{-13}$\\
\hline
TCGA-STAD & CytoBroad   & +0.287 \textbf{**} & $4.2\times10^{-8}$\\
TCGA-STAD & IFN-$\gamma$  & +0.235 \textbf{**} & $7.8\times10^{-6}$\\
TCGA-STAD & Checkpoint  & +0.287 \textbf{**} & $4.2\times10^{-8}$\\
TCGA-STAD & TLS         & +0.296 \textbf{**} & $1.5\times10^{-8}$\\
TCGA-STAD & MCP immune  & +0.311 \textbf{**} & $2.4\times10^{-9}$\\
\hline
TCGA-CESC & CytoBroad   & +0.319 \textbf{**} & $1.6\times10^{-7}$\\
TCGA-CESC & IFN-$\gamma$  & +0.345 \textbf{**} & $1.2\times10^{-8}$\\
TCGA-CESC & Checkpoint  & +0.355 \textbf{**} & $4.3\times10^{-9}$\\
TCGA-CESC & TLS         & +0.321 \textbf{**} & $1.3\times10^{-7}$\\
TCGA-CESC & MCP immune  & +0.336 \textbf{**} & $3.1\times10^{-8}$\\
\bottomrule[1.2pt]
\end{tabular}
\end{threeparttable}
\label{table_he_rna_concordance}
\end{table}

\clearpage

\begin{table}
    \setlength{\abovecaptionskip}{0.pt}
    \setlength{\belowcaptionskip}{-0.em}
    \centering
    \footnotesize
    \renewcommand{\arraystretch}{1.5}
 \caption{Morphological profiling results on the U2OS-MoA dataset~\cite{u2osmoa1,u2osmoa2}.
 We report the NMI and ARI results (10 MoA classes) with 95\% CI. The best results are \textbf{bolded} while the second-best results are \underline{underlined}.}
\begin{threeparttable}
\begin{tabular}{l|ccccc}
\toprule[1.2pt]
  &\textbf{MicroSAM} &\textbf{CellSAM} &\textbf{Cellpose-cyto3} &\textbf{Cellpose-SAM} &\textbf{MicroAtlas}\\
\hline

\textbf{NMI} &\underline{0.619(0.560,0.677)} &0.498(0.446,0.549) &0.556(0.500,0.611) &0.579(0.515,0.643) &\textbf{0.647(0.597,0.697)} \\

\textbf{ARI} &\underline{0.481(0.388,0.574)} &0.357(0.275,0.440) &0.399(0.312,0.486) &0.421(0.320,0.522) &\textbf{0.532(0.447,0.617)} \\

\bottomrule[1.2pt]
\end{tabular}
\end{threeparttable}
\label{table_morphology_profiling}
\end{table}

\begin{table}
    \setlength{\abovecaptionskip}{0.pt}
    \setlength{\belowcaptionskip}{-0.em}
    \centering
    \footnotesize
    \renewcommand{\arraystretch}{1.5}
    \caption{Feature naming scheme of the 68 morphological features displayed in the
    contribution heatmap. Each feature name follows the pattern
    Statistic-Channel-Aggregation.}
    \begin{threeparttable}
    \begin{tabular}{lp{0.35\textwidth}p{0.45\textwidth}}
    \toprule[1.2pt]
    \textbf{Field} &\textbf{Meaning} &\textbf{Values and example}\\
    \hline
    Statistic &Per-cell summary statistic. &Mean, Std, StdEdge, MAD, Min, Max, Range, LowerQuartile (LQ), Median, UpperQuartile (UQ), MeanEdge; co-localisation methods Pearson, Manders1, Manders2, Overlap; 13 GLCM descriptors; morphometric descriptors Area, Eccentricity, EquivalentDiameter (EqDiam), Extent, Solidity.\\
    Channel &Fluorescence channel the statistic is evaluated on. &DNA, RNA, AGP, ER, Mito; Bin1--Bin4 (concentric rings from nucleus edge outward); s8 (GLCM pixel distance of 8).\\
    Aggregation &Field-level statistic pooling the single-cell values across all cells of a field. &median (robust central tendency); mad = median absolute deviation (robust dispersion).\\
    \bottomrule[1.2pt]
    \end{tabular}
    \end{threeparttable}
    \label{table_feature_naming}
    \end{table}

\begin{table}
\centering
\footnotesize
\caption{Biomarker feature category distribution on U2OS-MoA dataset, identified with Welch's $t$-test and Bonferroni correction across the 10 MoA classes. A feature is counted as a biomarker only if it is simultaneously significant against the remaining MoA classes and against the same-plate DMSO controls ($\alpha = 0.05$, corrected over all 305 treatment-level features). Counts are numbers of distinct features, so a feature that is a biomarker of several classes is counted once. A larger count indicates a more informative biomarker category. Intensity and Correlation jointly account for 65.2\% of all biomarkers.}
\label{table_feature_importance_u2os}
\begin{threeparttable}
\begin{tabular}{lcc}
\toprule
Feature category & Significant features (\#) & Share (\%)\\
\midrule
Intensity            & 92 & 39.5 \\
Correlation          & 60 & 25.8 \\
RadialDistribution   & 35 & 15.0 \\
Texture              & 22 &  9.4 \\
AreaShape            & 14 &  6.0 \\
Granularity          & 10 &  4.3 \\
\midrule
Total                & 233 & 100.0 \\
\bottomrule
\end{tabular}
\end{threeparttable}
\end{table}

\begin{table}
\centering
\small
\caption{Strongest morphological biomarkers for each MoA class on U2OS-MoA dataset, ranked by
absolute Cohen's $d$ from Welch's $t$-test against the remaining classes.
Each feature is the most discriminative marker for its respective MoA class.
The direction of perturbation is indicated by the sign of $d$. Higher $|d|$ reflects stronger class separability.}
\label{table_top_biomarkers_u2os}
\begin{threeparttable}
\resizebox{1\textwidth}{!}{
\begin{tabular}{clcccc}
\toprule
Rank & MoA class & Biomarker (feature) & Biomarkers (\#) & Cohen's $d$ & Direction\\
\midrule
1  & tubulin polymerization inhibitor & Cell diameter heterogeneity (equivalent diameter, MAD)      & 127 & 4.04    & $\uparrow$ \\
2  & HDAC inhibitor                   & DNA radial signal distribution, innermost bin (MAD)         & 67  & 2.71    & $\uparrow$ \\
3  & protein synthesis inhibitor      & Mito minimum intensity (median)                             & 6   & $-2.19$ & $\downarrow$ \\
4  & HSP inhibitor                    & ER edge-intensity variability (StdEdge, MAD)                & 54  & 2.18    & $\uparrow$ \\
5  & retinoid receptor agonist        & DNA radial signal distribution, bin 2 (median)              & 23  & 1.41    & $\uparrow$ \\
6  & topoisomerase inhibitor          & AGP edge-intensity standard deviation (median)              & 27  & $-1.36$ & $\downarrow$ \\
7  & PARP inhibitor                   & AGP--RNA intensity correlation (Pearson, median)            & 50  & $-1.14$ & $\downarrow$ \\
8  & Aurora kinase inhibitor          & ER minimum intensity (median)                               & 4   & $-0.76$ & $\downarrow$ \\
\bottomrule
\end{tabular}
}
\end{threeparttable}
\end{table}

\clearpage

\begin{table}
	\setlength{\abovecaptionskip}{0.pt}
	\setlength{\belowcaptionskip}{-0.em}
	\centering
	\footnotesize
    \renewcommand{\arraystretch}{1.5}
 \caption{Ablation studies of MicroAtlas's training. We report the average AP@0.5 results with 95\% CI on 13 cell segmentation datasets. Baseline denotes the Cellpose-SAM~\cite{cellpose4} model. Data augmentation means adding noise to the unlabeled microscopy images. Distillation means using a pre-trained teacher model~\cite{cellpose4} for model distillation.}
\begin{threeparttable}
\begin{tabular}{l|c}
\toprule[1.2pt]
  \textbf{Method} &\textbf{AP@0.5} \\
\hline
\textbf{Baseline} &74.08(73.58,74.59) \\
\hline
\textbf{Semi-supervised learning} &76.33(75.81,76.80) \\
\textbf{+Data augmentation} &78.12(77.55,78.71) \\
\textbf{+Distillation} &79.20(78.76,79.64) \\
\bottomrule[1.2pt]
\end{tabular}
\end{threeparttable}         
\label{table_ablation1}
\end{table}

\begin{table}
	\setlength{\abovecaptionskip}{0.pt}
	\setlength{\belowcaptionskip}{-0.em}
	\centering
	\footnotesize
    \renewcommand{\arraystretch}{1.5}
 \caption{Ablation studies of pseudo labels quality control using different thresholds. We report the average AP@0.5 results with 95\% CI on 13 cell segmentation datasets.}
\begin{threeparttable}
\begin{tabular}{l|ccc|c}
\toprule[1.2pt]
  Threshold (\%) &25 &50 &75 &no quality control\\
\hline
 AP@0.5 &77.52(77.10,78.01) &76.23(75.74,76.60) &75.91(75.38,76.40) &79.20(78.76,79.64)\\
\bottomrule[1.2pt]
\end{tabular}
\end{threeparttable}         
\label{table_ablation_quality_control}
\end{table}

\begin{table}
	\setlength{\abovecaptionskip}{0.pt}
	\setlength{\belowcaptionskip}{-0.em}
	\centering
	\footnotesize
    \renewcommand{\arraystretch}{1.5}
 \caption{Ablation studies of $\lambda_{\text{distill}}$. We report the average AP@0.5 results with 95\% CI on 13 cell segmentation datasets.}
\begin{threeparttable}
\begin{tabular}{l|cccc}
\toprule[1.2pt]
  \textbf{$\lambda_{\text{distill}}$} &0.1 &0.5  &1 &2\\
\hline
 AP@0.5 &78.88(78.33,79.41) &79.10(78.80,79.42) &79.20(78.76,79.64) &79.18(78.73,79.60)\\
\bottomrule[1.2pt]
\end{tabular}
\end{threeparttable}         
\label{table_ablation2}
\end{table}

\begin{table}
	\setlength{\abovecaptionskip}{0.pt}
	\setlength{\belowcaptionskip}{-0.em}
	\centering
	\footnotesize
    \renewcommand{\arraystretch}{1.5}
 \caption{Ablation studies of data scale. We report the average AP@0.5 results with 95\% CI on 13 cell segmentation datasets.}
\begin{threeparttable}
\begin{tabular}{l|c|cccc}
\toprule[1.2pt]
  \textbf{Number of unlabeled images} &0 &10K &100K &1M &5M\\
\hline
 AP@0.5 &74.08(73.58,74.59) &75.31(74.87,75.80) &77.38(76.90,77.82)  &78.01(77.65,78.45) &79.20(78.76,79.64)\\
\bottomrule[1.2pt]
\end{tabular}
\end{threeparttable}         
\label{table_ablation_scale}
\end{table}

\begin{figure}
	\centering
	\includegraphics[width=0.6\linewidth]{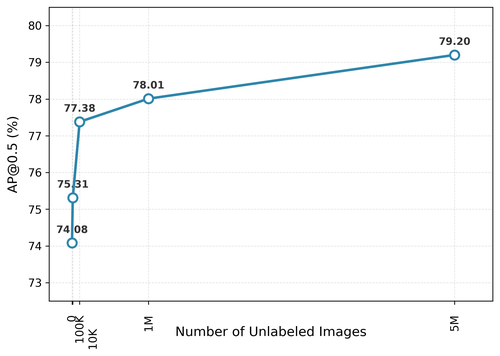}
	\caption{The data scaling law of MicroAtlas training.}
	\label{fig_scaling}
\end{figure}

\clearpage
\begin{figure}
	\centering
	\includegraphics[width=0.8\linewidth]{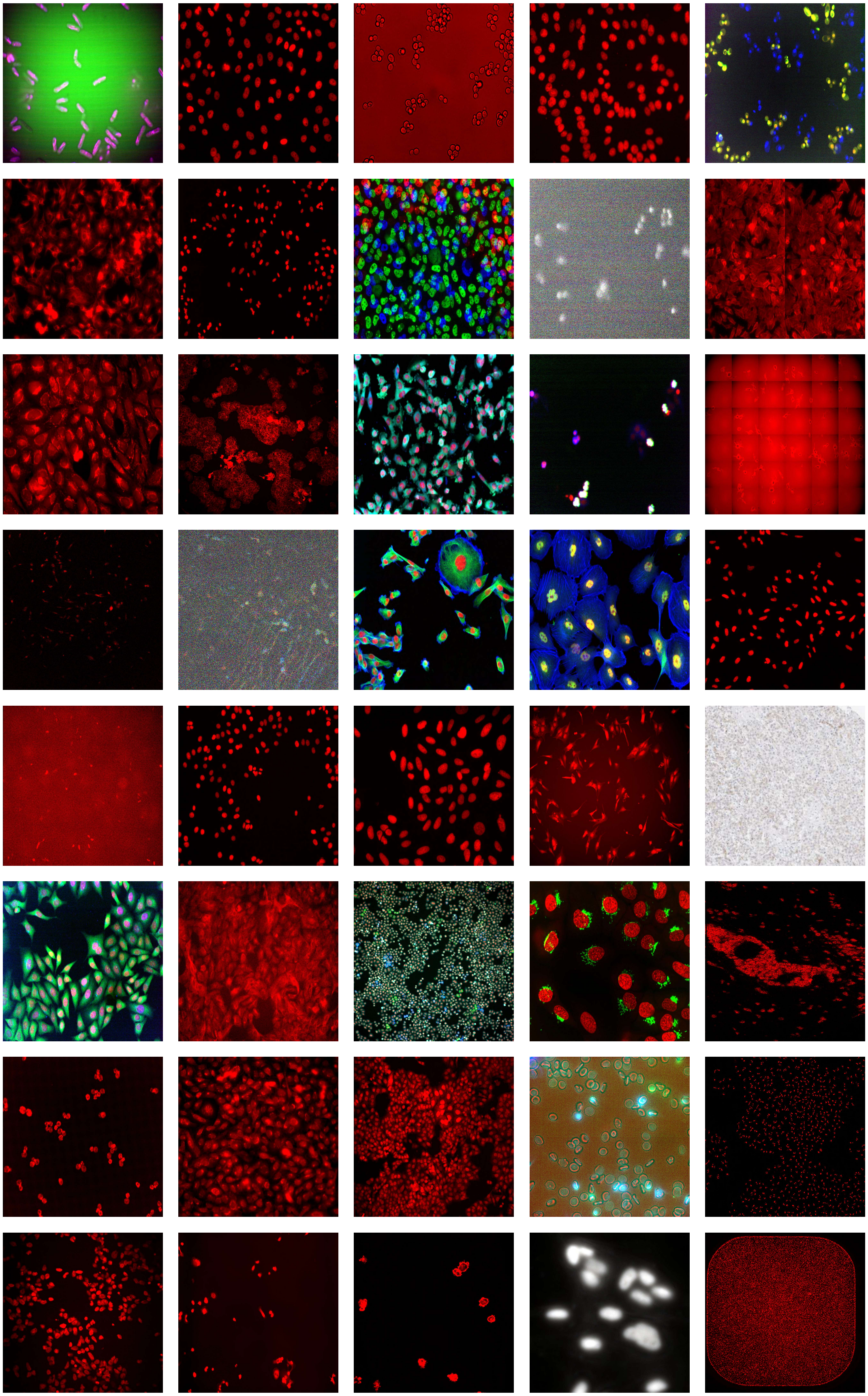}
	\caption{The visualization results of the MicroAtlas-2B dataset.}
	\label{fig_microatlas2b}
\end{figure}

\clearpage
\begin{figure}
	\centering
	\includegraphics[width=1\linewidth]{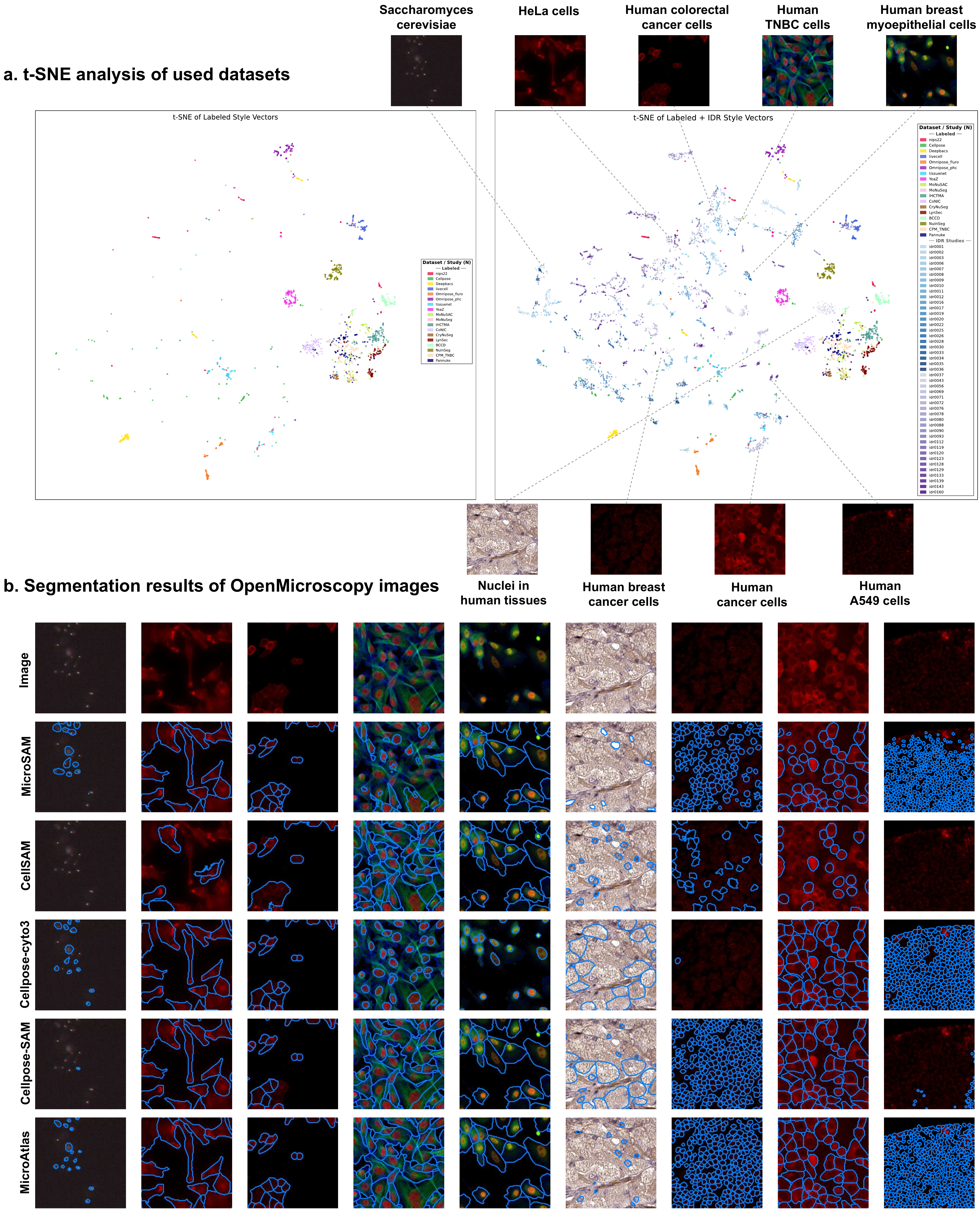}
	\caption{\textbf{Large-scale unlabeled microscopy images diversify the training data.} \textbf{a.} We followed the settings of Cellpose~\cite{cellpose1} to predict the styles of labeled datasets~\cite{tissuenet,livecell,cellpose3,deepbacs,omnipose,NeurIPS22,monuseg,bccd,cellbindb} and unlabeled datasets~\cite{idr1,idr2,idr3,idr6,idr7,idr8,idr9,idr10,idr11,idr12,idr16,idr17,idr19,idr20,idr22,idr25,idr26,idr28,idr30,idr33,idr34,idr35,idr36,idr37,idr43,idr56,idr69,idr71,idr72,idr76,idr78,idr80,idr88,idr90,idr93,idr112,idr119,idr120,idr123,idr128-129,idr133,idr139,idr143,idr160}. Then, we used t-SNE~\cite{tsne} to visualize the distributions. It can be seen that compared with the limited labeled datasets used by previous models~\cite{microsam,cellsam,cellpose3,cellpose4}, our training datasets are more diverse. \textbf{b.} The qualitative segmentation results on a held-out subset collected from the OpenMicroscopy platform~\cite{openmicro}.}
	\label{fig_supple_tsne}
\end{figure}

\clearpage
\begin{figure}
	\centering
	\includegraphics[width=1\linewidth]{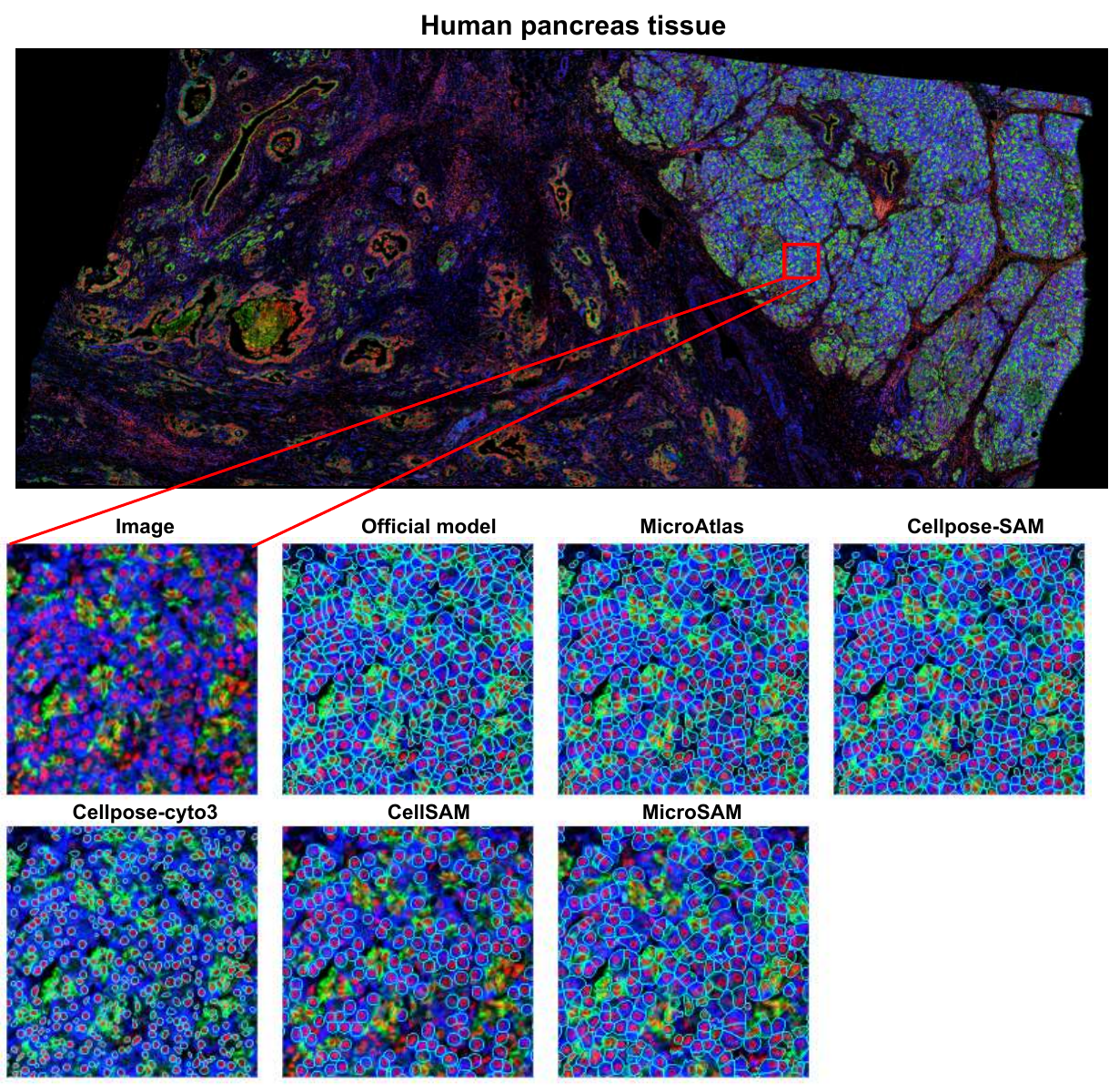}
	\caption{The visualization results of segmentation masks in spatial transcriptomics analysis. We show the results of the human pancreas tissue (\href{https://www.10xgenomics.com/datasets/ffpe-human-pancreas-with-xenium-multimodal-cell-segmentation-1-standard}{https://www.10xgenomics.com/datasets/ffpe-human-pancreas-with-xenium-multimodal-cell-segmentation-1-standard}).  
    }
	\label{fig_human_pancreas}
\end{figure}

\clearpage
\begin{figure}
	\centering
	\includegraphics[width=1\linewidth]{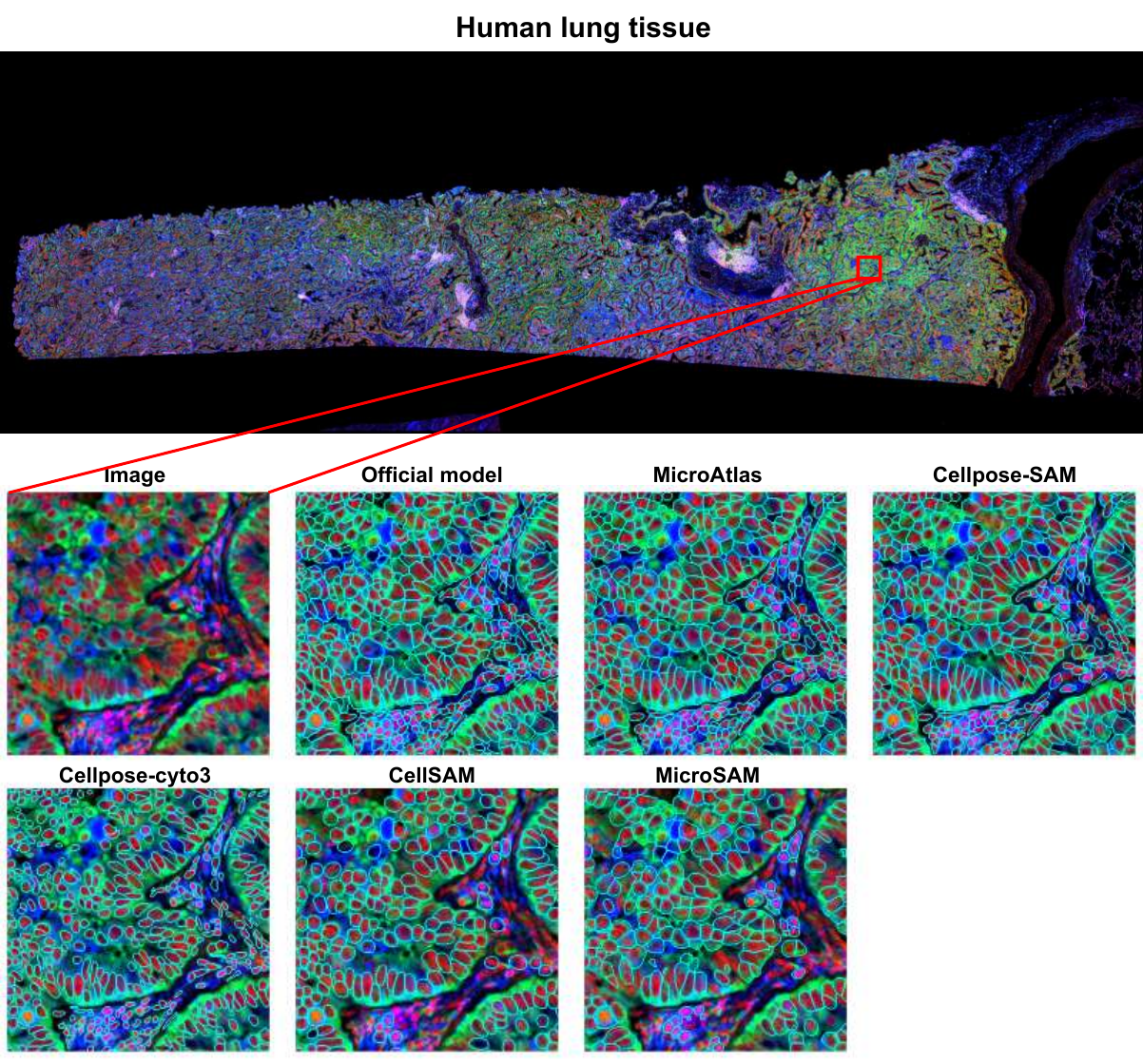}
	\caption{The visualization results of segmentation masks in spatial transcriptomics analysis. We show the results of the human lung tissue (\href{https://www.10xgenomics.com/datasets/preview-data-ffpe-human-lung-cancer-with-xenium-multimodal-cell-segmentation-1-standard}{https://www.10xgenomics.com/datasets/preview-data-ffpe-human-lung-cancer-with-xenium-multimodal-cell-segmentation-1-standard}).}
	\label{fig_human_lung}
\end{figure}

\clearpage
\begin{figure}
	\centering
	\includegraphics[width=1\linewidth]{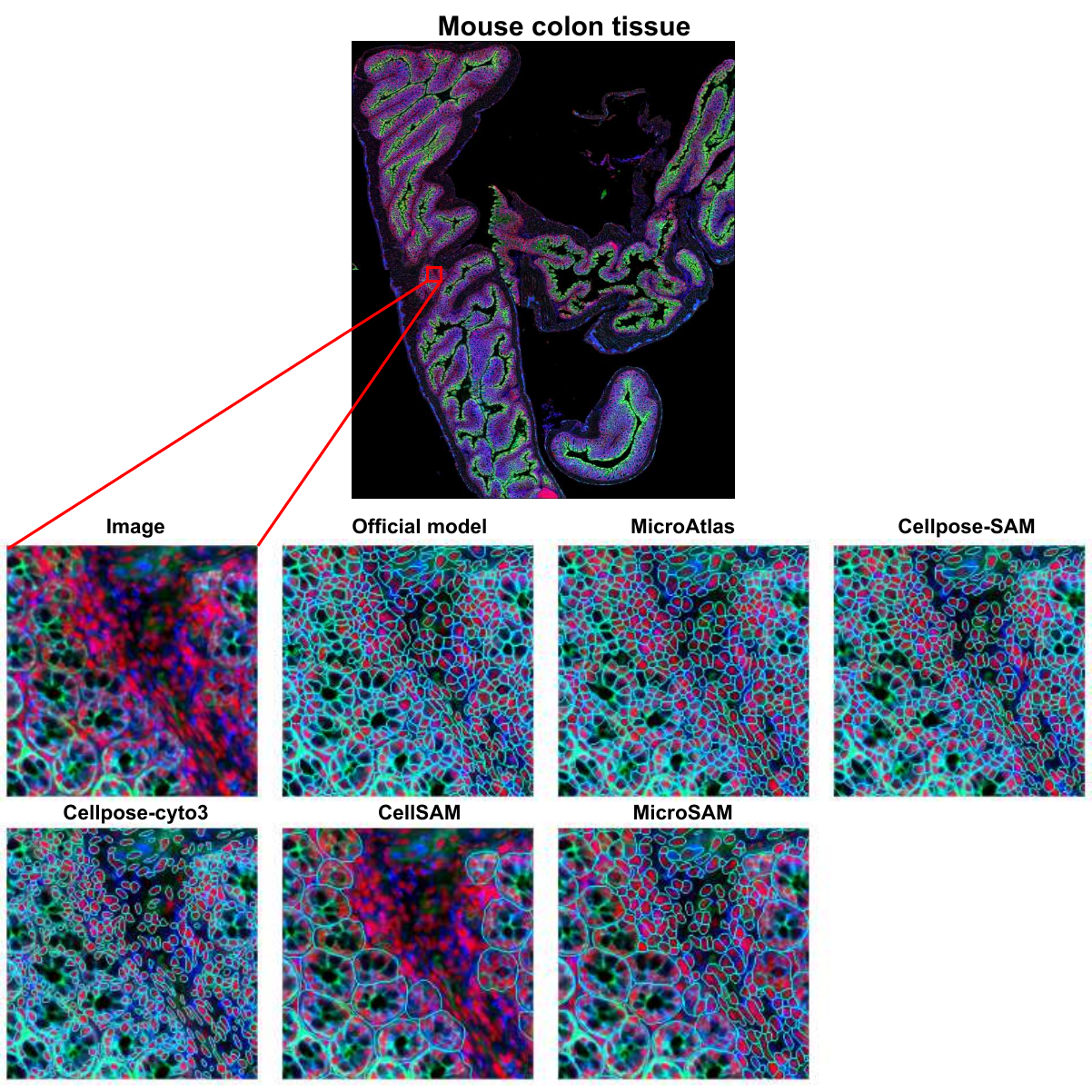}
	\caption{The visualization results of segmentation masks in spatial transcriptomics analysis. We show the results of the mouse colon tissue (\href{https://www.10xgenomics.com/datasets/fresh-frozen-mouse-colon-with-xenium-multimodal-cell-segmentation-1-standard}{https://www.10xgenomics.com/datasets/fresh-frozen-mouse-colon-with-xenium-multimodal-cell-segmentation-1-standard}). }
	\label{fig_mouse_colon}
\end{figure}

\clearpage
\begin{figure}
	\centering
	\includegraphics[width=1\linewidth]{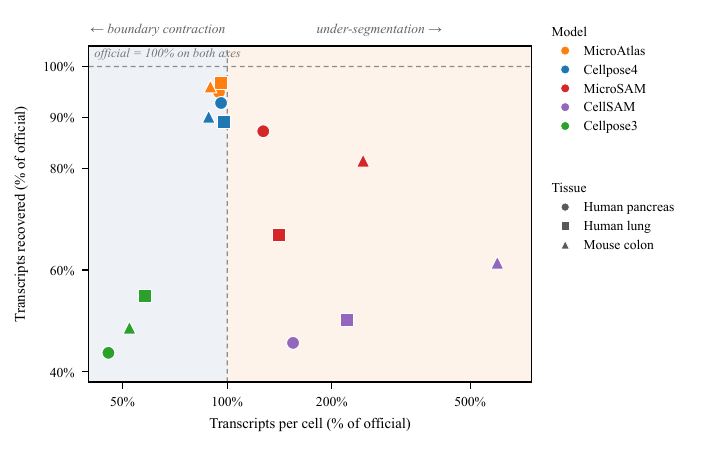}
	\caption{\textbf{Segmentation error type resolved by per-cell transcript content and total transcript recovery.} Each point is one model on one Xenium tissue (human pancreas, human lung, mouse colon; three points per model), scored against the cell segmentation distributed with each dataset (official). The horizontal axis is the mean number of transcripts per segmented cell, expressed as a percentage of the official per-cell mean; the vertical axis is the number of transcripts falling inside segmented cells, expressed as a percentage of all transcripts inside official cells. Dashed lines mark the official reference, 100\% on both axes. The horizontal axis distinguishes error types rather than ranking them. Values below 100\% indicate boundary contraction, \emph{i.e.}, cells delineated smaller than the official ones (Cellpose3, 46\% to 58\% of official content, 44\% to 55\% of transcripts recovered), whereas values above 100\% indicate under-segmentation, \emph{i.e.}, neighboring cells merged into single objects.}
	\label{fig_supple_transcripts}
\end{figure}

\clearpage
\begin{figure}
	\centering
	\includegraphics[width=0.8\linewidth]{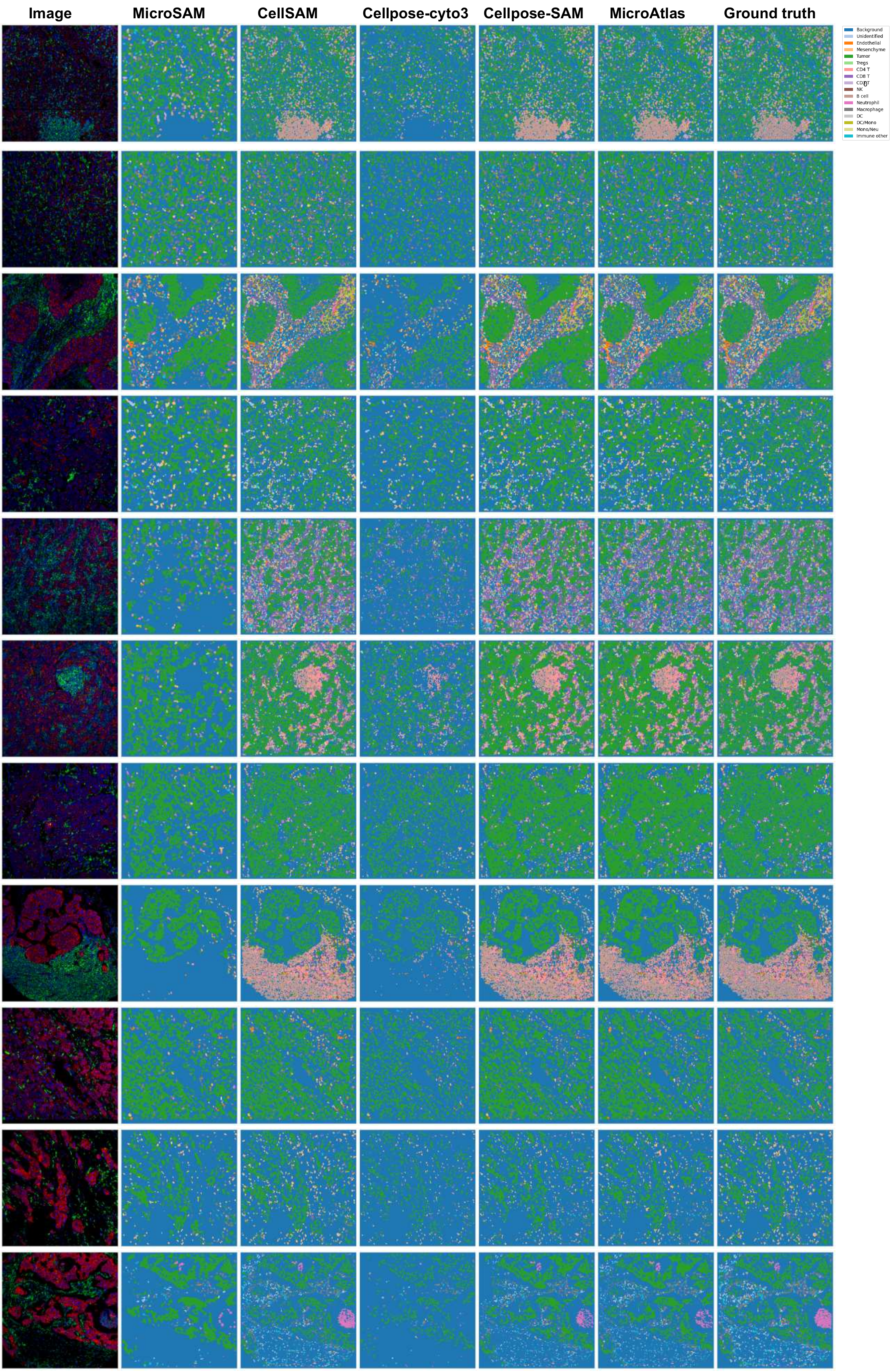}
	\caption{The visualization results on the TNBC-MIBI dataset~\cite{TNBC-MIBI}.}
	\label{fig_phenotype}
\end{figure}

\clearpage
\begin{figure}
	\centering
	\includegraphics[width=0.8\linewidth]{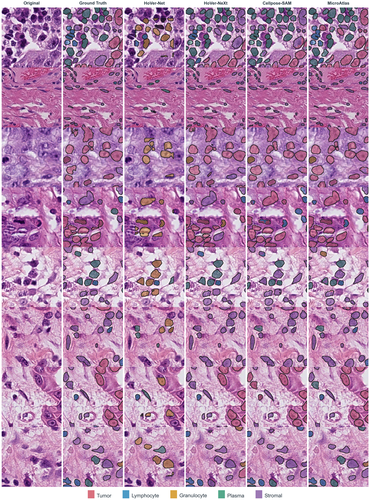}
	\caption{The visualization results on the NucSeg dataset~\cite{nucSeg}.}
	\label{fig_nucSeg_supple}
\end{figure}

\end{document}